\documentclass[10pt,twocolumn,letterpaper]{article}

\PassOptionsToPackage{dvipsnames,svgnames,x11names,table}{xcolor}
\usepackage[pagenumbers]{cvpr}
\usepackage[T1]{fontenc}
\definecolor{cvprblue}{rgb}{0.21,0.49,0.74}
\providecommand{\MetricAfterReferences}{}
\usepackage{graphicx} \graphicspath{{figures/}}
\usepackage{amsmath,amssymb,mathabx,mathtools,amsthm,nicefrac}
\usepackage[pagebackref,breaklinks,colorlinks,allcolors=cvprblue]{hyperref}
\usepackage[skip=3pt,font=small]{caption}
\usepackage[skip=3pt,font=small]{subcaption}
\usepackage{acronym}
\usepackage{enumitem}
\usepackage{xspace}
\usepackage[misc]{ifsym}
\usepackage{booktabs,tabularx,colortbl,multirow,array,makecell,tabularray}
\usepackage{siunitx}
\usepackage{pifont}
\usepackage{placeins}
\usepackage[capitalize,nameinlink]{cleveref}
\crefname{figure}{Fig.}{Figs.}
\Crefname{figure}{Figure}{Figures}
\crefname{equation}{Eq.}{Eqs.}
\Crefname{equation}{Equation}{Equations}
\crefname{appendix}{Sec.}{Secs.}
\Crefname{appendix}{Section}{Sections}
\crefname{subappendix}{Sec.}{Secs.}
\Crefname{subappendix}{Section}{Sections}

\makeatletter
\renewcommand{\paragraph}{\@startsection{paragraph}{4}{\z@}{\z@}{-1em}{\hskip\parindent\normalfont\normalsize\bfseries}}
\makeatother

\newcommand{\dstar}{\mbox{DrivAerStar}\xspace}
\newcommand{\dml}{\mbox{DrivAerML}\xspace}

\newcommand{\rmse}{\operatorname{\text{\acs{rmse}}}}

\acrodef{cad}[CAD]{computer-aided design}
\acrodef{cfd}[CFD]{computational fluid dynamics}
\acrodef{ci}[CI]{confidence interval}
\acrodef{mae}[MAE]{mean absolute error}
\acrodef{rms}[RMS]{root mean square}
\acrodef{rmse}[RMSE]{root-mean-square error}
\acrodef{sse}[SSE]{sum of squared errors}

\hypersetup{pdfsubject={Preprint},
  pdftitle={AeroPartBench: Error Dilution and Cancellation in the Evaluation of Neural Aerodynamics},
  pdfauthor={Peiyu Zang, Chenheng Xu, Yixin Zhu}}

\title{AeroPartBench: Error Dilution and Cancellation\\in the Evaluation of Neural Aerodynamics}

\renewcommand{\Letter}{\ding{41}}

\author{%
  \begin{minipage}{\dimexpr\textwidth-2\tabcolsep\relax}
    \centering
    Peiyu Zang$^{1,2,3}$ \quad
    Chenheng Xu$^{1,2,4,5}$ \quad
    Yixin Zhu$^{2,1,4,5,6,7,\ \textrm{\Letter}}$ \\[3pt]
    \small
    $^{1}$Institute for Artificial Intelligence, Peking University \\
    $^{2}$School of Psychological and Cognitive Sciences, Peking University \\
    $^{3}$School of Mathematical Sciences, Beijing Normal University \\
    $^{4}$State Key Laboratory of General Artificial Intelligence, Peking University \\
    $^{5}$Beijing Key Laboratory of Brain-Computer Interface and Mental Health Modulation \\
    $^{6}$Embodied Intelligence Lab, PKU-Wuhan Institute for Artificial Intelligence \\
    $^{7}$XSVision \quad
    $^{\textrm{\Letter}}$\texttt{yixin.zhu@pku.edu.cn}\\[2pt]
    \url{https://github.com/factnn/AeroPartBench}
  \end{minipage}%
}

\begin{document}

\maketitle

\begin{abstract}
Neural aerodynamic predictors are ranked by whole-surface error.
Surface averaging gives small components little weight (error dilution), and force integration cancels opposing local errors (error cancellation).
A low global error can therefore conceal poor local predictions.
We evaluate nine predictors on each of \dstar and \dml, scoring vehicle components on the original simulation surface and separating drag errors into net, regional, and cellwise levels. Across these evaluations, wheel-pressure \ac{rmse} on the median vehicle is 21\% to 79\% higher than over its whole surface. On \dml, only 4.3\% to 17.3\% of the cellwise absolute drag error remains in the net drag error.
We then use the diagnosed pressure error as a training target. For adapted Transolver and PointNet on 1400 \dstar test vehicles, wheel guidance lowers wheel-pressure error by 2.58\% to 2.86\% and wheel-force error by 3.68\% to 4.97\% relative to a control that raises the pressure weight over the whole surface. Force is used only for evaluation in this comparison. We also test wheel guidance on six released architectures and ask whether the predicted wheel-load difference between two similar designs is more accurate. On \dml, the two adapted models reduce wheel-force error using weights selected on \dstar.
Regional scores show where errors concentrate, how they enter forces, and whether targeted training corrects them.
\end{abstract}

\begin{figure}[t!]
    \centering
    \small
    \includegraphics[width=\linewidth]{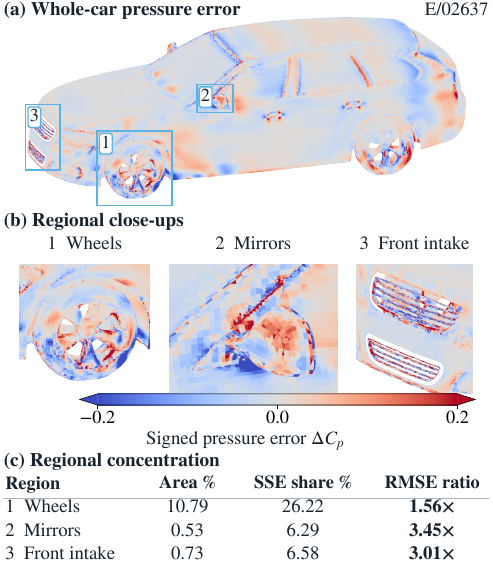}
    \caption{\textbf{Concentrated regional errors behind one global score.} (a)~Signed pressure error $\Delta C_p$ of the adapted Transolver on \dstar E/02637, whose global relative pressure error is 0.1741. Blue denotes underprediction and red overprediction. (b)~Numbered close-ups show original \acs{cfd} cells without smoothing; the front-intake view is rotated. (c)~Area share, area-weighted pressure-\acs{sse} share, and regional-to-global pressure-\acs{rmse} ratio of each complete region. The common color scale saturates at $\pm0.2$. Numerical inputs are indexed in \cref{app:figure_inputs}.}
    \label{fig:teaser}
\end{figure}

\begin{figure*}[t!]
    \centering
    \small
    \includegraphics[width=\linewidth]{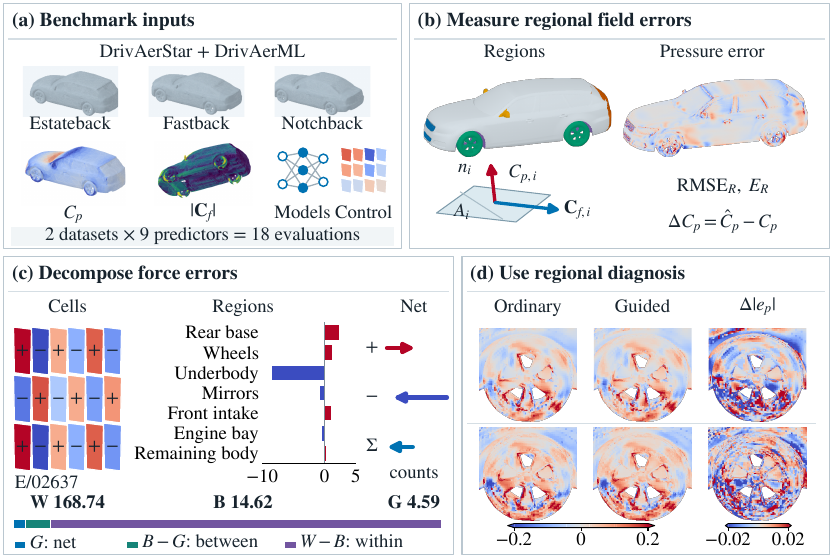}
    \caption{\textbf{Regional evaluation from diagnosis to training.} (a)~Two datasets, nine predictors each; field thumbnails and operation icons are illustrative. Body styles refer to \dstar. (b)~Regions and signed pressure error on E/02637, with a surface-cell schematic. (c)~Schematic cell errors and measured regional drag errors of the adapted Transolver on E/02637. Arrows sum positive and negative contributions to the net; $W$, $B$, and $G$ are in drag counts. (d)~E/00395 wheels: adapted Transolver (top), PointNet (bottom), ordinary continuation, wheel guidance, and guided-minus-ordinary absolute-error change. Ten epochs, $\lambda=4$, continuation seed 3407. Signed errors saturate at $\pm0.2$; changes at $\pm0.02$ (blue: lower).}
    \label{fig:overview}
\end{figure*}

\acresetall
\section{Introduction}\label{sec:intro}

Learned models are increasingly used in scientific computing~\cite{wang2023scientificdiscovery}, from physics-informed networks~\cite{raissi2019pinn} to neural operators that map inputs to solution fields~\cite{lu2021deeponet,li2021fno,kovachki2023neuraloperator}. Their evaluation has itself come under scrutiny. The choice of benchmark tasks can change how algorithms rank~\cite{dehghani2021benchmarklottery}, and weak baselines and reporting biases can overstate progress in neural fluid solvers~\cite{mcgreivy2024overoptimism}. A more basic gap lies inside a single score. A model can fit most of a surface and still miss small regions that carry little weight in a global error, so better scores need not imply better physical predictions.

Automotive aerodynamics illustrates this gap, because vehicle components differ widely in surface area and drag is a signed integral over all of them. The DrivAer car model and the datasets built on it provide shared geometries and \ac{cfd} references~\cite{heft2012drivaer,elrefaie2025drivaernet,ashton2024drivaerml,elrefaie2024drivaernetpp,qiu2025drivaerstar}. Mesh-based, operator, and attention-based predictors range from Geo-FNO, MeshGraphNets, and GINO to UPT and the Transolver family~\cite{li2022geofno,pfaff2021meshgraphnet,li2023gino,alkin2024upt,wu2024transolver,adams2025geotransolver}, and AeroAgent places a surrogate inside a design loop and confirms selected designs with \ac{cfd}~\cite{liu2026aeroagent}.

Existing benchmarks connect learned fields to aerodynamic outputs. AirfRANS shows that the mean squared error of a field can disagree with the accuracy of force coefficients~\cite{bonnet2022airfrans}, the NVIDIA automotive benchmark evaluates fields and forces jointly~\cite{tangsali2025benchmarking}, CarBench standardizes surface-pressure comparisons across architectures and vehicle categories~\cite{elrefaie2025carbench}, and ML4CFD notes that local force errors can cancel~\cite{yagoubi2025ml4cfd}. A useful evaluation must locate an error on the vehicle, identify its source, and test whether correcting it changes a physical output. On the \dstar vehicle of \cref{fig:teaser}, the wheels cover 10.79\% of the surface and contribute 26.22\% of the area-weighted squared pressure error, and the mirrors cover 0.53\% and contribute 6.29\%. A single field score locates neither concentration.

Such gaps between a score and the output of interest are known elsewhere. Stress tests expose different behavior behind similar test accuracy~\cite{damour2022underspecification}, accurate forces do not guarantee stable molecular dynamics~\cite{fu2023forcesnotenough}, low-amplitude frequency components affect long rollouts of neural solvers~\cite{lippe2023pderefiner}, and goal-oriented numerical analysis separates the approximation of a field from the accuracy of a chosen output~\cite{becker2001goaloriented,fidkowski2011output}. In surface aerodynamics, two effects create the gap. The first is \emph{error dilution}: surface averaging weights regions by area, so a large error on a small component barely moves the global score. The second is \emph{error cancellation}: force integration sums signed traction errors, so opposing local errors offset each other in the net force. Regional field errors measure the first, and drag errors at the cellwise, regional, and net levels measure the second.

We introduce AeroPartBench, a benchmark that measures pressure and force errors on individual components of the original \ac{cfd} surface (\cref{fig:overview}). For predictors that output values at sampled points, we transfer the prediction and the \ac{cfd} reference to this surface in the same way, which separates the reconstruction error of the transfer from the prediction difference. The benchmark scores nine predictors on each of \dstar and \dml. Across these 18 evaluations, the median vehicle has a wheel-pressure \ac{rmse} 21.3\% to 79.1\% above its whole-surface value. On \dml, the mean net drag error is only 4.3\% to 17.3\% of the mean cellwise absolute drag error, because most error cancels within components.

A diagnosis is useful if acting on it improves the prediction. We add the pressure error of the diagnosed region to the training loss and call this \emph{regional pressure guidance}. Matched controls receive the same additional training without the added term, with the same term on a different region, or with a larger pressure weight on the whole surface. In the main comparison, which we call the pressure-selected study, validation wheel-pressure \ac{rmse} alone selects the loss weights. Wheel guidance lowers both the wheel-pressure and the wheel-force error of Transolver and PointNet further than the control with the larger pressure weight, although force enters neither the loss nor the selection. Our contributions are threefold.
\begin{itemize}[nosep,leftmargin=*]
    \item \textbf{Regional benchmark.} We score component-wise pressure and force errors on the original \ac{cfd} surface in 18 evaluations.
    \item \textbf{Force and source diagnosis.} We measure drag-error cancellation within and between components and separate surface-transfer reconstruction error from the prediction difference.
    \item \textbf{Regional pressure guidance.} We test pressure guidance on wheels, the front intake, and mirrors on 1400 \dstar test vehicles. Wheel studies include matched controls, independent starting models, and held-out body styles. We test wheel guidance on six released architectures, transfer the pressure weights to \dml, and compare predicted wheel-load differences with \ac{cfd} for pairs of similar designs.
\end{itemize}

\section{Related Work}\label{sec:related}

\paragraph{Neural aerodynamic prediction and benchmarks.}
Vehicle datasets such as \dml, DrivAerNet++, and \dstar make complex surface aerodynamics available for learning~\cite{ashton2024drivaerml,elrefaie2024drivaernetpp,qiu2025drivaerstar}. Point, graph, convolutional, and operator representations handle irregular geometry~\cite{qi2017pointnet,nabian2024xmeshgraphnet,choy2025figconvnet,hao2023gnot,ranade2025domino,alkin2025abupt}, while Transolver and related attention models scale prediction to large meshes~\cite{wu2024transolver,adams2025geotransolver,luo2025transolverpp,zhou2026transolver3,curvo2026mspt}. Evaluation has moved from field accuracy toward aerodynamic outputs~\cite{bonnet2022airfrans,tangsali2025benchmarking,yagoubi2025ml4cfd} and statistical comparisons in CarBench~\cite{elrefaie2025carbench}. These comparisons depend on normalization, variation across vehicles and training runs, and the choice of baselines~\cite{ohana2024well,agarwal2021statprecipice,mcgreivy2024overoptimism}. We extend them to individual vehicle components on the original \ac{cfd} surface.

\paragraph{Regional diagnosis and physical reliability.}
Evaluation has broadened from whole-field scores to spatially and spectrally resolved diagnostics of boundaries, near-body regions, and aerodynamic components~\cite{takamoto2022pdebench,rabeh2025complexgeometry,tali2025flowbench,medrano2026gmp}. The spatial view also informs local training objectives and tests under shifted query distributions~\cite{li2025otno,hagnberger2026smart}. Because signed local errors can cancel in integrated outputs, ML4CFD suggests integrating absolute local force errors in future evaluations~\cite{yagoubi2025ml4cfd}. Component loads and the build-up of drag along the body give further views of physical reliability~\cite{liu2026unidrag,thumiger2026faster}. We separate cancellation within vehicle components from cancellation between them and measure both alongside regional field errors. Our pressure-selected study tests whether correcting a diagnosed pressure error improves the regional force prediction, without force in the loss or weight selection.

\section{Regional Evaluation Framework}\label{sec:framework}

We score fields and forces globally and per region on one surface, then use the diagnosis to guide training (\cref{fig:overview}); \cref{app:definitions} gives the derivations.

\subsection{Surface Fields and Global Error}\label{sec:fields}

All quantities use original \ac{cfd} surface cells. The valid set $\mathcal V$ contains cells with positive area $A_i$ and finite geometry; their unit normals $\mathbf n_i$ point into the body. The gauge pressure $p_i$ and the wall shear stress $\boldsymbol\tau_i$ acting on the body are scaled by the dynamic pressure $q=\rho U^2/2$ into the coefficients $C_{p,i}=p_i/q$ and $\mathbf C_{f,i}=\boldsymbol\tau_i/q$, where $\rho$ is fluid density, $U$ is reference speed, and $q$ is 1000\,Pa for \dstar and 756.177\,Pa for \dml. \dml stores the shear on the fluid side, so we reverse its sign. For a scalar or vector field $f$ with prediction $\widehat f$, the global relative error is
\begin{equation}
    E(f)=\left(\frac{\sum_{i\in\mathcal V}A_i\|\widehat f_i-f_i\|_2^2}{\sum_{i\in\mathcal V}A_i\|f_i\|_2^2}\right)^{1/2}.
    \label{eq:global}
\end{equation}
We write $E_{C_p}=E(C_p)$ for pressure and $E_{\mathbf C_f}=E(\mathbf C_f)$ for three-component wall shear. The unweighted pressure error gives each cell equal weight (\cref{app:global_error}).

\subsection{Regional Field Error}\label{sec:regional}

Each valid cell belongs to exactly one region. \dstar has seven regions: rear base, wheels, underbody, mirrors, front intake, engine bay, and remaining body. \dml has nine, because it keeps the control surfaces and the exhaust separate, whereas \dstar assigns the exhaust to the engine bay. The wheels combine the front and rear assemblies, and the rear base consists of the downstream-facing cells in the last quarter of the vehicle length (\cref{app:regions}). The labels of \dstar come from its \ac{cad} parts, and each \dml cell takes the label of the nearest triangle centroid of the labeled STL geometry. All predictors use the same masks; \cref{app:robustness,app:wheel_sensitivity} tests robustness to pressure perturbations and wheel-mask changes.

For a nonempty region $R$, let $A_R=\sum_{i\in\mathcal V\cap R}A_i$ be its area and $A_{\mathcal V}$ the total valid area. The regional relative error $E_R(f)$ restricts both sums in \cref{eq:global} to $\mathcal V\cap R$; its \ac{rmse} is
\begin{equation}
    \rmse_R(f)=\left(\frac{1}{A_R}\sum_{i\in\mathcal V\cap R}A_i\|\widehat f_i-f_i\|_2^2\right)^{1/2}.
    \label{eq:rmse}
\end{equation}
For a partition $\mathcal P$ of the valid surface into regions, the whole-surface value $\rmse(f)$ satisfies
\begin{equation}
    \rmse(f)^2=\sum_{R\in\mathcal P}\frac{A_R}{A_{\mathcal V}}\rmse_R(f)^2,
    \label{eq:partition}
\end{equation}
so each region enters the global score in proportion to its area, which causes error dilution. We report two quantities per region. The \emph{regional-to-global ratio} $\rmse_R/\rmse$ compares the error in the region with the whole-surface value. The share of the region in the area-weighted \ac{sse}, its term in \cref{eq:partition} divided by $\rmse(f)^2$, measures how much of the global squared error it contributes. Both use \ac{rmse} rather than the relative error $E_R$, which also depends on the regional reference amplitude (\cref{sec:diagnosis,app:regional_error}).

\begin{table*}[t!]
    \centering
    \small
    \caption{\textbf{Conventional global scores and regional diagnosis for 18 evaluations.} Rows score the evaluated weights under our protocol. $E_{C_p}$ and $E_{\mathbf C_f}$ are the area-weighted relative errors of pressure and wall shear, and Unw.\ is $E_{C_p}$ without area weights. Wheel ratio is the median wheel-to-global pressure-\acs{rmse} ratio over vehicles. $G\leq B\leq W$ are the mean net, summed regional, and cellwise absolute drag errors in drag counts. Label names the predictor in the figures. Bold marks the lowest error in each column.}
    \label{tab:scorecard}
    \setlength{\tabcolsep}{3pt}
    \resizebox{\linewidth}{!}{%
        \begin{tabular}{@{}llrrrrrrrrrrrrrr@{}}
            \toprule
            & & \multicolumn{7}{c}{\dstar (1400 test vehicles)} & \multicolumn{7}{c}{\dml (48 evaluation vehicles)} \\
            \cmidrule(lr){3-9}\cmidrule(l){10-16}
            Predictor & Label & Unw. & $E_{C_p}$ & $E_{\mathbf C_f}$ & \makecell{Wheel\\ratio} & $G$ & $B$ & $W$ & Unw. & $E_{C_p}$ & $E_{\mathbf C_f}$ & \makecell{Wheel\\ratio} & $G$ & $B$ & $W$ \\
            \midrule
            \multicolumn{16}{@{}l}{\textit{Released architectures}} \\
            Transolver & TR & \textbf{0.1960} & 0.1418 & \textbf{0.1905} & 1.746 & \textbf{6.92} & \textbf{15.27} & 139.94 & 0.0424 & 0.0456 & 0.0717 & 1.335 & 3.07 & 5.71 & 48.46 \\
            GeoTransolver & GeoTR & 0.1969 & 0.1438 & 0.1940 & 1.726 & 10.94 & 17.39 & 143.33 & \textbf{0.0368} & \textbf{0.0377} & \textbf{0.0599} & 1.416 & \textbf{2.35} & \textbf{4.43} & \textbf{38.95} \\
            X-MeshGraphNet & XMGN & 0.4008 & 0.3373 & 0.3355 & 1.523 & 35.48 & 45.58 & 301.12 & 0.2704 & 0.2504 & 0.2741 & 1.308 & 29.15 & 55.75 & 240.20 \\
            FIGConvNet & FIG & 0.2502 & 0.1879 & 0.2580 & 1.630 & 12.51 & 29.83 & 202.79 & 0.2022 & 0.1434 & 0.2102 & 1.275 & 5.44 & 13.64 & 127.02 \\
            DoMINO, surface & DoMINO & 0.2293 & 0.1786 & 0.3695 & 1.702 & 14.49 & 25.67 & 192.63 & 0.1859 & 0.1114 & 0.1442 & 1.580 & 4.35 & 11.46 & 97.60 \\
            AB-UPT, tutorial & AB(tut.) & 0.1978 & \textbf{0.1397} & 0.2012 & 1.791 & 7.58 & 15.90 & \textbf{138.25} & 0.0446 & 0.0536 & 0.0908 & 1.213 & 2.72 & 6.29 & 56.11 \\
            \midrule
            \multicolumn{16}{@{}l}{\textit{Adapted predictors}} \\
            Transolver & TR(ad.) & 0.2606 & 0.1798 & 0.2379 & 1.670 & 8.33 & 18.01 & 186.32 & 0.2497 & 0.1909 & 0.2932 & 1.388 & 10.51 & 25.14 & 198.51 \\
            PointNet & PN(ad.) & 0.2856 & 0.2037 & 0.2458 & 1.671 & 10.62 & 23.35 & 212.64 & 0.3096 & 0.2304 & 0.3013 & 1.386 & 23.68 & 33.92 & 230.17 \\
            Compact GNOT & CGPT(ad.) & 0.3562 & 0.2575 & 0.3876 & 1.599 & 47.04 & 61.36 & 275.71 & 0.3169 & 0.2694 & 0.4616 & 1.290 & 51.01 & 69.91 & 295.25 \\
            \bottomrule
        \end{tabular}%
    }%
\end{table*}

\subsection{Force Errors and Cancellation}\label{sec:forces}

\begin{figure}[t!]
    \centering
    \small
    \includegraphics[width=\linewidth]{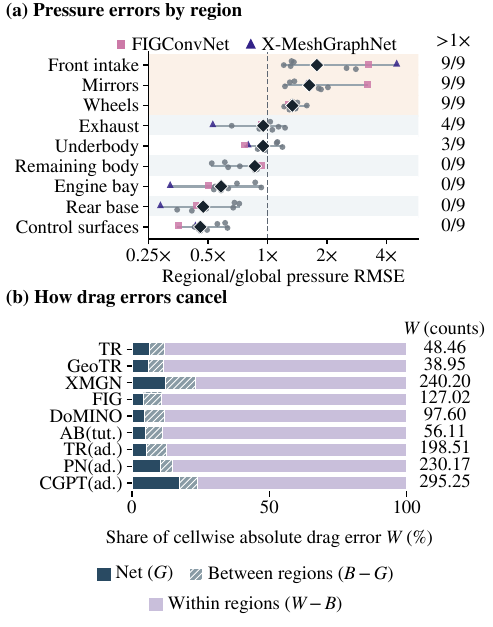}
    \caption{\textbf{Regional pressure errors and drag-error cancellation on \dml.} (a)~Each marker is a predictor's median regional-to-global pressure-\acs{rmse} ratio over 48 vehicles, on a log axis. Diamonds mark the median of the nine predictors, lines their range, and the right column counts ratios above one. Squares identify FIGConvNet and triangles X-MeshGraphNet. Peach-shaded regions have all nine ratios above one; gray bands only separate rows. (b)~Shares of mean cellwise absolute drag error $W$: net drag error $G$, between-region cancellation $B-G$ (hatched), and within-region cancellation $W-B$. The last column gives $W$ in drag counts; row labels follow \cref{tab:scorecard}.}
    \label{fig:diagnosis}
\end{figure}

The dimensionless traction on cell $i$ is $\mathbf t_i=C_{p,i}\mathbf n_i+\mathbf C_{f,i}$, and the cell contributes the signed drag error $d_i=A_i(\widehat{\mathbf t}_i-\mathbf t_i)\cdot\mathbf e_x/A_{\mathrm{ref}}$, where $\mathbf e_x$ is the drag direction and $A_{\mathrm{ref}}$ the frontal area that the dataset supplies for each vehicle. The regional drag errors add up to the total,
\begin{equation}
    \Delta C_d(R)=\sum_{i\in\mathcal V\cap R}d_i,\qquad
    \sum_{R\in\mathcal P}\Delta C_d(R)=\Delta C_d.
    \label{eq:drag}
\end{equation}
Absolute values define \emph{net drag error} $G$, \emph{summed regional drag error} $B$, and \emph{cellwise absolute drag error} $W$:
\begin{equation}
    \begin{gathered}
        G=\Bigl|\sum_{i\in\mathcal V}d_i\Bigr|,\qquad
        B=\sum_{R\in\mathcal P}\Bigl|\sum_{i\in\mathcal V\cap R}d_i\Bigr|,\\
        W=\sum_{i\in\mathcal V}|d_i|,\qquad
        G\leq B\leq W.
    \end{gathered}
    \label{eq:gbw}
\end{equation}
We report all three in drag counts, where one count is 0.001 in drag coefficient~\cite{ashton2024drivaerml}. The gaps $B-G$ and $W-B$ measure error cancellation between and within regions, respectively (\cref{fig:diagnosis}(b)). Refining the partition cannot decrease $B$, from $B=G$ for one region to $B=W$ for single cells, but leaves $G$ and $W$ unchanged. Because $B$ depends on the partition and $W$ on the mesh, we compare the three errors only within a dataset, where all predictors share both. On \dstar, the nine predictors keep their order in mean $B$ when the wheels are split into front and rear (\cref{app:wheel_partition}).

Regional drag errors are also errors of component loads. The wheel-force error, the absolute error of the combined streamwise force on the four wheels, is $qA_{\mathrm{ref}}|\Delta C_d(R_{\mathrm{wheel}})|$ in newtons. For any weights $|a_R|\leq1$, the weighted load error obeys $|\sum_R a_R\Delta C_d(R)|\leq B$, with equality when each $a_R$ is the sign of its regional error, so $B$ bounds every region-weighted load error and $G$ is the unweighted case (\cref{app:cancellation_bounds}). Predictors with similar $G$ and $W$ can distribute errors differently; $B$ and signed regional errors expose and locate these differences. With geometry and shear fixed, pressure errors of equal norm can cancel or reinforce in drag: at $E_{C_p}=0.20$, the mean $G$ of eight perturbations on 200 \dstar vehicles ranges from 0.812 drag counts for independent noise to 123.625 for a rear-base blob (\cref{app:force_decomposition,app:perturbations}).

\subsection{Regional Pressure Guidance}\label{sec:guidance}

After a region $R$ is selected from training and validation diagnostics, we continue training the predictor with the loss
\begin{equation}
    \begin{gathered}
        \mathcal L=\mathcal L_{\mathrm{global}}+\lambda\ell_R,\\
        \ell_R=\frac{\left(A_R^{-1}\sum_{i\in\mathcal V\cap R}A_i(\widehat C_{p,i}-C_{p,i})^2+\epsilon\right)^{1/2}}{\left(A_{\mathcal V}^{-1}\sum_{i\in\mathcal V}A_iC_{p,i}^2+\epsilon\right)^{1/2}},
    \end{gathered}
    \label{eq:loss}
\end{equation}
where $\epsilon=10^{-12}$ stabilizes the square roots and $\mathcal L_{\mathrm{global}}=\mathcal L_{C_p}+\beta\mathcal L_{\mathbf C_f}$ is the global loss, the sum of the area-weighted relative $L_2$ errors of pressure and wall shear with shear weight $\beta$. The regional term $\ell_R$ divides the pressure \ac{rmse} of the region by the \ac{rms} of the reference pressure over the whole surface, which avoids division by the small reference amplitude of some regions.

We call training with $\lambda>0$ regional pressure guidance and compare it with three controls that share its starting model, its shear weight $\beta$, and its number of updates. \emph{Ordinary continuation} sets $\lambda=0$ and accounts for the additional training. The \emph{regional control} applies the same term and weight to another region. The \emph{global control} tests whether a gain comes from the region or only from more weight on pressure. It adds either $\lambda\mathcal L_{C_p}$, called \emph{global pressure reweighting}, or its per-vehicle form $\lambda\ell_{\mathcal V}$ with $R=\mathcal V$ in \cref{eq:loss}, called \emph{full-surface pressure guidance}. Validation selects the form and weight from a grid. No force term is added; \cref{app:force_targets} tests joint field and force guidance. Force integrates pressure and shear through \cref{eq:drag}, providing a physical readout beyond the optimized pressure error.

\section{Experiments}\label{sec:exp}

\subsection{Experimental Setup}\label{sec:setup}

\paragraph{Data and predictors.}
We evaluate nine predictors: six released architectures and three compact adapted predictors (\cref{tab:scorecard}). On \dstar, we train all nine on a random split of 2000 training, 201 validation, and 1400 test vehicles, selecting checkpoints by validation loss. On \dml, we retrain AB-UPT and the adapted predictors on the NVIDIA training split, use released weights for the other five, and test on the 48 NVIDIA evaluation vehicles~\cite{tangsali2025benchmarking}, which enter neither our training nor our checkpoint selection. Data and training details appear in \cref{app:data,app:splits,app:recipes,app:star_configs,app:artifacts}.

\paragraph{Common evaluation surface.}
All predictions are scored on the original \ac{cfd} cells. On \dml, we interpolate the sampled-point predictions of FIGConvNet and X-MeshGraphNet to these cells (\cref{sec:diagnosis,app:sources}).

\paragraph{Aggregation and uncertainty.}
Unless stated otherwise, scores average per-vehicle values over a common vehicle set. Force errors, unlike drag errors, are converted to newtons with each vehicle's $qA_{\mathrm{ref}}$ (\cref{app:force_decomposition}) and summarized by the \ac{mae}. We use 95\% paired bootstrap \acp{ci} over vehicles~\cite{efron1979bootstrap}, holding trained weights fixed; continuation studies reuse previously inspected test vehicles (\cref{app:cohorts,app:guidance_training,app:statistics}). Scoring and implementation details appear in \cref{app:impl,app:scoring_records,app:shear_tangency,app:software,app:cost,app:reproducibility}.

\subsection{Global Scores Hide a Shared Blind Spot}\label{sec:global}

\paragraph{Wheel error exceeds the global error in every evaluation.}
In all 18 evaluations of \cref{tab:scorecard}, the median wheel-to-global ratio of pressure \ac{rmse} exceeds one, ranging from 1.213 to 1.791. On a typical vehicle, the wheel-pressure error is thus 21.3\% to 79.1\% above the whole-surface value that a benchmark reports. A low global error does not close this gap: on \dstar, the three predictors with the lowest $E_{C_p}$ have the three highest ratios. Over three network seeds of the adapted PointNet, the median ratio stays between 1.658 and 1.671, and all 1400 per-vehicle ratios of each seed exceed one (\cref{app:seeds,tab:app_pointnet_seeds}).

\paragraph{Field and force rankings can disagree.}
On \dstar, the orders by mean pressure error $E_{C_p}$ and by mean net drag error $G$ disagree for 8 of the 36 predictor pairs. AB-UPT has a lower pressure error than Transolver, 0.1397 against 0.1418, but a higher drag error, 7.58 against 6.92 drag counts (\cref{app:orderings}). On \dml, the two orders agree for 35 of 36 pairs, yet neither ranking says where an error lies or how it enters the force. Complete scores, additional splits, and few-shot comparisons appear in \cref{app:results,app:scorecard,app:six_splits,app:few_shot,app:force_intervals}.

\subsection{Regional Scores Locate Errors and Their Sources}\label{sec:diagnosis}

\paragraph{Local severity and global contribution.}
On \dml, the front intake, the mirrors, and the wheels have median regional-to-global ratios above one for all nine predictors, and the rear base stays below one for all nine (\cref{fig:diagnosis}(a)). The largest ratios, 3.249 and 4.505, belong to FIGConvNet and X-MeshGraphNet at the front intake. Because of error dilution, a high ratio need not mean a large share of the global error (\cref{eq:partition}). The front intake covers 0.55\% of the valid area on average and has a mean per-vehicle share of 5.96\% of the pressure \ac{sse} of FIGConvNet, whereas the wheels cover 17.33\% and hold 31.81\% for the released Transolver (\cref{app:diagnostics,app:ratios}).

\begin{figure}[t!]
    \centering
    \small
    \includegraphics[width=\linewidth]{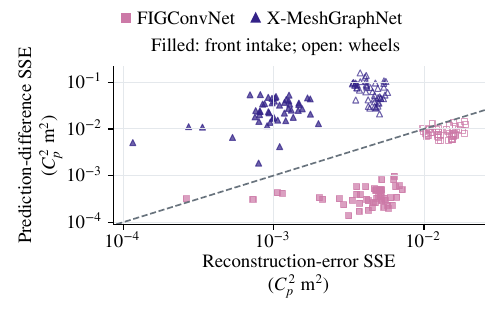}
    \caption{\textbf{Sources of concentrated pressure error.} Each point is one of the 48 \dml vehicles for FIGConvNet (squares) or X-MeshGraphNet (triangles), filled for the front intake and open for the wheels. The log axes give reconstruction and prediction-difference pressure \acs{sse} in $C_p^2\,\mathrm{m}^2$; the dashed line marks equality.}
    \label{fig:sources}
\end{figure}

The wheel and intake concentrations survive a different normalization and labeling. When each regional error is divided by its own reference norm, as in the relative error, the wheel-to-global ratio still exceeds one for all nine predictors, from 1.025 to 1.340, and the intake ratios of FIGConvNet and X-MeshGraphNet drop to 1.324 and 1.859 but remain above one. The mirrors fall below one for eight predictors because their reference pressure is high, and the rear base rises above one for all nine because its reference pressure is low (\cref{app:labels,app:denominators,app:figure_inputs}). \Ac{rmse} separates the concentration of absolute error from these denominator effects. Relabeling \dml by the closest STL surface preserves both predictors' wheel and intake concentrations and shifts their mean $B$ by $+0.75\%$ and $+0.50\%$ (\cref{app:labels}).

\paragraph{Error cancellation hides most of the drag error.}
For the nine predictors on \dml, 76.3\% to 89.3\% of the mean cellwise absolute drag error $W$ cancels within regions and a further 4.4\% to 11.1\% between regions, so only 4.3\% to 17.3\% remains as the net drag error $G$ (\cref{fig:diagnosis}(b)).

Predictors that agree in $G$ and $W$ can still differ in $B$. On \dstar, 640 of the 50,400 same-vehicle pairs of predictors match in both $G$ and $W$ to within 10\%, and 254 of these differ in $B$ by at least 25\%. Across these 640 pairs, the largest per-component difference in absolute load error averages 5.66 drag counts [5.36, 5.94]. On \dml, only four of 1728 pairs match (\cref{app:matched_scores,app:component_sources,app:component_gaps}). On \dstar, FIGConvNet has a lower mean $G$ but a higher mean $B$ than DoMINO (\cref{tab:scorecard}). DoMINO has the lower load error on the front intake and the engine bay, by 1.96 and 3.30 counts, and FIGConvNet on the rear base, the wheels, and the remaining body. The preferred predictor thus depends on the load of interest; \cref{app:vehicles} extends the comparison to vehicle choices.

\begin{figure*}[t!]
    \centering
    \small
    \includegraphics[width=\linewidth]{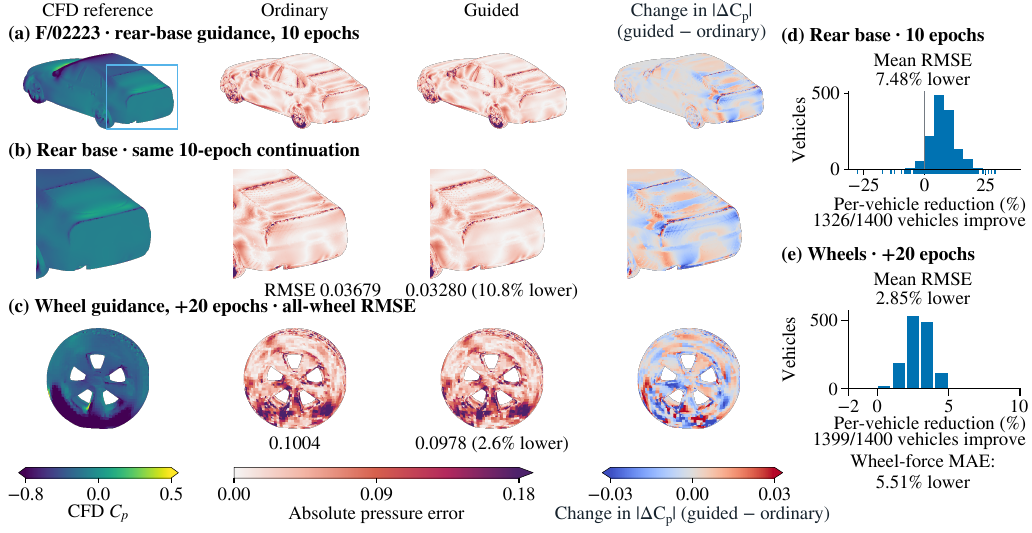}
    \caption{\textbf{Regional pressure guidance on one vehicle and across the test set.} Adapted Transolver on \dstar F/02223. Columns show the \acs{cfd} reference, absolute errors after ordinary continuation and after regional pressure guidance, and their change, guided minus ordinary (blue: lower). (a,b)~Rear-base guidance for ten epochs, continuation seed 3407, with the boxed rear base of (a) enlarged in (b). (c)~Wheel guidance for twenty further epochs from the guided forty-epoch model, continuation seed 2027. Printed \acs{rmse} covers the complete rear base in (b) and all four wheels in (c). (d,e)~Per-vehicle reductions in rear-base and wheel pressure \acs{rmse} on all 1400 test vehicles; ticks mark individual vehicles, and printed reductions compare cohort means.}
    \label{fig:fields}
\end{figure*}

\paragraph{Similar concentrations have different sources.}
On \dml, FIGConvNet and X-MeshGraphNet share an intake concentration but not its source. Both predict at sampled points, so part of their error may come from the transfer and not from the network. Let $P$ denote the transfer from sampled points to \ac{cfd} cells, $y$ the original \ac{cfd} pressure, $y_s$ its values at the sampled points, and $\widehat y_s$ the prediction. The error on the original surface splits as
\begin{equation}
    P\widehat y_s-y=(Py_s-y)+P(\widehat y_s-y_s),
    \label{eq:sources}
\end{equation}
where the first term is the \emph{reconstruction error}, which the transfer would produce for a perfect predictor, and the second is the \emph{prediction difference}, measured against the reconstructed reference. Their \acp{sse} sum to that of the total error only with a signed cross term (\cref{app:sources}). \Cref{fig:sources} compares the two terms for every vehicle. Points below the diagonal are reconstruction-dominated; those above it are prediction-dominated. At the intake, the reconstruction \ac{sse} of FIGConvNet exceeds the prediction-difference \ac{sse} on 47 of the 48 vehicles, and its mean is 11.60 times as large. For X-MeshGraphNet the relation is reversed: the prediction-difference \ac{sse} is larger on all 48 vehicles, and its mean is 26.06 times as large. For the wheels, mean reconstruction \ac{sse} is 1.63 times prediction-difference \ac{sse} for FIGConvNet; prediction-difference \ac{sse} is 15.67 times reconstruction \ac{sse} for X-MeshGraphNet. The diagnosis points to sampling and transfer for FIGConvNet and to prediction for X-MeshGraphNet.

\subsection{Regional Pressure Guidance Improves the \mbox{Diagnosed} Field and Force}\label{sec:improve}

We test diagnosis-guided continuation of adapted Transolver and PointNet on \dstar, using all 1400 test vehicles except for the held-out body-style studies (\cref{app:guidance}).

\paragraph{The diagnosis selects the wheels.}
Three candidate regions are fixed in advance: the rear base, the wheels, and the underbody. Their median absolute \ac{cfd} drag loads on the 201 validation vehicles range from 77.17 to 114.42\,N; the remaining body is the residual of the partition (\cref{app:labels,app:targets,app:wheel_partition}). Of the three, the wheels have the largest median regional-to-global pressure-\ac{rmse} ratio on the 201 validation vehicles for both predictors. We guide the wheels and use the rear base as the regional control (\cref{app:guidance_setup}). Matched runs share starting weights, optimizer, learning-rate schedule, vehicle order, and 1000 updates per epoch.

\paragraph{The guided region determines which output improves.}
An initial ten-epoch comparison selects the regional weight by the validation wheel-force \ac{mae} of Transolver under a global-field bound and reuses it for PointNet (\cref{app:guidance_training}). In the regional comparison (\cref{app:ten_epoch}), wheel guidance gives the lowest wheel-pressure \ac{rmse} and wheel-force \ac{mae}, and rear-base guidance the lowest rear-base pressure \ac{rmse} and whole-car force \ac{mae}. Relative to rear-base guidance, wheel guidance lowers the wheel-force \ac{mae} by 3.11\% [2.31, 3.91] for Transolver and by 2.35\% [1.83, 2.87] for PointNet. Relative to ordinary continuation, rear-base guidance lowers the rear-base pressure \ac{rmse} of Transolver by 7.48\% [7.20, 7.76] and improves 1326 of the 1400 vehicles (\cref{fig:fields}(a,b,d); \cref{app:ten_epoch,app:fields,app:coverage}).

Regional pressure guidance also improves the front intake and mirrors. With $\lambda=4$ fixed, ten epochs of guidance lower their test pressure \ac{rmse} by 11.19\% to 15.05\% and force \ac{mae} by 25.90\% to 54.26\% relative to ordinary continuation. Transolver's intake force \ac{mae} falls from 1.248 to 0.571\,N. Wheel guidance has lower wheel errors than either alternative. All sixteen simultaneous intervals favor guidance on the evaluated component (\cref{app:location_controls}).

\begin{figure*}[t!]
    \centering
    \small
    \includegraphics[width=\linewidth]{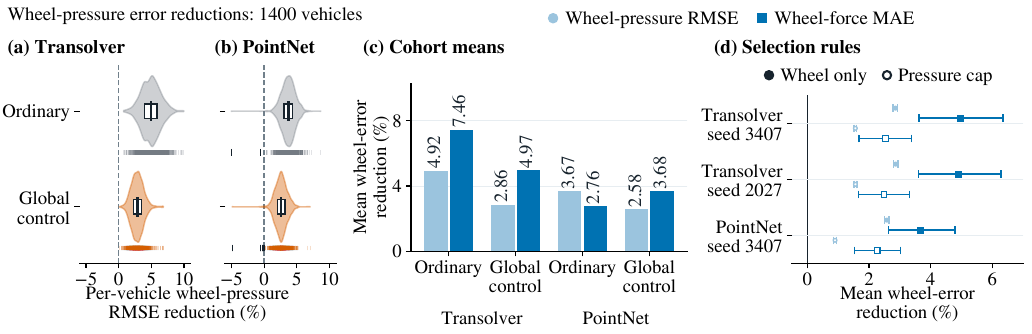}
    \caption{\textbf{Wheel-error reductions in the pressure-selected study.} (a--c)~Wheel guidance ($\lambda=4$) against Ordinary and Global control ($\lambda=16$), ten epochs, continuation seed 3407. (a,b)~Distributions of per-vehicle wheel-pressure \acs{rmse} reductions; boxes mark quartiles and medians. (c)~Reductions of cohort means. (d)~Three model/continuation-seed pairs on the random split, against Global control. The Transolver continuations share starting weights. Control wheel-force \acs{mae}: Transolver 6.75\,N; PointNet 8.15\,N. Wheel only (filled) selects $\lambda=4$; Pressure cap (open) selects 1 for Transolver and 0.5 for PointNet. Both rules select global weight 16. Whiskers give simultaneous 95\% paired intervals over twelve comparisons, scaled by control means. Positive favors wheel guidance (\cref{app:reweighting}).}
    \label{fig:curves}
\end{figure*}

\paragraph{The gain persists with longer training.}
Forty epochs of wheel guidance with $\beta=2$ and $\lambda=0.5$ lower the wheel-pressure \ac{rmse} of Transolver by 4.14\% and its wheel-force \ac{mae} by 6.48\% relative to ordinary continuation. Twenty further epochs from this guided model with $\lambda=1$ lower the two errors by 2.85\% and 5.51\% relative to ordinary continuation from that model (\cref{fig:fields}(c,e); \cref{app:extended}). After all sixty guided epochs, the two errors are 5.24\% and 9.31\% below those of the original predictor, the latter by 0.653\,N.

\paragraph{Wheel guidance outperforms the global control.}
The pressure-selected study isolates the spatial target from the extra pressure weight (\cref{fig:curves}). Validation wheel-pressure \ac{rmse} selects wheel weight 4 and global weight 16; \cref{app:reweighting} gives the candidate grids. Force enters neither the loss nor selection. Across two Transolver continuation seeds and one for PointNet, ten epochs of wheel guidance lower the test wheel-pressure \ac{rmse} by 2.58\% to 2.86\% and the wheel-force \ac{mae} by 3.68\% to 4.97\% relative to the global control, and all six simultaneous 95\% paired intervals favor guidance (\cref{app:reweighting}). Ordinary continuation measures what the same additional training achieves without regional emphasis. The global control tests whether increasing the pressure weight across the entire surface is sufficient. Both match wheel guidance's starting predictor and training budget, isolating where pressure is weighted.

Pressure error measures the field on the wheels; wheel force integrates pressure and shear with the signed surface geometry. Reducing the former does not directly minimize the latter. A lower wheel-force error after pressure-based selection connects the diagnosed field weakness to an output excluded from training and selection. Field views illustrate the changes, quantified across all 1400 test vehicles.

Guidance also lowers the mean pressure \ac{rmse} of every wheel relative to ordinary continuation and the global control. Against the global control, the absolute wheel-force error summed over the four wheels, free of cancellation between them, falls by 3.02\% to 3.04\% for Transolver and 1.82\% for PointNet (\cref{app:fields}).

\paragraph{The advantage survives stronger and alternative controls.}
On the random split, under a common cap at the validation global pressure error of ordinary continuation, the two wheel errors still fall by 0.90\% to 1.56\% and 2.27\% to 2.53\% relative to the global control, and the simultaneous intervals favor guidance. The advantage persists against global weight 64, selected from a grid extended to 64, and against pressure-only training (\cref{app:larger_global_controls}). Against weight 64, the summed absolute wheel-force error falls by 2.63\% to 2.67\% for Transolver and 2.05\% for PointNet (\cref{app:fields}). Wheel guidance gives lower wheel errors at every matched weight than error-adaptive pressure weighting, which weights cells by their squared residuals (\cref{app:adaptive_pressure}).

\paragraph{The gain holds for independent models and held-out body styles.}
Pressure-based selection on two independently trained Transolver starting models and two models trained without estatebacks or fastbacks selects wheel weight 4 and global weight 16. On their respective test sets, wheel-pressure and wheel-force errors fall by 2.64\% to 2.79\% and 3.21\% to 9.27\% relative to the global control; all eight adjusted intervals favor guidance (\cref{app:reweighting,app:transfer}). For the independent models, summed absolute wheel-force error falls by 2.54\% to 3.18\% (\cref{app:fields}). Extending the held-style weight grids under the same validation global-pressure cap selects wheel weight 1 and global weight 64. Test wheel-pressure and wheel-force errors remain lower by 1.13\% to 1.24\% and 1.63\% to 5.04\%, with simultaneous intervals favoring guidance (\cref{app:transfer}).

\subsection{Wheel Guidance Across Models and Datasets}\label{sec:wheel_transfer}

\paragraph{Released architectures.}
We continue the six released architectures of \cref{tab:scorecard} for 6000 updates each and evaluate on the same 1400 \dstar test vehicles.

For GeoTransolver, X-MeshGraphNet, FIGConvNet, and DoMINO, we fix the wheel weight at 4 and select the global control by validation wheel-pressure \ac{rmse} from weights 0, 16, and 64. Transolver and AB-UPT retain their respective validation grids (\cref{app:reweighting}). Matched runs share a checkpoint and use force only for evaluation.

After wheel guidance, all six predictors have lower wheel-pressure \ac{rmse} than after ordinary continuation, with simultaneous intervals below zero. Against the global control selected for each predictor, wheel-pressure and wheel-force errors fall on all six. For FIGConvNet the reductions are 6.85\% and 6.42\%, respectively, and for DoMINO they are 5.14\% and 4.46\%. For FIGConvNet and DoMINO, the respective simultaneous intervals for the change in wheel-force \ac{mae} are $[-0.484,-0.311]$ and $[-0.400,-0.313]$\,N. The per-architecture comparisons and absolute intervals are in \cref{app:reweighting}.

\begin{table}[t!]
    \centering
    \small
    \caption{\textbf{Wheel guidance on \dml with weights selected on \dstar.} The last column shows wheel-pressure \acs{rmse} reductions versus Global control for the adapted models.}
    \label{tab:preprint_dml_transfer}
    \setlength{\tabcolsep}{2.5pt}
    \begin{tabular*}{\columnwidth}{@{\extracolsep{\fill}}lrrrr@{}}
        \toprule
        & \multicolumn{3}{c}{Wheel-force \acs{mae} (N)} & \\
        \cmidrule(lr){2-4}
        Predictor & Ordinary & \makecell[r]{Global\\control} & \makecell[r]{Wheel\\guidance} & \makecell[r]{Pressure\\reduction} \\
        \midrule
        Transolver & 5.328 & 5.071 & \textbf{4.235} & 6.63\% \\
        PointNet & 7.337 & 6.748 & \textbf{5.895} & 4.19\% \\
        \bottomrule
    \end{tabular*}
\end{table}

\paragraph{Transfer to \dml.}
We keep the wheel weight of 4 and global weight of 64 selected on \dstar and continue the adapted \dml models for ten epochs on 435 training vehicles. On the 48 test vehicles, wheel guidance lowers pressure and force errors on the wheels of both predictors (\cref{tab:preprint_dml_transfer}). Relative to the global control, wheel-force \ac{mae} falls by 16.48\% for Transolver and 12.64\% for PointNet. All four simultaneous 95\% paired intervals favor wheel guidance (\cref{app:force_targets}).

\subsection{Comparing Candidate Vehicle Designs}\label{sec:design_choice}

For two candidates with signed wheel-load errors $e_i$ and $e_j$, the error in the predicted load difference is $e_i-e_j$. A common bias cancels, so errors on individual loads and on load differences can rank predictors differently. We measure the absolute error in the predicted difference and the extra \ac{cfd} wheel load incurred by choosing the vehicle with the lower predicted load (\cref{app:vehicles}).

\begin{figure}[t!]
    \centering
    \small
    \includegraphics[width=\linewidth]{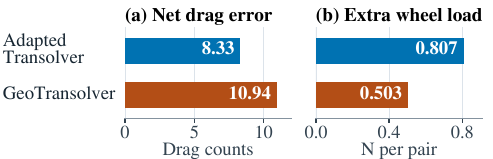}
    \caption{\textbf{Net drag error and wheel-load decisions rank the models differently.} Lower is better in both panels. Extra wheel load is the \acs{cfd} load gap for an incorrect choice and zero otherwise, averaged over 328,600 same-style pairs on \dstar.}
    \label{fig:preprint_vehicle_choice}
\end{figure}

\paragraph{Within body styles.}
Across the nine \dstar predictors, ranking by mean extra wheel load reverses eight of the 36 pairwise orderings by net drag error $G$ and two by wheel-force \ac{mae}. \Cref{fig:preprint_vehicle_choice} illustrates a reversal that holds in each body style (\cref{tab:app_vehicles_star}).

Across three matched runs, wheel guidance cuts mean extra load by 6.48\% to 8.17\% versus global weight 64. All simultaneous 95\% intervals favor guidance (\cref{app:force_targets}).

\paragraph{Nearby designs in \dstar.}
On 1266 additional vehicles, geometry defines 1013 nearest pairs within body styles. Across two independent fits each of Transolver and PointNet, wheel guidance lowers the mean absolute error in predicted wheel-load differences by 10.92\% to 12.05\% versus the global control. It selects the lower-load vehicle in 14 and 16 additional pairs for Transolver and 22 for each PointNet fit. The mean excess wheel load incurred by the selected design falls by 0.14 to 0.22\,N across the four fits. The simultaneous accuracy intervals exclude zero for PointNet and include zero for Transolver (\cref{app:force_targets}).

\paragraph{Nearby designs in \dml.}
We form 40 nearest pairs on \dml using distances between 16 range-normalized design parameters. Wheel guidance reduces the mean absolute error in the wheel-load difference from 5.65 to 4.99\,N for Transolver and 5.84 to 5.10\,N for PointNet relative to the global control. It identifies the lower-load vehicle in 38 of the 40 pairs for Transolver and 35 for PointNet, compared with 35 and 34 for the respective global controls. The accuracy intervals include zero. We resample vehicles to account for their reuse in several pairs (\cref{app:force_targets}).

\section{Conclusion}\label{sec:conclusion}

Global scores of neural aerodynamic predictors do not say where errors lie or how they enter the forces. Scoring each vehicle component on the original \ac{cfd} surface measures both. Error dilution hides wheel-pressure errors that exceed the whole-surface value in all 18 evaluations, and error cancellation removes most of the drag error within and between components before it reaches the net value. The diagnosis also traces similar concentrations of error to different sources. Regional pressure guidance lowers wheel-pressure and wheel-force errors beyond matched training and a larger whole-surface pressure weight, and improves intake and mirror force predictions with a fixed regional weight. Force serves as an evaluation outcome in these pressure-guidance studies. On \dml, the pressure weights selected on \dstar also reduce wheel-force error for both adapted predictors. Across pairs of similar designs, these predictors estimate the wheel-load difference more accurately on average. Selecting the lower-load vehicle depends on the sign of that difference, which we evaluate separately.

We study predefined passenger-car components and streamwise forces. Extending guidance to lift and task-specific regions is future work.

\clearpage
{
    \small
    \bibliographystyle{ieeenat_fullname}
    \bibliography{reference_header,references}
}

\MetricAfterReferences
\clearpage
\acresetall
\appendix
\renewcommand\thefigure{A\arabic{figure}}
\setcounter{figure}{0}
\renewcommand\thetable{A\arabic{table}}
\setcounter{table}{0}
\renewcommand\theequation{A\arabic{equation}}
\setcounter{equation}{0}
\pagenumbering{arabic}
\renewcommand*{\thepage}{A\arabic{page}}
\setcounter{footnote}{0}
\renewcommand\theHfigure{A\arabic{figure}}
\renewcommand\theHtable{A\arabic{table}}
\renewcommand\theHequation{A\arabic{equation}}
\renewcommand{\topfraction}{0.8}
\renewcommand{\dbltopfraction}{0.8}
\AddToHook{env/table/begin}{\renewcommand{\arraystretch}{1.35}}
\AddToHook{env/table*/begin}{\renewcommand{\arraystretch}{1.35}}
\maketitlesupplementary

The supplementary material gives the definitions and derivations behind the scores (\cref{app:definitions}), the datasets, splits, and regions (\cref{app:data}), the complete benchmark results (\cref{app:results}), and the extended regional diagnostics (\cref{app:diagnostics}). It then reports the guided-continuation studies with all their controls (\cref{app:guidance}), the robustness checks (\cref{app:robustness}), and the implementation and reproducibility details (\cref{app:impl}).

\section{Evaluation Definitions and Derivations}\label{app:definitions}

This section completes the definitions of \cref{sec:framework}. It relates the global and regional field errors (\cref{app:global_error,app:regional_error}), extends the drag-error decomposition to any force direction and bounds the cancellation that it measures (\cref{app:force_decomposition,app:cancellation_bounds}), defines the tangency violation of the predicted shear (\cref{app:shear_tangency}), and states how per-vehicle scores are stored and aggregated (\cref{app:scoring_records}).

All scores use the conventions of \cref{sec:fields}, restated here with the details that the main paper omits. A surface cell $i$ has area $A_i$, centroid $\mathbf c_i$, and unit normal $\mathbf n_i$ pointing into the body. The valid set $\mathcal V$ contains the cells with positive area and finite geometry that belong to the declared input mask, and a nonfinite prediction or reference value on a valid cell causes the evaluation to fail. Pressure and wall shear are divided by the dynamic pressure $q=\rho U^2/2$, which gives $C_{p,i}=p_i/q$ and $\mathbf C_{f,i}=\boldsymbol\tau_i/q$, and force coefficients use the frontal reference area $A_{\mathrm{ref}}$ of the vehicle. The $x$, $z$, and $y$ axes are the directions of drag, lift, and side force. Before scoring, a conversion step for each dataset and each prediction format fixes the coordinates and the signs of the normals and the shear.

\subsection{Global Field Accuracy}\label{app:global_error}

\Cref{eq:global} defines the global relative error $E(f)$ of a scalar or vector field $f$ on the valid cells. Pressure and the three-component shear are scored separately, and $E(f)$ is undefined when the reference norm is zero. Its absolute counterpart on the same cells is the global \ac{rmse},
\begin{equation}
    \rmse(f)=\left(\frac{\sum_{i\in\mathcal V}A_i\|\widehat f_i-f_i\|_2^2}{\sum_{i\in\mathcal V}A_i}\right)^{1/2},
    \label{eq:app_global_rmse}
\end{equation}
which is \cref{eq:rmse} evaluated on the whole valid surface. The \ac{rmse} is the square root of the area-weighted mean squared error, not a maximum over cells. It shares its numerator with $E(f)$, so dividing it by the \ac{rms} of the reference field gives the relative error. This relation holds on each vehicle but not, in general, after cohort averaging.

The unweighted pressure error of \cref{tab:scorecard} gives every cell the same weight and keeps the positive-area mask and the physical units of the area-weighted error. A comparison with a published loss on standardized variables additionally requires matching the normalization and the vehicles.

\subsection{Regional Error Decomposition and Normalization}\label{app:regional_error}

Regional errors combine into the global errors with weights that depend on the normalization. For a region $R$ with valid area $A_R$, let
\begin{equation}
    \begin{aligned}
        S_R&=\sum_{i\in\mathcal V\cap R}A_i\|\widehat f_i-f_i\|_2^2,\\
        Q_R&=\sum_{i\in\mathcal V\cap R}A_i\|f_i\|_2^2
    \end{aligned}
    \label{eq:app_regional_sums}
\end{equation}
denote the area-weighted \ac{sse} and the squared reference norm, so that $\rmse_R(f)^2=S_R/A_R$ and $E_R(f)^2=S_R/Q_R$. Over a complete disjoint partition $\mathcal P$, the regional terms $S_R$, $A_R$, and $Q_R$ each add up to their whole-surface value. The global \ac{rmse} of \cref{eq:app_global_rmse} therefore satisfies the area-weighted identity of \cref{eq:partition}, and the global relative error satisfies
\begin{equation}
    E(f)^2=\sum_{R\in\mathcal P}\frac{Q_R}{\sum_{R'\in\mathcal P}Q_{R'}}E_R(f)^2.
    \label{eq:app_regional_relative_partition}
\end{equation}
\Cref{eq:app_regional_relative_partition} requires a positive reference norm in every region, whereas \cref{eq:partition} remains valid for regions whose reference is zero. Both identities weight the squared regional errors unequally, by the area share in \cref{eq:partition} and by the share of the squared reference norm in \cref{eq:app_regional_relative_partition}, so a uniform average of regional errors recovers neither global quantity.

The regional relative error combines the size of the error with the size of the reference. It factorizes as $E_R(f)=\rmse_R(f)/\sqrt{Q_R/A_R}$, the regional \ac{rmse} divided by the regional reference \ac{rms}, and reporting the two factors separates a concentration of error from a small reference scale. How much a region matters still depends on the physical output being evaluated.

\subsection{Integrated Forces and Force-Error Decomposition}\label{app:force_decomposition}

\Cref{sec:forces} decomposes the drag error; the integrated coefficient and its regional errors are defined in the same way for any force direction. With the dimensionless traction $\mathbf t_i=C_{p,i}\mathbf n_i+\mathbf C_{f,i}$ and the unit vector $\mathbf e_k$ of axis $k$, the force coefficient and the error that a region $R$ contributes to it are
\begin{equation}
    \begin{aligned}
        C_k&=A_{\mathrm{ref}}^{-1}\sum_{i\in\mathcal V}A_i\,\mathbf t_i\cdot\mathbf e_k,\\
        \Delta C_k(R)&=A_{\mathrm{ref}}^{-1}\sum_{i\in\mathcal V\cap R}A_i\,(\widehat{\mathbf t}_i-\mathbf t_i)\cdot\mathbf e_k.
    \end{aligned}
    \label{eq:app_force_direction}
\end{equation}
Pressure and shear enter $\mathbf t_i$ with their signs, so they are summed before any absolute value is taken. Over a complete partition $\mathcal P$, the regional errors add up to the error of the integrated coefficient, $\sum_{R\in\mathcal P}\Delta C_k(R)=\widehat C_k-C_k$. Drag corresponds to $k=x$ in \cref{eq:app_force_direction}, where each summand of $\Delta C_x(R)$, with the factor $A_{\mathrm{ref}}^{-1}$ included, is the signed cell contribution $d_i$ of \cref{sec:forces} and $\Delta C_x(R)$ is the regional drag error $\Delta C_d(R)$ of \cref{eq:drag}; \cref{eq:gbw} forms the net drag error $G$, the summed regional drag error $B$, and the cellwise absolute drag error $W$ from these contributions.

One drag count equals 0.001 coefficient units, and multiplying a coefficient by the $qA_{\mathrm{ref}}$ stored for the vehicle gives the physical force. Cohort force errors are reported as the \ac{mae}, the mean of the absolute per-vehicle errors, so errors of opposite sign on different vehicles do not cancel as they would in the absolute value of the mean signed error.

\begin{figure}[t!]
    \centering
    \small
    \includegraphics[width=\linewidth]{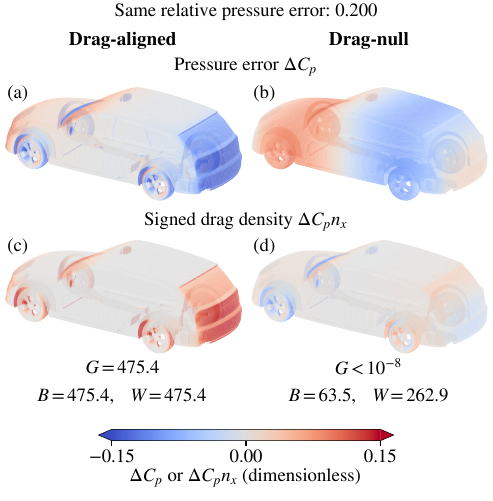}
    \caption{\textbf{Equal pressure norms can produce different drag errors.} Two constructed pressure errors on \dstar E/00001, drag-aligned (left) and drag-null (right), share the relative pressure error $E_{C_p}=0.200$ and leave the shear unchanged. (a,b)~Pressure error $\Delta C_p$. (c,d)~Signed drag density $\Delta C_p n_x$, whose area-weighted integral divided by the reference area is the signed drag error. $G$, $B$, and $W$ are in drag counts, with $B$ on the seven-region partition; the drag-null construction has $G<10^{-8}$ counts. All panels share the color scale $\pm0.15$.}
    \label{fig:app_construction}
\end{figure}

\Cref{fig:app_construction} shows by construction that pressure errors of equal norm can reinforce or cancel in drag. On a single vehicle, we hold the shear and the geometry fixed and scale two pressure errors to the same relative norm. The drag-aligned error is aligned with the streamwise component $n_x$ of the normal, whereas the drag-null error has zero area-weighted projection onto it. The construction illustrates a difference in the force output that is possible at equal field error; it does not estimate how often such a difference occurs among learned predictions.

\paragraph{Cancellation in lift.}
Projecting the same cellwise force errors onto the vertical axis ($k=z$) gives the lift errors for all nine predictors in \cref{tab:scorecard} on the 1400 \dstar and 48 \dml vehicles. Across these 18 evaluations, mean absolute whole-car lift error is 6.5--19.9\% of the mean sum of absolute cellwise lift errors. Opposing errors within individual components cancel 71.2--86.8\% of that cellwise total before the component loads are added (\cref{tab:app_lift_cancellation}).

\subsection{Cancellation Bounds and Output Sensitivity}\label{app:cancellation_bounds}

The ordering $G\leq B\leq W$ of \cref{eq:gbw} follows from the triangle inequality, applied first across regions and then within each region. Refining a partition increases or preserves $B$; a single region gives $B=G$, and one region per cell gives $B=W$.

The summed regional drag error $B$ is also the largest error within a bounded family of region-weighted outputs. When each region $R$ receives a weight $a_R$ of magnitude at most one,
\begin{equation}
    \sup_{|a_R|\leq1}\left|\sum_{R\in\mathcal P}a_R\,\Delta C_d(R)\right|=B,
    \label{eq:app_weighted_family}
\end{equation}
and choosing each $a_R$ as the sign of its regional error attains the supremum. The net drag error $G$ is the member of this family with all weights fixed to one, and the cellwise absolute drag error $W$ is the corresponding supremum when the weights may differ from cell to cell. Because $B$ is only an upper bound on the error of each output in this family, an intended output should also be evaluated directly.

The norm of a pressure error bounds the drag error that it causes but does not determine it. With the shear held fixed, a pressure error $\Delta C_{p,i}=\widehat C_{p,i}-C_{p,i}$ changes the drag coefficient by $\Delta C_d^p=A_{\mathrm{ref}}^{-1}\sum_{i\in\mathcal V}A_i\,\Delta C_{p,i}\,n_{x,i}$, and the weighted Cauchy--Schwarz inequality gives
\begin{equation}
    |\Delta C_d^p|\leq A_{\mathrm{ref}}^{-1}\Bigl(\sum_{i\in\mathcal V}A_i\,n_{x,i}^2\Bigr)^{1/2}\Bigl(\sum_{i\in\mathcal V}A_i\,\Delta C_{p,i}^2\Bigr)^{1/2}.
    \label{eq:app_cancellation_pressure_bound}
\end{equation}
The equal-norm constructions of \cref{fig:app_construction} change the attained drag error by changing the alignment of the pressure error with $n_x$, and both satisfy \cref{eq:app_cancellation_pressure_bound}. Pressure and shear errors may also cancel within the streamwise traction of a single cell, which motivates scoring the two fields separately.

When the three levels serve as training terms with equal loss coefficients, their derivatives differ in sign but not in magnitude. Let $\widetilde G=G/D$, $\widetilde B=B/D$, and $\widetilde W=W/D$ be the levels divided by the common denominator $D=A_{\mathrm{ref}}^{-1}\sum_{i\in\mathcal V}A_i|\mathbf t_i\cdot\mathbf e_x|$, the cellwise absolute streamwise load of the \ac{cfd} reference traction. When the levels are expressed in drag counts or newtons, $D$ is converted in the same way, so the normalized levels do not depend on the unit. Their derivatives with respect to the signed cell contribution $d_i$ are
\begin{equation}
    \begin{aligned}
        \partial_{d_i}\widetilde G&=D^{-1}\operatorname{sgn}\Bigl(\sum_{j\in\mathcal V}d_j\Bigr),\\
        \partial_{d_i}\widetilde B&=D^{-1}\operatorname{sgn}\Bigl(\sum_{j\in\mathcal V\cap R(i)}d_j\Bigr),\\
        \partial_{d_i}\widetilde W&=D^{-1}\operatorname{sgn}(d_i),
    \end{aligned}
    \label{eq:app_level_derivatives}
\end{equation}
where $R(i)$ is the region that contains cell $i$ and a zero argument takes the zero subgradient. At equal loss coefficients, the three derivatives have the same magnitude on every cell where they are nonzero, and their signs are set by the whole surface, the region, and the cell, respectively. This equality of magnitudes holds as long as the three terms use the same expansion from sampled cells to the full surface and the same output transformations. The parameter gradients of the three training objectives, in contrast, can still differ in norm through the model Jacobian and the shared base loss. \Cref{app:force_targets} therefore tests the observed consequences of the three terms without assuming a gradient mechanism.

\subsection{Shear Tangency}\label{app:shear_tangency}

The \emph{tangency violation} $V_{\mathrm{tan}}$ divides the area-weighted absolute normal component of the predicted shear by its area-weighted magnitude,
\begin{equation}
    V_{\mathrm{tan}}=\frac{\sum_{i\in\mathcal V}A_i\,|\widehat{\mathbf C}_{f,i}\cdot\mathbf n_i|}{\sum_{i\in\mathcal V}A_i\,\|\widehat{\mathbf C}_{f,i}\|_2},
    \label{eq:app_tangency}
\end{equation}
so that a predicted shear field tangent to the surface gives $V_{\mathrm{tan}}=0$. The ratio is undefined when the total shear is zero, and tangency alone establishes neither field accuracy nor force accuracy. As a reference level, we evaluate the supplied \ac{cfd} shear field with the same normals; its mean ratio over the 48 \dml evaluation vehicles is 0.02553. \Cref{tab:app_scorecard_full,tab:app_six_splits_matrix} report $V_{\mathrm{tan}}$ for every predictor as a check of whether its predicted shear directions are consistent with the surface normals.

\subsection{Per-Vehicle Scores, Failures, and Aggregation}\label{app:scoring_records}

Every per-vehicle score is stored together with its vehicle identifier, the predictor and weights that produced the prediction, the valid surface, the units, the axis and sign conventions, the region labels, and the normalization. An invalid evaluation keeps its entry with an explicit failure status.

Each cohort mean and each paired interval is computed on the common vehicle set specified for it. Cells and vehicle pairs that share a vehicle are not independent samples. Before aggregation, we check that the regional areas, the regional squared errors, and the signed regional force contributions each sum to their whole-surface value.

\section{Datasets, Splits, and Region Construction}\label{app:data}

This section specifies the vehicle sets of the experiments (\cref{app:splits,app:cohorts}) and the regions on which the regional scores are computed (\cref{app:regions,app:labels,app:targets}). Each dataset has its own region partition. \dstar uses seven nonoverlapping top-level regions; \dml uses nine, because it keeps the exhaust and the control surfaces as separate regions. When regional force errors are summed, a subregion and its parent region never both enter the sum. Each evaluation stores the original cell order, the cell areas, the valid mask, and the origin of the region labels. The division of the surface area among the regions is a property of the geometry and does not depend on the errors of any predictor.

\subsection{Datasets and Fixed Splits}\label{app:splits}

The main controlled training experiments use the surface pressure and wall shear stress of \dstar~\cite{qiu2025drivaerstar} on its three body styles, estateback (E), fastback (F), and notchback (N). We fix the split lists and verify against the loaded dataset cache that the training, validation, and test identifiers of each split are disjoint. \Cref{tab:app_splits_counts} lists the splits, which cover random sampling, three settings that each hold out one body style, and extrapolation in two \ac{cad} parameters, the car size and the trunk-lid $x$ parameter. Within each split, the three adapted predictors use the same vehicle identifiers. On the random split, all nine predictors share a budget of 2000 training and 201 validation vehicles that is fixed for this study, and every matched continuation keeps these identifiers.

\begin{table}[t!]
    \centering
    \small
    \caption{\textbf{Fixed \dstar splits of the controlled training experiments.} Entries are numbers of vehicles, not surface cells. E, F, and N denote the estateback, fastback, and notchback body styles.}
    \label{tab:app_splits_counts}
    \setlength{\tabcolsep}{2.4pt}
    \begin{tabular*}{\columnwidth}{@{\extracolsep{\fill}}lrrr@{}}
        \toprule
        Split & Training & Validation & Test \\
        \midrule
        Random & 2000 & 201 & 1400 \\
        Leave E out & 2000 & 200 & 510 \\
        Leave F out & 2000 & 200 & 480 \\
        Leave N out & 2000 & 200 & 410 \\
        \acs{cad} extrapolation: car size & 2000 & 200 & 2788 \\
        \acs{cad} extrapolation: trunk-lid $x$ & 2001 & 200 & 2794 \\
        \bottomrule
    \end{tabular*}
\end{table}

Two further \dstar vehicle sets serve specific studies. The few-shot experiments (\cref{app:few_shot}) all use the same background of 2000 fastback and notchback training vehicles, to which they add nested sets of $k\in\{0,10,50,200\}$ estateback training vehicles. They select checkpoints on a validation set of 200 vehicles of the background styles and are all tested on one fixed set of 510 estateback vehicles, which are excluded from both training and checkpoint selection. The pressure-perturbation study (\cref{app:perturbations}) uses a separate fixed cohort of 200 vehicles, of which 73 are estateback, 69 fastback, and 58 notchback.

\dml~\cite{ashton2024drivaerml} is the second benchmark dataset. The main comparison on it scores all nine predictors on the same 48 vehicles of the NVIDIA evaluation split~\cite{tangsali2025benchmarking}. The three adapted predictors and AB-UPT in its tutorial configuration~\cite{alkin2025abupt} are retrained on the corresponding training split, whereas the other predictors use released weights.

\subsection{Cohort Relations}\label{app:cohorts}

Each group of experiments is evaluated on a fixed set of vehicles, and several groups share one set. The main comparison (\cref{tab:scorecard}) uses the 1400 test vehicles of the \dstar random split and the 48 \dml evaluation vehicles. Continuations on the random split use the same 201 validation and 1400 test vehicles as their starting models. Continuations on the leave-E-out and leave-F-out splits keep the 200 validation vehicles and the 510 or 480 test vehicles of their split. The six display vehicles (\cref{app:fields}) and the 24-vehicle set used for wheel sections (\cref{app:wheel_sensitivity}) are subsets chosen for inspecting fields, and statistics on them do not replace results on the complete test set. The few-shot and seed comparisons, which come from earlier experiments, keep the cohorts listed with their results (\cref{app:few_shot,app:seeds}). Every mean, interval, and plot states the vehicle set on which it is computed.

\subsection{Region Definitions and Masks}\label{app:regions}

\dstar surfaces carry \ac{cad} part labels. Their seven top-level regions are rear base, wheels, underbody, mirrors, front intake, engine bay, and remaining body. The assignment of cells to regions combines the part labels with geometric refinement rules that are fixed in a versioned configuration. The rear-base mask keeps the downstream-facing cells with a body or rear-style label in the last quarter of the vehicle length, namely those whose normalized streamwise position $x_n=(x-x_{\min})/(x_{\max}-x_{\min})$, measured between the bounds of the valid cells, satisfies $x_n\geq0.75$ and whose inward unit normal has the streamwise component $n_x\leq-0.5$. Other named subregions and variants of the rear-base cut are kept as separate views for sensitivity analysis and are never added to their parent regions in a sum of regional force errors.

Regional scores apply the global definitions to one region at a time. For each region $R$, we store its area fraction and its cell count and restrict the field-error formulas of \cref{sec:fields} to $\mathcal V\cap R$. A regional relative error is therefore normalized by the reference norm of that region, and the region with the largest relative error need not be the region with the largest regional \ac{rmse}. The signed force errors of all seven regions are reported separately. Because the labeled regions form a disjoint partition, we check that these regional errors sum to the global signed force error.

\subsection{\texorpdfstring{\acs{cad}}{CAD} Labels and Label-Transfer Consistency}\label{app:labels}

Region labels come from \ac{cad} parts on \dstar and from a geometric label transfer on \dml. On \dstar, the wheels combine the front and rear wheel parts, the underbody is the corresponding \ac{cad} part, and the rear base refines the body and rear-style labels by streamwise position and surface orientation (\cref{app:regions}). The mirror, front-intake, and engine-bay regions complete the partition, and the remaining body contains every cell outside the other top-level regions.

\paragraph{Geometric audit of the label transfer.}
On \dml, each \ac{cfd} cell takes the label of the labeled STL triangle with the nearest centroid (\cref{sec:regional}). We audit this assignment on all 48 \dml evaluation vehicles against an alternative rule, the label at the closest point on the complete labeled STL surface. For each vehicle and each region of the original assignment, we draw 4096 valid cells independently and with replacement, with probability proportional to cell area. This gives $1{,}769{,}472$ draws across the nine regions. The fraction of draws on which the two rules agree estimates the share of the area of the original region that keeps its label. \Cref{tab:app_labels_agreement} reports the mean and the minimum of this fraction over vehicles, together with the distance from the cells to the nearest STL surface. Before the comparison, we reproduce the original labeling with its 49 parts and the regional areas used in the benchmark. The bounds of the full vehicle, the \ac{cfd} normals, and the geometric rule for the rear base stay fixed, and no original prediction, mask, or score changes.

\begin{table}[t!]
    \centering
    \small
    \caption{\textbf{Geometric consistency of the label transfer on the 48 \dml evaluation vehicles.} Agreement is the area share of each original region that keeps its label under the alternative closest-surface transfer; it compares two transfer rules and is not measured against an independent semantic ground truth. Mean and minimum are taken over vehicles. The distance columns give the median over vehicles of the median and of the 99th-percentile nearest-surface distance of each vehicle.}
    \label{tab:app_labels_agreement}
    \setlength{\tabcolsep}{2.4pt}
    \begin{tabular*}{\columnwidth}{@{\extracolsep{\fill}}lrrrr@{}}
        \toprule
        & \multicolumn{2}{c}{Agreement (\%)} & \multicolumn{2}{c}{Distance (mm)} \\
        \cmidrule(lr){2-3} \cmidrule(l){4-5}
        Original region & Mean & Minimum & Median & \makecell[r]{99th\\percentile} \\
        \midrule
        Rear base & 99.999 & 99.976 & 0.0357 & 0.1103 \\
        Wheels & 99.610 & 99.268 & 0.0233 & 0.2145 \\
        Underbody & 99.206 & 98.853 & 0.0182 & 0.3606 \\
        Mirrors & 97.715 & 95.215 & 0.0049 & 0.0699 \\
        Exhaust & 96.906 & 96.313 & 0.0351 & 0.1639 \\
        Engine bay & 95.462 & 94.360 & 0.0071 & 0.2623 \\
        Front intake & 95.844 & 93.604 & 0.0335 & 0.1511 \\
        Control surfaces & 80.983 & 77.222 & 0.0009 & 0.0455 \\
        Remaining body & 99.681 & 99.390 & 0.0371 & 0.1019 \\
        \bottomrule
    \end{tabular*}
\end{table}

Wheel agreement is high on all 48 vehicles, with a minimum of 99.268\%. The control-surface region is more sensitive to the transfer rule, with a mean agreement of 80.983\%. These results assess geometric correspondence; they do not show whether model errors remain stable after relabeling. The stored audit results cover all nine regions and include the confusion matrix of every vehicle and both distance distributions.

\paragraph{Sensitivity of full-surface scores to the label transfer.}
A second check rescores two predictors under the alternative rule. We transfer the label at the closest point of the STL surface to every valid original \ac{cfd} cell of the 48 \dml evaluation vehicles and hold the vehicle bounds, the normals, the rear-base rule, and the stored predictions of FIGConvNet and X-MeshGraphNet fixed. Before scoring with the alternative labels, we reproduce the original pressure \ac{rmse}, relative error, and regional force scores. The net drag error $G$ and the cellwise absolute drag error $W$ do not depend on the labels and remain identical. Both partitions satisfy force closure. The comparison thus changes the geometric transfer, not the underlying part taxonomy or the predictions.

\Cref{tab:app_labels_fig,tab:app_labels_xmgn} compare the regional scores under both assignments. The pressure-error concentrations at the wheels and the front intake persist for both predictors. The mean summed regional drag error $B$ changes from 13.639 to 13.741 drag counts for FIGConvNet ($+0.75$\%) and from 55.753 to 56.032 counts for X-MeshGraphNet ($+0.50$\%). At the component level, the control-surface drag error increases by 0.048 drag counts for FIGConvNet and 0.102 counts for X-MeshGraphNet. This check covers the actual prediction errors of these two predictors on all 48 vehicles; it does not recompute the attribution of the \ac{sse} to reconstruction error in \cref{app:sources}, and it does not rescore the other seven predictors.

\begin{table}[t!]
    \centering
    \small
    \caption{\textbf{Sensitivity of FIGConvNet regional scores to the label transfer on the 48 \dml evaluation vehicles.} Each entry gives the score under the original nearest-centroid assignment and, after the slash, the score under the closest-surface assignment. The two ratio columns give the median regional-to-global ratio of the pressure \acs{rmse} and of the relative pressure error; the drag error is the mean absolute regional drag error in counts.}
    \label{tab:app_labels_fig}
    \setlength{\tabcolsep}{2.4pt}
    \begin{tabular*}{\columnwidth}{@{\extracolsep{\fill}}lrrr@{}}
        \toprule
        Region & \makecell{\acs{rmse}\\ratio} & \makecell{Relative-error\\ratio} & \makecell{Drag error\\(counts)} \\
        \midrule
        Rear base & 0.434/0.434 & 1.766/1.766 & 3.343/3.343 \\
        Wheels & 1.275/1.277 & 1.081/1.081 & 1.410/1.410 \\
        Underbody & 0.767/0.755 & 1.067/1.035 & 2.456/2.448 \\
        Mirrors & 3.200/3.215 & 1.032/1.033 & 1.807/1.844 \\
        Exhaust & 0.929/0.923 & 1.438/1.441 & 0.349/0.361 \\
        Engine bay & 0.503/0.506 & 0.588/0.590 & 0.245/0.261 \\
        Front intake & 3.249/3.294 & 1.324/1.337 & 1.591/1.574 \\
        Control surfaces & 0.354/0.318 & 0.355/0.320 & 0.212/0.260 \\
        Remaining body & 0.933/0.945 & 0.894/0.908 & 2.228/2.241 \\
        \bottomrule
    \end{tabular*}
\end{table}

\begin{table}[t!]
    \centering
    \small
    \caption{\textbf{Sensitivity of X-MeshGraphNet regional scores to the label transfer on the 48 \dml evaluation vehicles.} Each entry gives the score under the original nearest-centroid assignment and, after the slash, the score under the closest-surface assignment. The two ratio columns give the median regional-to-global ratio of the pressure \acs{rmse} and of the relative pressure error; the drag error is the mean absolute regional drag error in counts.}
    \label{tab:app_labels_xmgn}
    \setlength{\tabcolsep}{2.4pt}
    \begin{tabular*}{\columnwidth}{@{\extracolsep{\fill}}lrrr@{}}
        \toprule
        Region & \makecell{\acs{rmse}\\ratio} & \makecell{Relative-error\\ratio} & \makecell{Drag error\\(counts)} \\
        \midrule
        Rear base & 0.287/0.287 & 1.114/1.114 & 4.461/4.461 \\
        Wheels & 1.308/1.309 & 1.070/1.070 & 10.305/10.307 \\
        Underbody & 0.799/0.806 & 1.075/1.083 & 9.513/9.735 \\
        Mirrors & 1.575/1.556 & 0.509/0.503 & 0.550/0.549 \\
        Exhaust & 0.528/0.517 & 0.823/0.803 & 0.282/0.342 \\
        Engine bay & 0.322/0.324 & 0.385/0.386 & 0.292/0.276 \\
        Front intake & 4.505/4.592 & 1.859/1.893 & 12.246/12.226 \\
        Control surfaces & 0.431/0.437 & 0.419/0.434 & 0.842/0.944 \\
        Remaining body & 0.874/0.873 & 0.832/0.827 & 17.264/17.192 \\
        \bottomrule
    \end{tabular*}
\end{table}

\subsection{Reference Targets and Region Relevance}\label{app:targets}

We report two quantities for each region, its field error (\cref{app:ratios}) and its reference load (\cref{app:wheel_partition,app:component_gaps}). A \ac{cad} part defines the cells that enter a regional measurement. On these cells, the regional field error quantifies local prediction accuracy, whereas the component load computed from the \ac{cfd} reference connects the region to a physical output. Error concentration and load magnitude thus describe different aspects of the same region.

\section{Complete Benchmark Results}\label{app:results}

This section reports the complete results behind the benchmark comparison of \cref{sec:global}. It gives the scorecard of all 18 evaluations together with the published values (\cref{app:scorecard}) and evaluates the adapted predictors on six \dstar splits (\cref{app:six_splits}), in a few-shot setting (\cref{app:few_shot}), and with additional network seeds (\cref{app:seeds}). It then reports the drag-error levels on \dml with intervals (\cref{app:force_intervals}) and compares the orders of the predictors by pressure error and by drag error on both datasets (\cref{app:force_intervals,app:orderings}).

Every table states the set of vehicles on which its rows are computed, and every row uses the stored predictions of one set of trained weights. The labels TR(ad.), PN(ad.), and CGPT(ad.) denote the adapted predictors, namely the adapted Transolver, the adapted PointNet, and the compact GNOT, whereas a label without this suffix, such as TR, denotes a released architecture. A superscript $r$ marks weights from an earlier training run. Their predictions are scored with the same protocol as all other rows (\cref{app:software}). \Cref{app:impl} gives the training recipes.

\subsection{Complete Scorecard and Published Values}\label{app:scorecard}

The dynamic pressure is 1000\,Pa for \dstar and 756.177\,Pa for \dml, as in \cref{sec:fields}.

\Cref{tab:app_scorecard_full} compares the 18 evaluations on their respective test sets. The median wheel-to-global pressure \ac{rmse} ratio exceeds one in all 18 area-weighted evaluations in \cref{sec:global}. Both terms of the ratio use surface area. With equal weights on valid cells, the ratio remains above one for all nine predictors on \dstar and seven on \dml. On \dml, the wheels account for 17.3\% of the surface area and 63.6\% of the cells on average. The electronic table gives both ratios and squared-error shares for every region. On \dstar, Transolver, GeoTransolver and AB-UPT have the three highest area-weighted ratios (1.726--1.791) and the three lowest absolute wheel-pressure errors (0.07114--0.07162 in $C_p$ units). The ratio locates a weakness within a predictor. Absolute error compares predictors for a given component (\cref{app:component_gaps}).

\begin{table*}[t!]
    \centering
    \small
    \caption{\textbf{Complete scorecard of the 18 evaluations with published values.} Predictor labels follow \cref{tab:scorecard}. Origin identifies adapted, retrained or released weights. Unw.\ is the per-vehicle relative $L_2$ pressure error with equal weights on valid positive-area cells. $E_{C_p}$ and $E_{\mathbf C_f}$ use surface area. Wheel columns give median area-weighted wheel-pressure \acs{rmse} ($C_p$ units) and median wheel-to-global pressure \acs{rmse} ratios under area or equal cell weights. $G$ and $W$ are mean net and cellwise absolute drag errors, and $V_{\mathrm{tan}}$ is the tangency violation (\cref{app:shear_tangency}). Paper quotes published values for context (\cref{app:artifacts}). N/A denotes an adapted recipe and n.v.\ a configuration without a verified published value. The three entries marked $\dagger$ come from Table~1 of the NVIDIA benchmark~\cite{tangsali2025benchmarking}. Published XMGN uses 4.5 million points versus our 3.5 million, and published DoMINO uses the coupled model versus our surface model. The FIG score difference alone does not establish a checkpoint mismatch.}
    \label{tab:app_scorecard_full}
    \setlength{\tabcolsep}{1.9pt}
    \begin{tabular*}{\textwidth}{@{\extracolsep{\fill}}lrrrrrrrrrrrrr@{}}
        \toprule
        \multicolumn{4}{c}{Evaluation} & \multicolumn{1}{c}{Published} & \multicolumn{3}{c}{Global field error} & \multicolumn{3}{c}{Wheel pressure} & \multicolumn{2}{c}{Drag error (counts)} & \multicolumn{1}{c}{Tangency} \\
        \cmidrule(lr){1-4}\cmidrule(lr){5-5}\cmidrule(lr){6-8}\cmidrule(lr){9-11}\cmidrule(lr){12-13}\cmidrule(lr){14-14}
        Predictor & Origin & Dataset & Vehicles & Paper & Unw. & $E_{C_p}$ & $E_{\mathbf C_f}$ & \acs{rmse} & Area & Cell & $G$ & $W$ & $V_{\mathrm{tan}}$ \\
        \midrule
        TR(ad.)~\cite{wu2024transolver} & adapted & \dstar & 1400 & N/A & 0.2606 & 0.1798 & 0.2379 & 0.08595 & 1.670 & 1.224 & 8.33 & 186.32 & 0.0413 \\
        TR(ad.) & adapted & \dml & 48 & N/A & 0.2497 & 0.1909 & 0.2932 & 0.08283 & 1.388 & 1.056 & 10.51 & 198.51 & 0.0595 \\
        PN(ad.)~\cite{qi2017pointnet} & adapted & \dstar & 1400 & N/A & 0.2856 & 0.2037 & 0.2458 & 0.09738 & 1.671 & 1.238 & 10.62 & 212.64 & 0.0406 \\
        PN(ad.) & adapted & \dml & 48 & N/A & 0.3096 & 0.2304 & 0.3013 & 0.10379 & 1.386 & 1.073 & 23.68 & 230.17 & 0.0545 \\
        CGPT(ad.)~\cite{hao2023gnot} & adapted & \dstar & 1400 & N/A & 0.3562 & 0.2575 & 0.3876 & 0.11791 & 1.599 & 1.186 & 47.04 & 275.71 & 0.1395 \\
        CGPT(ad.) & adapted & \dml & 48 & N/A & 0.3169 & 0.2694 & 0.4616 & 0.11175 & 1.290 & 1.028 & 51.01 & 295.25 & 0.1291 \\
        TR & retrained & \dstar & 1400 & n.v. & 0.1960 & 0.1418 & 0.1905 & 0.07114 & 1.746 & 1.281 & 6.92 & 139.94 & 0.0130 \\
        TR & released & \dml & 48 & n.v. & 0.0424 & 0.0456 & 0.0717 & 0.01877 & 1.335 & 1.069 & 3.07 & 48.46 & 0.0294 \\
        GeoTR~\cite{adams2025geotransolver} & retrained & \dstar & 1400 & n.v. & 0.1969 & 0.1438 & 0.1940 & 0.07126 & 1.726 & 1.275 & 10.94 & 143.33 & 0.0158 \\
        GeoTR & released & \dml & 48 & n.v. & 0.0368 & 0.0377 & 0.0599 & 0.01695 & 1.416 & 1.103 & 2.35 & 38.95 & 0.0271 \\
        XMGN~\cite{nabian2024xmeshgraphnet} & retrained & \dstar & 1400 & n.v. & 0.4008 & 0.3373 & 0.3355 & 0.14934 & 1.523 & 1.121 & 35.48 & 301.12 & 0.0720 \\
        XMGN & released & \dml & 48 & $0.14^\dagger$ & 0.2704 & 0.2504 & 0.2741 & 0.11046 & 1.308 & 0.962 & 29.15 & 240.20 & 0.0333 \\
        FIG~\cite{choy2025figconvnet} & retrained & \dstar & 1400 & n.v. & 0.2502 & 0.1879 & 0.2580 & 0.08670 & 1.630 & 1.234 & 12.51 & 202.79 & 0.0741 \\
        FIG & released & \dml & 48 & $0.21^\dagger$ & 0.2022 & 0.1434 & 0.2102 & 0.05871 & 1.275 & 0.984 & 5.44 & 127.02 & 0.0587 \\
        DoMINO~\cite{ranade2025domino} & retrained & \dstar & 1400 & n.v. & 0.2293 & 0.1786 & 0.3695 & 0.08710 & 1.702 & 1.291 & 14.49 & 192.63 & 0.0295 \\
        DoMINO & released & \dml & 48 & $0.10^\dagger$ & 0.1859 & 0.1114 & 0.1442 & 0.05568 & 1.580 & 1.167 & 4.35 & 97.60 & 0.0311 \\
        AB(tut.)~\cite{alkin2025abupt} & retrained & \dstar & 1400 & n.v. & 0.1978 & 0.1397 & 0.2012 & 0.07162 & 1.791 & 1.272 & 7.58 & 138.25 & 0.0315 \\
        AB(tut.) & retrained & \dml & 48 & n.v. & 0.0446 & 0.0536 & 0.0908 & 0.02122 & 1.213 & 1.007 & 2.72 & 56.11 & 0.0372 \\
        \bottomrule
    \end{tabular*}
\end{table*}

\subsection{Adapted Predictors on Six \dstar Splits}\label{app:six_splits}

\Cref{tab:app_six_splits_matrix} extends the comparison of field and drag errors from the random split to the splits that hold out a body style or extrapolate in a \ac{cad} parameter (\cref{app:splits}). The three adapted predictors are scored with the same definitions on the complete test set of each fixed split, which gives 18 combinations of predictor and split.

\begin{table}[t]
    \centering
    \small
    \caption{\textbf{Adapted predictors on the six fixed \dstar splits.} Each predictor is scored on all $n$ test vehicles of the split, and the splits that leave out E, F, or N hold out the estateback, fastback, or notchback body style. $G$ and $W$ are the mean net and cellwise absolute drag errors in drag counts, and $V_{\mathrm{tan}}$ is the tangency violation. A superscript $r$ marks a model from an earlier training run; all rows are scored with the same protocol.}
    \label{tab:app_six_splits_matrix}
    \setlength{\tabcolsep}{2.4pt}
    \begin{tabular*}{\columnwidth}{@{\extracolsep{\fill}}lrrrrr@{}}
        \toprule
        Predictor & $E_{C_p}$ & $E_{\mathbf C_f}$ & $G$ & $W$ & $V_{\mathrm{tan}}$ \\
        \midrule
        \multicolumn{6}{@{}l}{\textit{Random split ($n=1400$)}} \\
        TR(ad.) & 0.1798 & 0.2379 & 8.33 & 186.32 & 0.0413 \\
        PN(ad.) & 0.2037 & 0.2458 & 10.62 & 212.64 & 0.0406 \\
        CGPT(ad.) & 0.2575 & 0.3876 & 47.04 & 275.71 & 0.1395 \\
        \midrule
        \multicolumn{6}{@{}l}{\textit{Leave E out ($n=510$)}} \\
        TR(ad.)$^{r}$ & 0.2789 & 0.2560 & 11.81 & 231.01 & 0.0433 \\
        PN(ad.) & 0.2715 & 0.2604 & 15.72 & 244.25 & 0.0421 \\
        CGPT(ad.)$^{r}$ & 0.3533 & 0.3839 & 36.36 & 335.05 & 0.1373 \\
        \midrule
        \multicolumn{6}{@{}l}{\textit{Leave F out ($n=480$)}} \\
        TR(ad.)$^{r}$ & 0.1835 & 0.2389 & 10.98 & 190.67 & 0.0425 \\
        PN(ad.) & 0.2184 & 0.2496 & 14.85 & 223.90 & 0.0399 \\
        CGPT(ad.)$^{r}$ & 0.2628 & 0.3741 & 31.17 & 283.82 & 0.1342 \\
        \midrule
        \multicolumn{6}{@{}l}{\textit{Leave N out ($n=410$)}} \\
        TR(ad.)$^{r}$ & 0.1911 & 0.2443 & 8.16 & 197.97 & 0.0436 \\
        PN(ad.) & 0.2203 & 0.2510 & 12.05 & 227.07 & 0.0412 \\
        CGPT(ad.) & 0.2788 & 0.3759 & 38.32 & 292.54 & 0.1276 \\
        \midrule
        \multicolumn{6}{@{}l}{\textit{\acs{cad} extrapolation, car size ($n=2788$)}} \\
        TR(ad.) & 0.2019 & 0.2500 & 10.42 & 215.42 & 0.0534 \\
        PN(ad.)$^{r}$ & 0.2321 & 0.2611 & 13.34 & 249.51 & 0.0526 \\
        CGPT(ad.) & 0.2873 & 0.4029 & 34.20 & 319.19 & 0.1540 \\
        \midrule
        \multicolumn{6}{@{}l}{\textit{\acs{cad} extrapolation, trunk-lid $x$ ($n=2794$)}} \\
        TR(ad.)$^{r}$ & 0.1764 & 0.2349 & 9.14 & 183.82 & 0.0411 \\
        PN(ad.)$^{r}$ & 0.2059 & 0.2454 & 11.93 & 214.77 & 0.0399 \\
        CGPT(ad.) & 0.2645 & 0.3698 & 44.43 & 283.31 & 0.1310 \\
        \bottomrule
    \end{tabular*}
\end{table}

\subsection{Nested Few-Shot Evaluations}\label{app:few_shot}

The few-shot study tests how additional training vehicles of the target body style change the field and drag errors. Each adapted predictor is trained on the same 2000 fastback and notchback vehicles plus $k$ estateback vehicles from nested sets and is evaluated on the 510 estateback test vehicles (\cref{app:splits}). \Cref{tab:app_few_shot_grid} lists all four values of $k$ for each predictor. From $k=0$ to $k=10$, the pressure error $E_{C_p}$ of the adapted Transolver and the compact GNOT falls while their net drag error $G$ rises, from 14.35 to 18.82 drag counts and from 17.73 to 48.33 counts, respectively, whereas both errors fall for the adapted PointNet.

\begin{table}[t]
    \centering
    \small
    \caption{\textbf{Nested few-shot evaluations.} Each predictor is trained on the same 2000 fastback and notchback vehicles plus $k$ estateback vehicles, and all rows are evaluated on the same 510 estateback test vehicles. $G$ and $W$ are the mean net and cellwise absolute drag errors in drag counts. A superscript $r$ marks a model from an earlier training run.}
    \label{tab:app_few_shot_grid}
    \setlength{\tabcolsep}{2.4pt}
    \begin{tabular*}{\columnwidth}{@{\extracolsep{\fill}}lrrrrr@{}}
        \toprule
        Predictor & $k$ & $E_{C_p}$ & $E_{\mathbf C_f}$ & $G$ & $W$ \\
        \midrule
        TR(ad.)$^{r}$ & 0 & 0.2476 & 0.2540 & 14.35 & 223.56 \\
        TR(ad.)$^{r}$ & 10 & 0.2003 & 0.2424 & 18.82 & 208.09 \\
        TR(ad.)$^{r}$ & 50 & 0.1906 & 0.2428 & 13.64 & 200.10 \\
        TR(ad.)$^{r}$ & 200 & 0.1815 & 0.2358 & 11.21 & 188.91 \\
        PN(ad.) & 0 & 0.2768 & 0.2623 & 18.86 & 249.43 \\
        PN(ad.) & 10 & 0.2316 & 0.2552 & 13.05 & 234.66 \\
        PN(ad.) & 50 & 0.2198 & 0.2511 & 13.71 & 226.88 \\
        PN(ad.) & 200 & 0.2107 & 0.2467 & 12.80 & 218.47 \\
        CGPT(ad.) & 0 & 0.4436 & 0.4056 & 17.73 & 348.02 \\
        CGPT(ad.) & 10 & 0.3071 & 0.3796 & 48.33 & 313.68 \\
        CGPT(ad.) & 50 & 0.2694 & 0.3903 & 67.29 & 285.66 \\
        CGPT(ad.) & 200 & 0.2614 & 0.3857 & 52.34 & 279.43 \\
        \bottomrule
    \end{tabular*}
\end{table}

\subsection{Independent Training Runs}\label{app:seeds}

This subsection repeats the few-shot comparison and the regional diagnosis with additional network seeds. A network seed sets the random initialization and the training order of a predictor trained from scratch, whereas a continuation seed varies only the continuation of a fixed starting model (\cref{app:guidance_training}).

\paragraph{Few-shot comparison.}
\Cref{tab:app_seeds_repeats} repeats the settings $k=0$ and $k=10$ of \cref{app:few_shot} for two independent fits (A and B) of the adapted Transolver, on the same 510 estateback test vehicles as in \cref{tab:app_few_shot_grid}. Both fits reproduce the direction of the two changes: the mean pressure error $E_{C_p}$ falls while the mean net drag error $G$ rises, from 14.27 to 24.28 drag counts for fit A and from 19.46 to 19.86 counts for fit B.

\begin{table}[t]
    \centering
    \small
    \caption{\textbf{Few-shot comparison of $k=0$ and $k=10$ across two independent fits.} Each row is the adapted Transolver, TR(ad.), trained on the 2000 fastback and notchback training vehicles plus $k$ estateback vehicles, and evaluated on the same 510 estateback test vehicles as in \cref{tab:app_few_shot_grid}. $G$ and $W$ are the mean net and cellwise absolute drag errors in drag counts.}
    \label{tab:app_seeds_repeats}
    \setlength{\tabcolsep}{2.4pt}
    \begin{tabular*}{\columnwidth}{@{\extracolsep{\fill}}lrrrrr@{}}
        \toprule
        Setting & Fit & $E_{C_p}$ & $E_{\mathbf C_f}$ & $G$ & $W$ \\
        \midrule
        $k=0$ & A & 0.2613 & 0.2586 & 14.27 & 231.63 \\
        $k=10$ & A & 0.1975 & 0.2431 & 24.28 & 208.42 \\
        $k=0$ & B & 0.2634 & 0.2697 & 19.46 & 233.39 \\
        $k=10$ & B & 0.1971 & 0.2439 & 19.86 & 206.68 \\
        \bottomrule
    \end{tabular*}
\end{table}

\paragraph{Regional diagnosis across independent fits.}
The concentration of pressure error on the wheels persists across three independent fits of the adapted PointNet. Two further models are trained from scratch with the same 2000 training, 201 validation, and 1400 test vehicles, the same normalization, and the same recipe (\cref{tab:app_recipes_adapted}) as the original model. Both runs reach the limit of sixty epochs without triggering early stopping, which has a patience of twelve epochs, and the checkpoint with the lowest global validation loss is evaluated. For each fit, the wheel-pressure \ac{rmse} exceeds the whole-surface value on all 1400 test vehicles, and the median wheel-to-global ratio lies between 1.658 and 1.671 (\cref{tab:app_pointnet_seeds}). Across fits, the net force error $G$ ranges from 21.06\,N to 22.41\,N.

\begin{table}[t]
    \centering
    \small
    \caption{\textbf{Regional diagnosis of the adapted PointNet across three independent fits.} Each row is the adapted PointNet trained from scratch on the random \dstar split and scored on the same 1400 test vehicles. Original denotes the PN(ad.) model in \cref{tab:scorecard}. Wheel/global \acs{rmse} is the median over vehicles of the ratio of wheel to whole-surface pressure \acs{rmse}. $G$, $B$, and $W$ are the mean net, summed regional, and cellwise absolute streamwise-force errors in N, whereas \cref{tab:scorecard} reports them in drag counts.}
    \label{tab:app_pointnet_seeds}
    \setlength{\tabcolsep}{2.4pt}
    \begin{tabular*}{\columnwidth}{@{\extracolsep{\fill}}rrrrr@{}}
        \toprule
        Fit & \makecell{Wheel/global\\\acs{rmse}} & $G$ & $B$ & $W$ \\
        \midrule
        Original & 1.671 & 21.24 & 47.20 & 428.91 \\
        A & 1.666 & 22.41 & 47.46 & 431.77 \\
        B & 1.658 & 21.06 & 46.25 & 431.92 \\
        \bottomrule
    \end{tabular*}
\end{table}

\subsection{Drag-Error Levels and Intervals on \dml}\label{app:force_intervals}

\Cref{tab:app_force_intervals_levels} reports the three drag-error levels of \cref{eq:gbw} for all nine predictors on the same 48 \dml evaluation vehicles. The mean net drag error $G$, the mean summed regional drag error $B$, and the mean cellwise absolute drag error $W$ each carry a 95\% bootstrap \ac{ci} over vehicles.

\begin{table}[t]
    \centering
    \small
    \caption{\textbf{Drag-error levels of the nine predictors on the 48 \dml evaluation vehicles.} Entries are the mean $G$, $B$, and $W$ in drag counts, each with a 95\% bootstrap \acs{ci} over vehicles from 10,000 draws. The intervals condition on the trained weights.}
    \label{tab:app_force_intervals_levels}
    \setlength{\tabcolsep}{2.4pt}
    \begin{tabular*}{\columnwidth}{@{\extracolsep{\fill}}lrrr@{}}
        \toprule
        Predictor & \makecell{$G$\\{[95\% \acs{ci}]}} & \makecell{$B$\\{[95\% \acs{ci}]}} & \makecell{$W$\\{[95\% \acs{ci}]}} \\
        \midrule
        TR & \makecell[r]{3.07\\{[2.45, 3.75]}} & \makecell[r]{5.71\\{[5.10, 6.37]}} & \makecell[r]{48.46\\{[45.98, 51.16]}} \\
        GeoTR & \makecell[r]{2.35\\{[1.87, 2.85]}} & \makecell[r]{4.43\\{[3.96, 4.91]}} & \makecell[r]{38.95\\{[36.60, 41.50]}} \\
        FIG & \makecell[r]{5.44\\{[4.29, 6.61]}} & \makecell[r]{13.64\\{[12.51, 14.74]}} & \makecell[r]{127.02\\{[124.02, 130.03]}} \\
        DoMINO & \makecell[r]{4.35\\{[3.36, 5.39]}} & \makecell[r]{11.46\\{[10.21, 12.79]}} & \makecell[r]{97.60\\{[94.43, 100.75]}} \\
        XMGN & \makecell[r]{29.15\\{[23.24, 35.38]}} & \makecell[r]{55.75\\{[51.53, 60.28]}} & \makecell[r]{240.20\\{[231.92, 248.25]}} \\
        TR(ad.) & \makecell[r]{10.51\\{[8.40, 12.64]}} & \makecell[r]{25.14\\{[22.36, 28.02]}} & \makecell[r]{198.51\\{[194.05, 202.94]}} \\
        PN(ad.) & \makecell[r]{23.68\\{[18.58, 28.92]}} & \makecell[r]{33.92\\{[30.02, 37.98]}} & \makecell[r]{230.17\\{[222.82, 237.52]}} \\
        CGPT(ad.) & \makecell[r]{51.01\\{[45.05, 56.80]}} & \makecell[r]{69.91\\{[65.89, 73.81]}} & \makecell[r]{295.25\\{[287.67, 302.92]}} \\
        AB(tut.) & \makecell[r]{2.72\\{[2.22, 3.24]}} & \makecell[r]{6.29\\{[5.67, 6.97]}} & \makecell[r]{56.11\\{[53.94, 58.40]}} \\
        \bottomrule
    \end{tabular*}
\end{table}

The orders of the predictors by pressure error and by drag error nearly coincide on \dml. Of the 36 pairs of predictors, the order by mean $E_{C_p}$ and the order by mean $G$ agree for 35 pairs and reverse for one: the retrained AB-UPT has a higher pressure error but a lower drag error than the released Transolver. Their paired difference in drag error, AB-UPT minus Transolver, is $-0.356$ drag counts with a 95\% interval over vehicles of [$-1.140$, $+0.366$] (\cref{app:statistics}). The interval contains zero, so the reversed order of the means does not establish a drag advantage of AB-UPT.

\subsection{Pressure and Drag Orderings on \dstar}\label{app:orderings}

All nine \dstar predictors are scored on the same 1400 test vehicles, so every pair can be ordered by the mean area-weighted pressure error $E_{C_p}$ and by the mean net drag error $G$ on identical vehicles. \Cref{tab:app_orderings_matrix} records for all 36 distinct pairs whether the two orders agree. They agree for 28 pairs and reverse for eight. The matrix describes these trained models on fixed test vehicles; it does not treat the nine predictors as independent samples of architectures, and its 36 comparisons are not hypothesis tests adjusted for multiplicity.

\begin{table*}[t]
    \centering
    \small
    \caption{\textbf{Agreement of the pressure and drag orderings for all pairs of \dstar predictors.} For each pair, A indicates that the order by mean $E_{C_p}$ and the order by mean $G$ on all 1400 test vehicles agree, and R that they are reversed. The symmetric matrix lists each of the 36 distinct pairs twice, and dashes mark the diagonal. The suffix ad.\ marks the adapted predictors, and the other six labels denote released architectures retrained on \dstar, with DoMINO standing for its surface model.}
    \label{tab:app_orderings_matrix}
    \setlength{\tabcolsep}{2pt}
    \begin{tabular*}{\textwidth}{@{\extracolsep{\fill}}lccccccccc@{}}
        \toprule
        Predictor & TR(ad.) & PN(ad.) & CGPT(ad.) & TR & GeoTR & XMGN & FIG & DoMINO & AB(tut.) \\
        \midrule
        TR(ad.) & -- & A & A & A & R & A & A & R & A \\
        PN(ad.) & A & -- & A & A & R & A & R & R & A \\
        CGPT(ad.) & A & A & -- & A & A & R & A & A & A \\
        TR & A & A & A & -- & A & A & A & A & R \\
        GeoTR & R & R & A & A & -- & A & A & A & A \\
        XMGN & A & A & R & A & A & -- & A & A & A \\
        FIG & A & R & A & A & A & A & -- & R & A \\
        DoMINO & R & R & A & A & A & A & R & -- & A \\
        AB(tut.) & A & A & A & R & A & A & A & A & -- \\
        \bottomrule
    \end{tabular*}
\end{table*}

AB-UPT and Transolver form one of the eight reversed pairs, the one discussed in \cref{sec:global}. Their paired mean difference in pressure error, AB-UPT minus Transolver, is $-0.00203$ with a 95\% interval over vehicles of [$-0.00231$, $-0.00176$], and the difference in drag error is $+0.659$ drag counts with an interval of [$+0.415$, $+0.903$]. Both intervals exclude zero; they are exploratory and condition on the trained weights.

\section{Extended Regional Diagnostics}\label{app:diagnostics}

This section extends the regional diagnosis of \cref{sec:diagnosis}. It covers the regional field errors of all nine predictors on \dml (\cref{app:ratios,app:denominators}), the differences between predictors in the drag-error levels $G$, $B$, and $W$ (\cref{app:matched_scores,app:component_sources,app:wheel_partition,app:component_gaps}), the sources of the regional errors of the two predictors that predict at sampled points (\cref{app:sources}), and comparisons between candidate vehicles (\cref{app:vehicles}). The fields of the continuation studies on the original \ac{cfd} cells appear in \cref{app:fields}.

The regional-to-global \ac{rmse} ratio and the \ac{sse} share of \cref{sec:regional} describe different properties of a region, because each region enters the global score in proportion to its area (\cref{eq:partition}). For the released Transolver on \dml, the wheels cover 17.33\% of the valid area on average and hold a mean per-vehicle share of 31.81\% of the pressure \ac{sse}. The front intake of FIGConvNet has a higher pressure ratio, 3.249 against 1.335 for the wheels of Transolver, but it covers only 0.55\% of the area and has a mean per-vehicle share of 5.96\% of the \ac{sse}. The corresponding mean per-vehicle share for X-MeshGraphNet is 12.49\%. The regional \ac{rmse} thus measures the severity of a local error, and the \ac{sse} share measures its contribution to the global average. \Cref{app:ratios} reports the ratios of both fields, pressure and wall shear, for every region.

The ratios of \cref{app:ratios,app:denominators} are aggregated from the 432 per-vehicle scores of the nine \dml evaluations, one per predictor and vehicle, and keep the nine top-level regions and both fields. Because all predictors are scored on the same 48 vehicles and some predictors are related, the 432 scores are not treated as independent samples. For each vehicle and region, we compute the ratio of the regional \ac{rmse} to the global \ac{rmse} and report the median of this ratio over the vehicles. A value greater than one means that the squared error per unit area is larger, on average, in the region than on the whole surface; it does not define a threshold for an engineering failure. The regional areas and the regional squared errors of pressure and shear that are stored with each evaluation sum to the valid area and to the global squared errors, with a maximum closure deviation smaller than $5\times10^{-15}$. All summaries use the stored predictions and the region labels of these evaluations.

\subsection{Regional-to-Global \texorpdfstring{\acs{rmse}}{RMSE} Ratios}\label{app:ratios}

\Cref{tab:app_ratios_pressure,tab:app_ratios_shear} report the median regional-to-global \ac{rmse} ratio of every region for all nine predictors on the 48 \dml evaluation vehicles, for pressure and for wall shear. The pressure ratios are the values plotted in \cref{fig:diagnosis}(a). The regions differ widely in area. Averaged over the vehicles, their shares of the valid area are 3.23\% (rear base, RB), 17.33\% (wheels, Wh), 32.73\% (underbody, UB), 0.67\% (mirrors, Mir), 1.65\% (exhaust, Exh), 2.71\% (engine bay, EB), 0.55\% (front intake, FI), 0.53\% (control surfaces, CS), and 40.59\% (remaining body, Body). On each vehicle, the squared ratios weighted by the area shares of that vehicle sum to one (\cref{eq:partition}).

\begin{table}[t]
    \centering
    \small
    \caption{\textbf{Regional-to-global pressure \acs{rmse} ratios on \dml.} Each entry is the median of the per-vehicle ratios on the 48 evaluation vehicles. Region and predictor labels follow \cref{app:ratios,tab:scorecard}.}
    \label{tab:app_ratios_pressure}
    \setlength{\tabcolsep}{1.5pt}
    \renewcommand{\arraystretch}{1.24}
    \begin{tabular*}{\columnwidth}{@{\extracolsep{\fill}}lrrrrrrrrr@{}}
        \toprule
        Region & \rotatebox{90}{TR} & \rotatebox{90}{GeoTR} & \rotatebox{90}{FIG} & \rotatebox{90}{DoMINO} & \rotatebox{90}{XMGN} & \rotatebox{90}{TR(ad.)} & \rotatebox{90}{PN(ad.)} & \rotatebox{90}{CGPT(ad.)} & \rotatebox{90}{AB(tut.)} \\
        \midrule
        RB & 0.680 & 0.719 & 0.434 & 0.472 & 0.287 & 0.489 & 0.349 & 0.414 & 0.670 \\
        Wh & 1.335 & 1.416 & 1.275 & 1.580 & 1.308 & 1.388 & 1.386 & 1.290 & 1.213 \\
        UB & 1.122 & 1.112 & 0.767 & 0.950 & 0.799 & 0.914 & 0.891 & 0.972 & 1.189 \\
        Mir & 1.367 & 1.297 & 3.200 & 1.626 & 1.575 & 2.021 & 1.814 & 1.865 & 1.225 \\
        Exh & 1.031 & 0.951 & 0.929 & 0.658 & 0.528 & 1.226 & 0.908 & 1.057 & 1.136 \\
        EB & 0.866 & 0.700 & 0.503 & 0.542 & 0.322 & 0.632 & 0.535 & 0.582 & 0.929 \\
        FI & 1.323 & 1.359 & 3.249 & 1.208 & 4.505 & 1.778 & 2.511 & 2.799 & 1.309 \\
        CS & 0.610 & 0.557 & 0.354 & 0.427 & 0.431 & 0.446 & 0.494 & 0.457 & 0.627 \\
        Body & 0.608 & 0.522 & 0.933 & 0.724 & 0.874 & 0.867 & 0.885 & 0.862 & 0.631 \\
        \bottomrule
    \end{tabular*}
\end{table}

\begin{table}[t]
    \centering
    \small
    \caption{\textbf{Regional-to-global wall-shear \acs{rmse} ratios on \dml.} The 48 vehicles, median over per-vehicle ratios, and labels follow \cref{tab:app_ratios_pressure}.}
    \label{tab:app_ratios_shear}
    \setlength{\tabcolsep}{1.5pt}
    \renewcommand{\arraystretch}{1.24}
    \begin{tabular*}{\columnwidth}{@{\extracolsep{\fill}}lrrrrrrrrr@{}}
        \toprule
        Region & \rotatebox{90}{TR} & \rotatebox{90}{GeoTR} & \rotatebox{90}{FIG} & \rotatebox{90}{DoMINO} & \rotatebox{90}{XMGN} & \rotatebox{90}{TR(ad.)} & \rotatebox{90}{PN(ad.)} & \rotatebox{90}{CGPT(ad.)} & \rotatebox{90}{AB(tut.)} \\
        \midrule
        RB & 0.486 & 0.504 & 0.473 & 0.414 & 0.305 & 0.374 & 0.325 & 0.393 & 0.515 \\
        Wh & 1.333 & 1.391 & 1.506 & 1.578 & 1.517 & 1.524 & 1.569 & 1.378 & 1.213 \\
        UB & 1.122 & 1.129 & 0.820 & 0.962 & 0.880 & 0.911 & 0.892 & 0.862 & 1.159 \\
        Mir & 1.191 & 1.181 & 3.271 & 1.691 & 2.300 & 2.279 & 2.406 & 2.424 & 1.056 \\
        Exh & 1.088 & 1.001 & 0.906 & 0.727 & 0.686 & 1.172 & 1.060 & 0.983 & 1.176 \\
        EB & 0.891 & 0.720 & 0.580 & 0.584 & 0.386 & 0.664 & 0.610 & 0.474 & 0.960 \\
        FI & 1.395 & 1.472 & 2.053 & 1.166 & 2.235 & 1.492 & 1.452 & 1.447 & 1.224 \\
        CS & 0.718 & 0.572 & 0.518 & 0.400 & 0.519 & 0.548 & 0.481 & 0.456 & 0.837 \\
        Body & 0.631 & 0.594 & 0.797 & 0.675 & 0.777 & 0.750 & 0.732 & 0.913 & 0.696 \\
        \bottomrule
    \end{tabular*}
\end{table}

\subsection{Reference-Denominator Effects}\label{app:denominators}

The regional-to-global ratio of the relative error and that of the \ac{rmse} answer different questions, because the relative error also divides by the reference amplitude of the region. \Cref{tab:app_denominators_rear_base} compares the two ratios at the rear base for all nine predictors and both fields. For the released Transolver, the median rear-base ratio of pressure is 2.622 for the relative error and 0.680 for the \ac{rmse}, and GeoTransolver gives 2.713 and 0.719. For every predictor and both fields, the two normalizations place the rear base on opposite sides of the global value: its ratio is above one for the relative error and below one for the \ac{rmse}.

\begin{table}[t]
    \centering
    \small
    \caption{\textbf{Rear-base ratios under two normalizations on the 48 \dml evaluation vehicles.} For pressure $C_p$ and wall shear $\mathbf C_f$, the \acs{rmse} ratio compares the regional and the global error on the common physical scale of the field, whereas the relative-error ratio first divides each error by the reference \acs{rms} over the same area. Entries are medians of per-vehicle regional-to-global ratios, not ratios of cohort means.}
    \label{tab:app_denominators_rear_base}
    \setlength{\tabcolsep}{2.4pt}
    \begin{tabular*}{\columnwidth}{@{\extracolsep{\fill}}lrrrr@{}}
        \toprule
        & \multicolumn{2}{c}{Pressure $C_p$} & \multicolumn{2}{c}{Wall shear $\mathbf C_f$} \\
        \cmidrule(lr){2-3}\cmidrule(l){4-5}
        Predictor & \makecell{\acs{rmse}\\ratio} & \makecell{Relative-error\\ratio} & \makecell{\acs{rmse}\\ratio} & \makecell{Relative-error\\ratio} \\
        \midrule
        TR & 0.680 & 2.622 & 0.486 & 3.756 \\
        GeoTR & 0.719 & 2.713 & 0.504 & 4.036 \\
        FIG & 0.434 & 1.766 & 0.473 & 3.949 \\
        DoMINO & 0.472 & 1.779 & 0.414 & 3.294 \\
        XMGN & 0.287 & 1.114 & 0.305 & 2.500 \\
        TR(ad.) & 0.489 & 1.776 & 0.374 & 3.067 \\
        PN(ad.) & 0.349 & 1.279 & 0.325 & 2.619 \\
        CGPT(ad.) & 0.414 & 1.571 & 0.393 & 3.164 \\
        AB(tut.) & 0.670 & 2.669 & 0.515 & 4.067 \\
        \bottomrule
    \end{tabular*}
\end{table}

The reference \ac{rms} links the two ratios. On each vehicle and region, it equals the \ac{rmse} divided by the relative error (\cref{app:regional_error}) and is identical for all predictors, and the area-weighted regional squares of the reference \ac{rms} and of the \ac{rmse} recover their global counterparts. On each vehicle, the regional-to-global \ac{rmse} ratio is therefore the product of the corresponding ratio of the reference \ac{rms} and the ratio of the relative error. The medians of \cref{tab:app_denominators_rear_base}, computed separately for each ratio, need not satisfy this identity. We check these relations on the original labels, predictions, and vehicles.

\subsection{Global Force Scores and Regional Load Differences}\label{app:matched_scores}

On a single vehicle, the net drag error $G$ and the summed regional drag error $B$ can order two predictors differently. The 36 pairs of the nine predictors on each of the 48 \dml evaluation vehicles give 1728 same-vehicle comparisons. Unlike the matched pairs of \cref{sec:diagnosis}, these comparisons cover the complete cohort without a condition on $G$ and $W$. In 308 comparisons, $G$ and $B$ order the two predictors oppositely. In 250 comparisons, the predictor with the lower $G$ has a $G$ at least 10\% lower and a $B$ at least 10\% higher than the other predictor; \cref{tab:app_component_sources_reversals} gives further thresholds.

Which predictor is best on a vehicle therefore depends on whether the net drag or the component loads are evaluated. \Cref{tab:app_matched_scores_minimizers} counts the vehicles on which each predictor attains the lowest $G$ and the lowest $B$. The two minimizers differ on 35 of the 48 vehicles. On these vehicles, the $B$ of the predictor with the lowest $G$ exceeds the lowest $B$ by a median of 59.35\%, and by at least 10\% on 34 of them. Without FIGConvNet and X-MeshGraphNet, whose predictions are interpolated from sampled points, the seven remaining predictors give 170 opposite orderings among 1008 pairs. The two minimizers then differ on 31 of the 48 vehicles, with a median excess in $B$ of 36.92\% on those vehicles. These comparisons are descriptive; they use the \ac{cfd} reference, the same vehicles, and the same fixed trained weights.

\begin{table}[t]
    \centering
    \small
    \caption{\textbf{Predictors with the lowest net drag error and the lowest summed regional drag error per vehicle.} Entries count, among the 48 \dml evaluation vehicles, those on which each of the nine predictors attains the lowest $G$ or the lowest $B$. Each column sums to 48, and no exact ties for the minimum occur.}
    \label{tab:app_matched_scores_minimizers}
    \setlength{\tabcolsep}{2.4pt}
    \begin{tabular*}{\columnwidth}{@{\extracolsep{\fill}}lrr@{}}
        \toprule
        Predictor & Lowest $G$ & Lowest $B$ \\
        \midrule
        TR & 12 & 11 \\
        GeoTR & 10 & 30 \\
        FIG & 6 & 0 \\
        DoMINO & 7 & 1 \\
        XMGN & 2 & 0 \\
        TR(ad.) & 1 & 0 \\
        PN(ad.) & 2 & 0 \\
        CGPT(ad.) & 0 & 0 \\
        AB(tut.) & 8 & 6 \\
        \bottomrule
    \end{tabular*}
\end{table}

Two predictors can also agree in both $G$ and $W$ and still differ in $B$. To illustrate what $B$ retains beyond the other two levels, we compare all 36 pairs of predictors on each of the 48 \dml vehicles, using the stored predictions. A pair qualifies when the ratio of the larger to the smaller value is at most 1.10 for both $G$ and $W$ on the same vehicle. Four pairs qualify, and \cref{tab:app_matched_scores_pairs} lists all of them with their three drag-error levels in drag counts. The pair on vehicle \texttt{run\_271} has the largest ratio of $B$ among the four and serves as the illustration.

\begin{table}[t]
    \centering
    \small
    \caption{\textbf{Same-vehicle predictor pairs with $G$ and $W$ matched within 10\% on \dml.} The four rows are all pairs that qualify. Each cell gives the value of the first predictor and, beneath it, that of the second, in drag counts, the 0.001 coefficient units of \cref{tab:scorecard}. $B$ is the sum of the absolute regional drag errors on the fixed partition into nine regions. Vehicles carry their \dml run identifiers.}
    \label{tab:app_matched_scores_pairs}
    \setlength{\tabcolsep}{2.4pt}
    \begin{tabular*}{\columnwidth}{@{\extracolsep{\fill}}lrrrr@{}}
        \toprule
        Vehicle & Predictors & $G$ & $B$ & $W$ \\
        \midrule
        \texttt{run\_271} & \makecell[l]{TR\\GeoTR} & \makecell[r]{3.074\\2.892} & \makecell[r]{3.693\\6.024} & \makecell[r]{44.928\\42.416} \\
        \texttt{run\_489} & \makecell[l]{XMGN\\TR(ad.)} & \makecell[r]{14.036\\13.363} & \makecell[r]{37.225\\45.473} & \makecell[r]{242.739\\224.133} \\
        \texttt{run\_424} & \makecell[l]{TR(ad.)\\PN(ad.)} & \makecell[r]{17.587\\17.853} & \makecell[r]{40.564\\45.307} & \makecell[r]{200.010\\215.956} \\
        \texttt{run\_62} & \makecell[l]{TR\\GeoTR} & \makecell[r]{3.533\\3.690} & \makecell[r]{6.700\\7.186} & \makecell[r]{55.476\\52.185} \\
        \bottomrule
    \end{tabular*}
\end{table}

On vehicle \texttt{run\_271}, GeoTransolver has the lower $G$ and also the lower global pressure error, 0.03614 against 0.03890 for Transolver, but its $B$ is 63.1\% higher. Its signed drag errors on the rear base, the wheels, and the underbody are $-2.840$, $-1.090$, and $+1.341$ counts, against $-1.826$, $-0.103$, and $-0.320$ counts for Transolver. The positive underbody error of GeoTransolver offsets part of its negative errors, which reduces its net error although its errors in the component loads are larger. For each predictor, the signed errors of all nine regions sum to its signed drag error $\Delta C_d$, whose magnitude is $G$.

\subsection{Matched-Score Sensitivity and Component Sources}\label{app:component_sources}

This subsection varies the matching tolerance, the dataset, and the set of predictors behind the comparisons of \cref{app:matched_scores} and locates the regions that produce the differences. The \dstar analysis uses all nine predictors on the 1400 test vehicles of \cref{tab:scorecard}. On each dataset, the predictions share the vehicle identifiers, the geometry, the reference loads, and the regional areas. \dstar and \dml keep their \ac{cad} partitions into seven and nine regions, respectively, and are analyzed separately. The per-vehicle minimizers are determined with the \ac{cfd} reference and describe the performance of these fixed predictors.

\paragraph{Matching both aggregate force scores.}
For each same-vehicle pair of predictors, let $r_G$, $r_W$, and $r_B$ denote the ratios of the larger to the smaller value of $G$, $W$, and $B$. We keep every pair with $r_G\leq1+t$ and $r_W\leq1+t$ for a tolerance $t$ and summarize $r_B$ over these pairs. \Cref{tab:app_component_sources_matching} reports the number of matched pairs, the median of $r_B$, and the number of pairs with $r_B\geq1.25$ for tolerances of 5\%, 10\%, and 20\%. The 25\% level is a descriptive threshold for the size of the difference, not an engineering tolerance or a significance test. The three tolerances show how the result depends on the proximity of the scores, so that the example of \cref{app:matched_scores} is not taken as representative of all pairs.

\begin{figure}[t!]
    \centering
    \small
    \includegraphics[width=\linewidth]{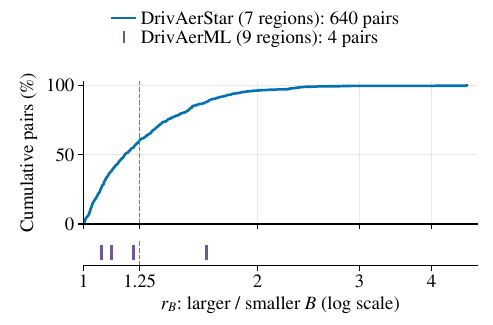}
    \caption{\textbf{Distribution of $r_B$ over pairs matched in $G$ and $W$.} A pair consists of two predictors on the same vehicle whose ratios of the larger to the smaller value are at most 1.10 for both $G$ and $W$, and $r_B$ is the same ratio for $B$. The solid curve is the cumulative distribution over all 640 \dstar pairs (seven regions), and the four ticks below it mark the four \dml pairs (nine regions). The logarithmic horizontal axis extends to the largest value, $r_B=4.60$, and the dashed line marks $r_B=1.25$; 254 of 640 \dstar pairs reach or exceed it.}
    \label{fig:app_component_sources_cdf}
\end{figure}

\Cref{fig:app_component_sources_cdf} shows the cumulative distribution of $r_B$ at the 10\% tolerance. It covers all qualifying pairs, including those with little difference in $B$. Among the four \dml pairs of \cref{tab:app_matched_scores_pairs}, the example on vehicle \texttt{run\_271} has the largest $r_B$; it locates the signed contributions on one vehicle, whereas the distributions quantify how often predictors with matched $G$ and $W$ retain different regional errors.

\paragraph{Ordering changes and their regional sources.}
A reversal is a same-vehicle pair of predictors that $G$ and $B$ order oppositely. \Cref{tab:app_component_sources_reversals} counts the reversals at four separation thresholds. At a threshold $s$, the predictor with the lower $G$ must have a $G$ at least $s$ lower and a $B$ at least $s$ higher than the predictor with the lower $B$, both relative to the values of the latter. Every same-vehicle pair stays in the denominator. Raising the threshold removes near ties and leaves substantial counts on both datasets, with 190 of the 1728 pairs on \dml and 5550 of the 50,400 pairs on \dstar at $s=20\%$.

\begin{table}[t]
    \centering
    \small
    \caption{\textbf{Sensitivity of the matched-pair comparison to the matching tolerance.} All pairs of predictors are tested on each vehicle separately, and $r_G$, $r_W$, and $r_B$ are the ratios of the larger to the smaller $G$, $W$, and $B$ of a pair. A pair is matched at tolerance $t$ when $r_G$ and $r_W$ are both at most $1+t$. The number in parentheses is the number of predictors; the rows with seven exclude FIGConvNet and X-MeshGraphNet. The last column counts the matched pairs whose $B$ values differ by at least 25\%, and a dash marks a row without matched pairs.}
    \label{tab:app_component_sources_matching}
    \setlength{\tabcolsep}{2.4pt}
    \begin{tabular*}{\columnwidth}{@{\extracolsep{\fill}}lrrrr@{}}
        \toprule
        Dataset & $t$ & Pairs & Median $r_B$ & $r_B\geq1.25$ \\
        \midrule
        \dml (9) & 5\% & 0 & -- & 0 \\
        \dml (9) & 10\% & 4 & 1.169 & 1 \\
        \dml (9) & 20\% & 27 & 1.378 & 16 \\
        \dml (7) & 5\% & 0 & -- & 0 \\
        \dml (7) & 10\% & 3 & 1.117 & 1 \\
        \dml (7) & 20\% & 13 & 1.426 & 8 \\
        \dstar (9) & 5\% & 202 & 1.190 & 85 \\
        \dstar (9) & 10\% & 640 & 1.177 & 254 \\
        \dstar (9) & 20\% & 1951 & 1.203 & 828 \\
        \bottomrule
    \end{tabular*}
\end{table}

\begin{table}[t]
    \centering
    \small
    \caption{\textbf{Reversals of the order by $G$ and by $B$ at four separation thresholds.} A reversal is a same-vehicle pair of predictors that $G$ and $B$ order oppositely. The threshold applies in both directions, to the lower $G$ and to the higher $B$ of the predictor that $G$ prefers. The number in parentheses is the number of predictors; the row with seven excludes FIGConvNet and X-MeshGraphNet. Pairs share vehicles and trained weights, so the counts are not independent trials.}
    \label{tab:app_component_sources_reversals}
    \setlength{\tabcolsep}{2.4pt}
    \begin{tabular*}{\columnwidth}{@{\extracolsep{\fill}}lrrrrr@{}}
        \toprule
        & & \multicolumn{4}{c}{Reversals with separation} \\
        \cmidrule(l){3-6}
        Dataset & All pairs & $>0$ & $\geq5\%$ & $\geq10\%$ & $\geq20\%$ \\
        \midrule
        \dml (9) & 1728 & 308 & 277 & 250 & 190 \\
        \dml (7) & 1008 & 170 & 154 & 140 & 106 \\
        \dstar (9) & 50,400 & 10,766 & 9115 & 7782 & 5550 \\
        \bottomrule
    \end{tabular*}
\end{table}

The regional errors locate the excess $B$ of the predictor with the lowest $G$. Let $m_G$ and $m_B$ denote the predictors that minimize $G$ and $B$ on one vehicle; no exact ties for the minimum occur. For each region $R$, we compute $|\Delta C_d(R;m_G)|-|\Delta C_d(R;m_B)|$, and the sum of these differences over the regions recovers $B(m_G)-B(m_B)$ exactly. For the vehicles on which the two minimizers differ, \cref{tab:app_component_sources_regions} counts how often each region makes the largest positive contribution. This count identifies where the excess error in the component loads lies, without assuming that every component is worse in the prediction of $m_G$.

On the vehicles on which the minimizers differ, the median excess in $B$ is 59.35\% on \dml, 36.92\% after excluding FIGConvNet and X-MeshGraphNet, and 49.31\% on \dstar. On \dstar, the minimizers differ on 351 of the 510 estatebacks, 335 of the 480 fastbacks, and 311 of the 410 notchbacks. Across all vehicles, with a zero difference where both criteria choose the same predictor, the underbody has the largest mean contribution on \dml, 1.512 drag counts with all nine predictors and 0.830 counts after excluding FIGConvNet and X-MeshGraphNet. The rear base has the largest mean contribution on \dstar, 1.323 counts. Each of these regions remains first in every leave-one-vehicle-out calculation, 48 of 48 for each set of \dml predictors and 1400 of 1400 for \dstar. These leave-one-out checks separate a regional pattern of the whole cohort from the effect of a single extreme geometry; they do not measure the variability across retrained models.

\paragraph{Where within-region cancellation occurs.}
The within-region cancellation $W-B$ can also be attributed to regions. For a region $R$, let $W_R=\sum_{i\in\mathcal V\cap R}|d_i|$, so that $W_R-|\Delta C_d(R)|$ is the contribution of the region to $W-B$. The regional cellwise absolute force error that is stored with each evaluation corresponds to $W_R$, not to the absolute net regional error $|\Delta C_d(R)|$. Summing either quantity over the complete partition recovers the corresponding global quantity, $W$ or $B$. \Cref{tab:app_component_sources_cancellation} reports the shares of the underbody and of the wheels in the within-region cancellation of every predictor on \dml, where the two regions cover 50.07\% of the valid area on average. The entries are ratios of cohort means, not means of per-vehicle ratios.

\begin{table}[t]
    \centering
    \small
    \caption{\textbf{Region with the largest positive contribution to the excess $B$ of the predictor with the lowest $G$.} Entries count vehicles, and each column sums to the last row, the number of vehicles on which the minimizers of $G$ and $B$ differ. The comparison with seven predictors excludes FIGConvNet and X-MeshGraphNet. \dstar keeps its seven regions, in which the exhaust belongs to the engine bay and the control surfaces are not a separate region; a dash marks these two rows.}
    \label{tab:app_component_sources_regions}
    \setlength{\tabcolsep}{2.4pt}
    \begin{tabular*}{\columnwidth}{@{\extracolsep{\fill}}lrrr@{}}
        \toprule
        & \multicolumn{2}{c}{\dml} & \dstar \\
        \cmidrule(lr){2-3}\cmidrule(l){4-4}
        Region & \makecell[r]{Nine\\predictors} & \makecell[r]{Seven\\predictors} & \makecell[r]{Nine\\predictors} \\
        \midrule
        Rear base & 10 & 10 & 291 \\
        Wheels & 1 & 2 & 221 \\
        Underbody & 13 & 12 & 180 \\
        Mirrors & 3 & 0 & 4 \\
        Exhaust & 0 & 0 & -- \\
        Engine bay & 0 & 0 & 51 \\
        Front intake & 1 & 0 & 7 \\
        Control surfaces & 0 & 0 & -- \\
        Remaining body & 7 & 7 & 243 \\
        \midrule
        Total & 35 & 31 & 997 \\
        \bottomrule
    \end{tabular*}
\end{table}

\begin{table}[t]
    \centering
    \small
    \caption{\textbf{Regional shares of the within-region cancellation on the 48 \dml evaluation vehicles.} Entries are percentages of the drag error $W-B$ that cancels within regions, computed as ratios of cohort means. The last column adds the first two, and the remainder comes from the other seven regions.}
    \label{tab:app_component_sources_cancellation}
    \setlength{\tabcolsep}{2.4pt}
    \begin{tabular*}{\columnwidth}{@{\extracolsep{\fill}}lrrr@{}}
        \toprule
        Predictor & Underbody & Wheels & Combined \\
        \midrule
        TR & 39.12 & 31.25 & 70.38 \\
        GeoTR & 39.48 & 33.50 & 72.98 \\
        FIG & 29.67 & 33.06 & 62.73 \\
        DoMINO & 30.95 & 38.01 & 68.96 \\
        XMGN & 28.02 & 34.77 & 62.79 \\
        TR(ad.) & 31.77 & 32.63 & 64.40 \\
        PN(ad.) & 28.87 & 34.26 & 63.13 \\
        CGPT(ad.) & 29.09 & 30.69 & 59.78 \\
        AB(tut.) & 39.15 & 29.57 & 68.72 \\
        \bottomrule
    \end{tabular*}
\end{table}

These spatial summaries describe the errors that remain after each prediction has been transferred to the \ac{cfd} cells (\cref{sec:setup}). The comparisons without FIGConvNet and X-MeshGraphNet isolate the predictors that do not use the interpolation from sampled points. \Cref{app:sources} measures the regional reconstruction errors of that interpolation separately, by passing the \ac{cfd} reference through the same transfer with the same \ac{cad} labels. The present analysis establishes where the errors of the stored predictions lie and how they cancel, not their causes in the aerodynamics or in the learning of the networks.

\subsection{Cohort Comparisons and Wheel-Partition Refinement}\label{app:wheel_partition}

At the level of cohort means, $G$ and $B$ order most pairs of predictors alike. \Cref{tab:scorecard} reports $B$ as the mean of the per-vehicle values, with the partition held fixed within each dataset. The orders by mean $G$ and by mean $B$ are opposite for one of the 36 pairs of predictors on \dml, AB-UPT against Transolver, and for three of the 36 pairs on \dstar, namely GeoTransolver against the adapted Transolver, GeoTransolver against the adapted PointNet, and FIGConvNet against DoMINO. The predictor with the lowest mean is the same for both quantities, GeoTransolver on \dml and Transolver (label TR) on \dstar. These comparisons of cohort means describe fixed predictors, whereas the per-vehicle minimizers of \cref{app:matched_scores} show on which vehicles the preferred predictor changes with the quantity that is evaluated. The minimizers are found with the \ac{cfd} reference, so they are not a selector that could be deployed.

For front-intake drag, we retrospectively split the 1400 \dstar test vehicles into seven groups of 200 and ranked all nine predictors on each group in turn. Mean $G$ selected Transolver in all seven splits, and front-intake drag \ac{mae} selected DoMINO. On the other 1200 vehicles per split, DoMINO's front-intake drag \ac{mae} was 49.32\% lower on average (0.4842 versus 0.9555 drag counts).

A finer partition cannot decrease $B$ (\cref{sec:forces}), so we test whether these comparisons persist when the wheel region is refined. The per-vehicle scores of \dstar also store the front and the rear wheels as disjoint groups, for all nine predictors on all 1400 test vehicles. The valid-cell counts, the areas, the signed drag errors, and the reference loads of these groups add up to those of the wheel region, and the largest residual of the signed error is $1.43\times10^{-14}$ drag counts. We replace the wheel term of $B$ by the absolute errors of the two groups and leave every other region unchanged, which gives
\begin{equation}
    \begin{aligned}
        B_{\mathrm{split}}={}&B-|\Delta C_d(R_{\mathrm{wheel}})|\\
        &+|\Delta C_d(R_{\mathrm{front}})|+|\Delta C_d(R_{\mathrm{rear}})|,
    \end{aligned}
    \label{eq:app_wheel_partition_split}
\end{equation}
with $G\leq B\leq B_{\mathrm{split}}\leq W$ on every prediction.

\Cref{tab:app_wheel_partition_sensitivity} recomputes the comparisons between $G$ and $B$ of this subsection and of \cref{app:component_sources} with $B_{\mathrm{split}}$ in place of $B$. All nine predictors keep their order in mean $B$ after the split. Mean $B$ increases by 3.2\% to 9.5\% across the predictors, as expected when a partition is refined, and the pairs matched in $G$ and $W$ are the same under both partitions because neither quantity depends on the partition. The main results keep the original seven-region partition of \dstar.

Merging two parts tests the converse. We merged each possible pair in turn, keeping its combined signed error and all other regions fixed. All nine positions in the ranking by mean $B$ were preserved in 17 of 21 mergers on \dstar and 35 of 36 on \dml. The same predictor ranked first in 20 of 21 and all 36 mergers, respectively. On \dstar, joining the underbody to the remaining body moved AB-UPT ahead of Transolver. A part whose load enters a design decision should retain its own boundary. On a new geometry, the same merge test can identify which boundaries affect model selection.

\begin{table}[t]
    \centering
    \small
    \caption{\textbf{Sensitivity of the comparisons between $G$ and $B$ on \dstar to splitting the wheels.} Counts cover the nine fixed predictors on all 1400 test vehicles, under the original seven regions and after the wheels are split into front and rear groups. A reversal is a pair of predictors that $G$ and $B$ order in opposite ways, either by their cohort means or on a single vehicle, and a separated reversal differs by at least 10\% in both $G$ and $B$. Minimizers are the predictors with the lowest $G$ and the lowest $B$ on a vehicle. Matched pairs agree in both $G$ and $W$ to within 10\%. Pairs of predictors share vehicles and trained weights; the counts are descriptive.}
    \label{tab:app_wheel_partition_sensitivity}
    \setlength{\tabcolsep}{2.4pt}
    \begin{tabular*}{\columnwidth}{@{\extracolsep{\fill}}lrr@{}}
        \toprule
        Quantity & \makecell{Seven\\regions} & \makecell{Split\\wheels} \\
        \midrule
        Cohort-mean reversals (of 36) & 3 & 3 \\
        Per-vehicle reversals (of 50,400) & 10,766 & 10,956 \\
        Separated per-vehicle reversals & 7782 & 7785 \\
        Vehicles with different minimizers (of 1400) & 997 & 1011 \\
        Matched pairs (of 50,400) & 640 & 640 \\
        Matched pairs with $B$ gap of at least 25\% & 254 & 229 \\
        \bottomrule
    \end{tabular*}
\end{table}

\Cref{tab:app_wheel_partition_loads} sets the regional drag errors of the nine predictors against the size of the \ac{cfd} loads to which they refer, for each of the seven \dstar regions. \Cref{sec:improve} cites the median loads when it chooses the candidate regions for guidance.

\begin{table}[t]
    \centering
    \small
    \caption{\textbf{Scale of the component loads and of their prediction errors on \dstar.} All values are in drag counts. The load columns give the median and the interquartile range of the absolute \acs{cfd} drag load of each region over the 1400 test vehicles. The error column gives the range, across the nine predictors, of the \acs{mae} of the signed regional drag load; it is neither a quantile over vehicles nor a ratio to the reference load.}
    \label{tab:app_wheel_partition_loads}
    \setlength{\tabcolsep}{2.4pt}
    \begin{tabular*}{\columnwidth}{@{\extracolsep{\fill}}lrrr@{}}
        \toprule
        & \multicolumn{2}{c}{Absolute \acs{cfd} load} & \\
        \cmidrule(lr){2-3}
        Region & Median & \makecell{Interquartile\\range} & \makecell{Mean error\\range} \\
        \midrule
        Rear base & 59.10 & 49.96--74.25 & 4.58--8.99 \\
        Wheels & 58.39 & 53.90--63.51 & 2.66--5.76 \\
        Underbody & 41.65 & 36.02--46.08 & 3.31--19.58 \\
        Mirrors & 11.26 & 10.45--12.16 & 0.42--2.23 \\
        Front intake & 13.08 & 11.78--14.36 & 0.48--8.27 \\
        Engine bay & 22.31 & 20.96--23.61 & 0.91--14.57 \\
        Remaining body & 71.96 & 63.28--79.45 & 2.09--7.77 \\
        \bottomrule
    \end{tabular*}
\end{table}

\subsection{Absolute Component-Load Differences at Matched Global Scores}\label{app:component_gaps}

\Cref{app:component_sources} measures the difference between matched predictors as a ratio of their $B$ values; this subsection expresses it in drag counts for single components. For every unordered pair of predictors on a vehicle, we take the two absolute regional drag errors $|\Delta C_d(R)|$, measured against the \ac{cfd} reference, and form their difference in each region $R$. The largest absolute difference over the regions of the fixed partition is the largest component-error gap of the pair, in drag counts. On \dstar, the 640 pairs that match in both $G$ and $W$ to within 10\% come from 509 vehicles. Their largest component-error gap has a mean of 5.66 counts [5.36, 5.94], a median of 4.63 counts, an interquartile range from 3.02 to 7.41 counts, and a 90th percentile of 10.67 counts. The median absolute difference in $B$ within a pair is 3.82 counts. In each region, the predictor with the lower $G$ has the larger component error in 47.8\% to 51.6\% of the pairs, and the intervals of the mean signed gap contain zero in all seven regions. Matching the aggregate scores therefore leaves substantial differences in the component errors, and the predictor with the lower $G$ is not systematically worse in any region.

\Cref{tab:app_component_gaps_leaders} extends the comparison from matched pairs to all nine predictors of each dataset. For each region, it names the predictor with the lowest mean absolute component-load error and sets this error against that of the predictor with the lowest mean $G$. On \dml, GeoTransolver leads in $G$ and in every regional mean. On \dstar, selecting by component error changes the winner on four of seven parts. Transolver leads in $G$ and on the wheels, mirrors and remaining body. At the front intake, DoMINO achieves 0.484 drag counts against Transolver's 0.955. The gap is 3.60\% of the median absolute \ac{cfd} intake load. FIGConvNet also has a lower mean $G$ than DoMINO, yet its mean absolute component-load errors are 2.447 counts at the front intake and 5.012 counts in the engine bay, against 0.484 and 1.713 counts for DoMINO; these give the differences of 1.96 and 3.30 counts cited in \cref{sec:diagnosis}. \Cref{tab:app_fig_domino_regions} gives the complete seven-region comparison.

\begin{table}[t]
    \centering
    \small
    \caption{\textbf{Regional load errors of FIGConvNet and DoMINO on \dstar.} Each entry is the mean absolute error of the regional streamwise load over all 1400 test vehicles, in drag counts. Bold marks the lower error in each region.}
    \label{tab:app_fig_domino_regions}
    \setlength{\tabcolsep}{2.4pt}
    \begin{tabular*}{\columnwidth}{@{\extracolsep{\fill}}lrr@{}}
        \toprule
        Region & FIGConvNet & DoMINO \\
        \midrule
        Rear base & \textbf{7.188} & 8.219 \\
        Wheels & \textbf{3.239} & 3.989 \\
        Underbody & 5.441 & \textbf{5.215} \\
        Mirrors & 2.091 & \textbf{0.670} \\
        Front intake & 2.447 & \textbf{0.484} \\
        Engine bay & 5.012 & \textbf{1.713} \\
        Remaining body & \textbf{4.413} & 5.378 \\
        \bottomrule
    \end{tabular*}
\end{table}

\begin{table}[t]
    \centering
    \small
    \caption{\textbf{Predictors with the lowest mean component-load error in each region.} All nine predictors are compared on the full test set of each dataset. The columns give the predictor with the lowest \acs{mae} of the regional drag load, its error, the error of the $G$ leader, and the median absolute \acs{cfd} load of the region, with errors and loads in drag counts. The $G$ leader is the predictor with the lowest mean $G$, GeoTR on \dml and TR on \dstar. The means are descriptive test results and not choices made on validation data. Labels follow \cref{tab:scorecard}.}
    \label{tab:app_component_gaps_leaders}
    \setlength{\tabcolsep}{2.4pt}
    \begin{tabular*}{\columnwidth}{@{\extracolsep{\fill}}lrrrr@{}}
        \toprule
        Region & \makecell{Lowest-error\\predictor} & \makecell{Its\\error} & \makecell{Error of\\$G$ leader} & \makecell{\acs{cfd}\\load} \\
        \midrule
        \multicolumn{5}{@{}l}{\textit{\dml (48 evaluation vehicles)}} \\
        Rear base & GeoTR & 1.331 & 1.331 & 34.237 \\
        Wheels & GeoTR & 0.778 & 0.778 & 60.016 \\
        Underbody & GeoTR & 1.248 & 1.248 & 39.414 \\
        Mirrors & GeoTR & 0.078 & 0.078 & 11.848 \\
        Exhaust & GeoTR & 0.055 & 0.055 & 3.174 \\
        Engine bay & GeoTR & 0.084 & 0.084 & 6.003 \\
        Front intake & GeoTR & 0.114 & 0.114 & 49.066 \\
        Control surfaces & GeoTR & 0.097 & 0.097 & 13.491 \\
        Remaining body & GeoTR & 0.643 & 0.643 & 59.554 \\
        \midrule
        \multicolumn{5}{@{}l}{\textit{\dstar (1400 test vehicles)}} \\
        Rear base & GeoTR & 4.576 & 4.691 & 59.103 \\
        Wheels & TR & 2.660 & 2.660 & 58.392 \\
        Underbody & GeoTR & 3.306 & 3.503 & 41.648 \\
        Mirrors & TR & 0.423 & 0.423 & 11.260 \\
        Front intake & DoMINO & 0.484 & 0.955 & 13.081 \\
        Engine bay & AB(tut.) & 0.906 & 0.945 & 22.309 \\
        Remaining body & TR & 2.092 & 2.092 & 71.959 \\
        \bottomrule
    \end{tabular*}
\end{table}

Intervals for the matched-predictor component differences use 2000 bootstrap draws of vehicles as clusters, retaining all qualifying predictor pairs of each drawn vehicle, and report the 2.5th and 97.5th percentiles.

\subsection{Regional Reference Reconstruction and Error Sources}\label{app:sources}

This subsection gives the procedure and the complete regional results behind the source analysis of \cref{sec:diagnosis}. FIGConvNet and X-MeshGraphNet predict at 500,000 and 3.5 million sampled points, and a transfer brings their predictions to the \ac{cfd} cells (\cref{sec:setup}). To isolate the error of this transfer, we repeat it on the \ac{cfd} reference for all 48 \dml evaluation vehicles, with every step and setting unchanged. We obtain the \ac{cfd} values at the sampled points of each predictor by averaging the \ac{cfd} cells onto the vertices and assigning each sampled point the value of its nearest vertex. These values then pass through the same inverse-distance interpolation over five neighbors, the same float32 storage of the vertex values, and the same VTK averaging from vertices to cells as the predictions. The original \ac{cfd} cells, the valid areas, the conventions for pressure and shear, and the nine region masks are preserved.

Scoring the reconstructed reference against the original \ac{cfd} field measures the error of the transfer alone. The mean global pressure error $E_{C_p}$ of the reconstructed reference is 0.1144 for the sampled points of FIGConvNet and 0.0597 for those of X-MeshGraphNet, against 0.1434 and 0.2504 for their predictions. \Cref{tab:app_sources_rmse} lists the regional \ac{rmse} of the reconstructed reference and of the prediction for both fields. The global scores of the reconstruction agree with our earlier computation of the same reconstruction to within $8.75\times10^{-11}$, and all scores of the actual predictions agree with those reported for the 48 \dml evaluation vehicles.

\Cref{eq:sources} splits the error of a transferred prediction into the reconstruction error and the prediction difference, and their squares combine with a signed cross term. Let $\widetilde C_{p,i}$ denote the reconstructed reference pressure on cell $i$, which is $(Py_s)_i$ in the notation of \cref{eq:sources}. On the valid cells, which the reference, its reconstruction, and the prediction share, the reconstruction error is $a_i=\widetilde C_{p,i}-C_{p,i}$ and the prediction difference is $b_i=\widehat C_{p,i}-\widetilde C_{p,i}$, so that within every region $R$
\begin{equation}
    \begin{aligned}
        \sum_{i\in\mathcal V\cap R}A_i(\widehat C_{p,i}-C_{p,i})^2={}&\sum_{i\in\mathcal V\cap R}A_ia_i^2\\
        &+\sum_{i\in\mathcal V\cap R}A_ib_i^2\\
        &+2\sum_{i\in\mathcal V\cap R}A_ia_ib_i.
    \end{aligned}
    \label{eq:app_sources_identity}
\end{equation}
The three terms on the right measure the reconstruction error, the prediction difference, and their signed interaction, and their means over vehicles satisfy the same identity. For the wall-shear vector, the products become the corresponding dot products. \Cref{fig:sources} compares the two squared terms for every vehicle, and \cref{tab:app_sources_sse} adds the signed cross term and the total for every region. Numerically, the three terms sum to the total \ac{sse} with a relative deviation of at most $3.18\times10^{-15}$ over all regions and both fields, and the closure of the signed force errors holds to within $1.14\times10^{-13}$ drag counts.

\begin{table}[t]
    \centering
    \small
    \caption{\textbf{Regional \acs{rmse} of the reconstructed reference and of the prediction on the 48 \dml evaluation vehicles.} Rec.\ is the reconstructed reference and Pred.\ the original prediction, both scored against the original \acs{cfd} field. Entries are means over vehicles for the dimensionless pressure $C_p$ and the three-component wall shear $\mathbf C_f$. The analysis replaces no predictor and no prediction.}
    \label{tab:app_sources_rmse}
    \setlength{\tabcolsep}{2.4pt}
    \begin{tabular*}{\columnwidth}{@{\extracolsep{\fill}}lrrrr@{}}
        \toprule
        & \multicolumn{2}{c}{Pressure $C_p$} & \multicolumn{2}{c}{Wall shear $\mathbf C_f$} \\
        \cmidrule(lr){2-3}\cmidrule(l){4-5}
        Region & Rec. & Pred. & Rec. & Pred. \\
        \midrule
        \multicolumn{5}{@{}l}{\textit{FIGConvNet}} \\
        Rear base & 0.013455 & 0.021853 & 0.000215 & 0.000287 \\
        Wheels & 0.047386 & 0.059604 & 0.000737 & 0.000898 \\
        Underbody & 0.025811 & 0.036540 & 0.000317 & 0.000492 \\
        Mirrors & 0.107031 & 0.153041 & 0.001456 & 0.001931 \\
        Exhaust & 0.034667 & 0.043683 & 0.000361 & 0.000545 \\
        Engine bay & 0.015090 & 0.023455 & 0.000226 & 0.000347 \\
        Front intake & 0.147676 & 0.151747 & 0.001127 & 0.001225 \\
        Control surfaces & 0.006988 & 0.017219 & 0.000190 & 0.000312 \\
        Remaining body & 0.037086 & 0.044238 & 0.000352 & 0.000474 \\
        \midrule
        \multicolumn{5}{@{}l}{\textit{X-MeshGraphNet}} \\
        Rear base & 0.008299 & 0.024921 & 0.000118 & 0.000236 \\
        Wheels & 0.026928 & 0.108701 & 0.000410 & 0.001197 \\
        Underbody & 0.014286 & 0.067006 & 0.000188 & 0.000696 \\
        Mirrors & 0.044546 & 0.128647 & 0.000588 & 0.001806 \\
        Exhaust & 0.022008 & 0.043400 & 0.000219 & 0.000513 \\
        Engine bay & 0.009341 & 0.028440 & 0.000142 & 0.000303 \\
        Front intake & 0.072779 & 0.370756 & 0.000589 & 0.001721 \\
        Control surfaces & 0.004331 & 0.041448 & 0.000141 & 0.000411 \\
        Remaining body & 0.017969 & 0.071592 & 0.000164 & 0.000594 \\
        \bottomrule
    \end{tabular*}
\end{table}

\begin{table}[t]
    \centering
    \small
    \caption{\textbf{Decomposition of the pressure \acs{sse} by region on the 48 \dml evaluation vehicles.} Rec.\ and Diff.\ are the squared reconstruction-error and prediction-difference terms of \cref{eq:app_sources_identity}, Cross is the cross term with its sign, and Total is the \acs{sse} of the prediction. Entries are means over the 48 vehicles in $10^{-3}\,C_p^2\,\mathrm{m}^2$.}
    \label{tab:app_sources_sse}
    \setlength{\tabcolsep}{2.4pt}
    \begin{tabular*}{\columnwidth}{@{\extracolsep{\fill}}lrrrr@{}}
        \toprule
        Region & Rec. & Diff. & Cross & Total \\
        \midrule
        \multicolumn{5}{@{}l}{\textit{FIGConvNet}} \\
        Whole car & 50.02004 & 30.00707 & $-1.60893$ & 78.41818 \\
        Rear base & 0.21512 & 0.39398 & $-0.03950$ & 0.56959 \\
        Wheels & 13.80666 & 8.46895 & $-0.49013$ & 21.78547 \\
        Underbody & 7.72118 & 7.56986 & 0.25394 & 15.54498 \\
        Mirrors & 2.72231 & 2.80067 & 0.09035 & 5.61332 \\
        Exhaust & 0.70034 & 0.44618 & $-0.03338$ & 1.11315 \\
        Engine bay & 0.22001 & 0.30144 & 0.00720 & 0.52864 \\
        Front intake & 4.45412 & 0.38387 & $-0.17124$ & 4.66675 \\
        Control surfaces & 0.00984 & 0.04752 & 0.00031 & 0.05767 \\
        Remaining body & 20.17047 & 9.59461 & $-1.22647$ & 28.53860 \\
        \midrule
        \multicolumn{5}{@{}l}{\textit{X-MeshGraphNet}} \\
        Whole car & 13.56398 & 221.46181 & 4.67675 & 239.70254 \\
        Rear base & 0.08475 & 0.66486 & $-0.00083$ & 0.74878 \\
        Wheels & 4.44458 & 69.62472 & 1.04750 & 75.11680 \\
        Underbody & 2.36122 & 50.13599 & 1.25668 & 53.75388 \\
        Mirrors & 0.47272 & 3.40963 & 0.10927 & 3.99161 \\
        Exhaust & 0.28216 & 0.76448 & 0.05629 & 1.10293 \\
        Engine bay & 0.08436 & 0.71311 & 0.02715 & 0.82461 \\
        Front intake & 1.05276 & 27.43732 & 0.24265 & 28.73273 \\
        Control surfaces & 0.00373 & 0.39050 & 0.00186 & 0.39610 \\
        Remaining body & 4.77769 & 68.32120 & 1.93620 & 75.03509 \\
        \bottomrule
    \end{tabular*}
\end{table}

Both predictors concentrate error at the front intake, but the sources of this error differ. For FIGConvNet, the mean reconstruction \ac{sse} at the intake is 11.60 times the mean prediction-difference \ac{sse}, and the reconstruction error is the larger term on 47 of the 48 vehicles. For X-MeshGraphNet, the mean prediction-difference \ac{sse} is 26.06 times the mean reconstruction \ac{sse}, and the prediction difference is the larger term on all 48 vehicles. The mean intake pressure \ac{rmse} of FIGConvNet is 0.147676 for the reconstructed reference and 0.151747 for the prediction, whereas these values are 0.072779 and 0.370756 for X-MeshGraphNet. At the front intake, the cross term of FIGConvNet is negative on 41 of the 48 vehicles, and on five vehicles its reconstruction \ac{sse} exceeds the \ac{sse} of the actual prediction. Such an excess is possible only when the cross term is negative and larger in magnitude than the prediction-difference term.

The drag load of the intake shows the same contrast. The median absolute \ac{cfd} load of the intake is 49.066 counts. The \ac{mae} of this load is 1.356 counts for the reconstructed reference of FIGConvNet and 1.591 counts for its prediction, against 0.381 and 12.246 counts for X-MeshGraphNet. In all of these comparisons, the reference and the predicted fields pass through the same transfer and use the same region labels.

\paragraph{Matching the number of reconstruction points.}
The comparison in \cref{fig:sources} uses 500,000 points for FIGConvNet and 3.5 million for X-MeshGraphNet. To test whether point count explains the different sources of pressure error at the front intake, we repeated the comparison on the same 48 \dml vehicles. We kept each predictor's stored predictions and interpolation rule fixed. We reconstructed both the predictions and the sampled \ac{cfd} pressures using 500,000 points and then a subset of 250,000. At 500,000 points, the reconstructed references had nearly identical mean intake pressure \ac{rmse} (0.1477 for FIGConvNet and 0.1466 for X-MeshGraphNet). Reconstruction was the larger \ac{sse} term for FIGConvNet on 47 of 48 vehicles, and the prediction difference was larger for X-MeshGraphNet on 46. At 250,000 points the same pattern held on 48 and 46 vehicles, respectively.

\subsection{Comparing Candidate Vehicles}\label{app:vehicles}

This subsection scores how well a predictor identifies which vehicle of a candidate pair has the lower load. We compare the nine predictors of each dataset in \cref{tab:scorecard}, with their weights fixed, on four targets, namely the signed streamwise loads of the rear base, the wheels, the underbody, and the whole car. The $qA_{\mathrm{ref}}$ stored for each vehicle converts coefficients to newtons. On \dstar, we form all pairs of test vehicles that share a body style. The 510 estateback (E), 480 fastback (F), and 410 notchback (N) vehicles give 129,795, 114,960, and 83,845 pairs, 328,600 in total. On \dml, we keep all 1128 pairs of the 48 evaluation vehicles, because its per-vehicle scores define no body-style groups. Both sets of pairs come from the fixed test sets, and we do not claim that paired vehicles have nearby geometries or differ by a controlled design change.

\begin{figure}[t!]
    \centering
    \small
    \includegraphics[width=\linewidth]{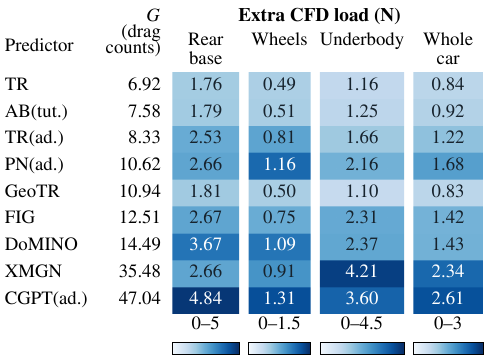}
    \caption{\textbf{Candidate-comparison loss of the nine predictors on \dstar.} Each cell gives the extra \acs{cfd} load, in N, that a predictor incurs by selecting the vehicle with the smaller predicted load, averaged over all 328,600 pairs of test vehicles with the same body style; lower is better. Each column has its own color scale, shown below it, and darker cells mark larger losses. Rows are ordered by the mean net drag error $G$, listed in drag counts. AB(tut.) is AB-UPT in its tutorial configuration.}
    \label{fig:app_vehicles_star}
\end{figure}

For each pair and target, the predictor selects the vehicle with the smaller predicted load. The \emph{candidate-comparison loss} is the \ac{cfd} load of the selected vehicle minus the smaller \ac{cfd} load of the pair, that is, the extra load incurred by a wrong selection. A tie in the predicted loads is resolved by a uniform random choice, and a tie in the \ac{cfd} loads has zero loss. The candidate-comparison loss is a mean over pairs, whereas $G$ and the regional \ac{mae} are means over vehicles, so these scores weight the body styles of \dstar differently. Estateback, fastback, and notchback vehicles receive 36.43\%, 34.29\%, and 29.29\% of the weight in a mean over vehicles and 39.50\%, 34.98\%, and 25.52\% in a mean over pairs. \Cref{fig:app_vehicles_star} shows the mean loss of every predictor and target on \dstar.

Uncertainty comes from a paired bootstrap over vehicles with 4096 draws. Each draw resamples the vehicles within each body style, keeping its size, and rebuilds the pairs of that style. When a draw contains a vehicle more than once, the pairs formed by its copies stay in the denominator with zero loss. All predictors and all targets share the same draws. \Cref{tab:app_vehicles_star,tab:app_vehicles_ml} report pointwise 95\% \acp{ci} for the loss of each predictor. For differences between predictors, the maximum absolute centered and standardized bootstrap deviation gives simultaneous 95\% intervals over the 36 pairwise contrasts and the four targets of each dataset. These intervals apply to the candidate-comparison losses. The rankings by $G$, $W$, and component \ac{mae} describe the fixed predictors on each test set.

\begin{table*}[t]
    \centering
    \small
    \caption{\textbf{Candidate-comparison losses of the nine predictors on \dstar.} Entries are mean losses in N over the 328,600 pairs of test vehicles with the same body style, with pointwise 95\% \acsp{ci} from the bootstrap over vehicles; lower is better. All nine predictors of the benchmark and all four targets are listed. Rows follow the order of the mean net drag error $G$, and labels follow \cref{tab:scorecard}.}
    \label{tab:app_vehicles_star}
    \setlength{\tabcolsep}{2.4pt}
    \begin{tabular*}{\textwidth}{@{\extracolsep{\fill}}lrrrr@{}}
        \toprule
        Predictor & Rear base & Wheels & Underbody & Whole car \\
        \midrule
        TR & 1.762 [1.589, 1.945] & 0.491 [0.450, 0.533] & 1.163 [1.050, 1.273] & 0.842 [0.750, 0.940] \\
        AB(tut.) & 1.795 [1.601, 1.986] & 0.506 [0.464, 0.549] & 1.246 [1.120, 1.376] & 0.915 [0.817, 1.020] \\
        TR(ad.) & 2.527 [2.283, 2.784] & 0.807 [0.741, 0.869] & 1.663 [1.505, 1.827] & 1.222 [1.100, 1.356] \\
        PN(ad.) & 2.661 [2.418, 2.916] & 1.162 [1.072, 1.254] & 2.161 [1.969, 2.353] & 1.679 [1.530, 1.853] \\
        GeoTR & 1.809 [1.624, 1.991] & 0.503 [0.459, 0.547] & 1.104 [0.996, 1.210] & 0.834 [0.749, 0.923] \\
        FIG & 2.674 [2.421, 2.938] & 0.753 [0.689, 0.818] & 2.312 [2.071, 2.563] & 1.420 [1.276, 1.577] \\
        DoMINO & 3.666 [3.321, 4.030] & 1.091 [1.001, 1.182] & 2.368 [2.156, 2.585] & 1.434 [1.293, 1.597] \\
        XMGN & 2.658 [2.408, 2.908] & 0.908 [0.839, 0.978] & 4.208 [3.827, 4.580] & 2.336 [2.112, 2.570] \\
        CGPT(ad.) & 4.839 [4.393, 5.317] & 1.313 [1.210, 1.420] & 3.597 [3.280, 3.911] & 2.611 [2.370, 2.864] \\
        \bottomrule
    \end{tabular*}
\end{table*}

\begin{table*}[t]
    \centering
    \small
    \caption{\textbf{Candidate-comparison losses of the nine predictors on \dml.} Entries are mean losses in N over the 1128 pairs of the 48 evaluation vehicles, with pointwise 95\% \acsp{ci} from the bootstrap over vehicles; lower is better. All nine predictors of the benchmark and all four targets are listed. Rows follow the order of the mean net drag error $G$, and labels follow \cref{tab:scorecard}.}
    \label{tab:app_vehicles_ml}
    \setlength{\tabcolsep}{2.4pt}
    \begin{tabular*}{\textwidth}{@{\extracolsep{\fill}}lrrrr@{}}
        \toprule
        Predictor & Rear base & Wheels & Underbody & Whole car \\
        \midrule
        GeoTR & 0.124 [0.049, 0.222] & 0.019 [0.003, 0.043] & 0.180 [0.079, 0.325] & 0.082 [0.025, 0.159] \\
        AB(tut.) & 0.195 [0.052, 0.410] & 0.047 [0.018, 0.085] & 0.328 [0.158, 0.556] & 0.060 [0.014, 0.141] \\
        TR & 0.223 [0.074, 0.433] & 0.035 [0.011, 0.070] & 0.299 [0.126, 0.578] & 0.135 [0.051, 0.249] \\
        DoMINO & 0.442 [0.213, 0.741] & 0.155 [0.072, 0.255] & 0.611 [0.315, 0.990] & 0.298 [0.102, 0.594] \\
        FIG & 0.800 [0.351, 1.311] & 0.087 [0.029, 0.175] & 0.693 [0.303, 1.235] & 0.365 [0.147, 0.635] \\
        TR(ad.) & 1.595 [1.020, 2.176] & 0.565 [0.328, 0.856] & 1.513 [0.759, 2.381] & 1.032 [0.493, 1.732] \\
        PN(ad.) & 0.896 [0.480, 1.394] & 0.706 [0.377, 1.083] & 5.333 [3.644, 7.057] & 8.034 [4.464, 11.784] \\
        XMGN & 1.423 [0.759, 2.121] & 2.696 [1.547, 3.992] & 6.144 [4.592, 7.595] & 13.567 [8.075, 19.211] \\
        CGPT(ad.) & 1.573 [1.009, 2.134] & 1.330 [0.641, 2.088] & 3.049 [1.901, 4.210] & 5.045 [2.600, 7.823] \\
        \bottomrule
    \end{tabular*}
\end{table*}

The bound $B$ covers a family of region-weighted outputs (\cref{app:cancellation_bounds}). Each candidate comparison fixes one load as the target. Among 36 predictor pairs per target, the loss ordering differs from the $G$ ordering on 5, 8, and 5 pairs for the rear base, wheels, and underbody on \dstar. The counts are 8, 7, and 6 for $W$ and 4, 2, and 3 for component \ac{mae}. On \dml, the counts are 3, 3, and 3 for $G$, 4, 2, and 2 for $W$, and 0, 1, and 2 for component \ac{mae}. On \dstar, Transolver has the lowest estimated loss on the rear base and the wheels, and on \dml, GeoTransolver has the lowest on all three components.

A higher $G$ can accompany a lower candidate-comparison loss. On \dstar, GeoTransolver has a higher $G$ than the adapted Transolver, 10.94 against 8.33 drag counts (whole-car force \ac{mae} of 21.730 against 16.701\,N), yet its losses on the rear base, the wheels, and the underbody are lower by 0.718, 0.304, and 0.559\,N, with simultaneous intervals [0.429, 1.007], [0.212, 0.397], and [0.345, 0.774]. The same order holds within each body style of \dstar.

A higher \ac{mae} can also accompany a lower candidate-comparison loss, because a bias common to all vehicles cancels in a load difference. Let $e_i=\widehat F_i-F_i$ be the error of the predicted load of vehicle $i$. The error of the predicted load difference between vehicles $i$ and $j$ is $e_i-e_j$, and its mean square over all pairs of $n$ vehicles equals $2n/(n-1)$ times the centered variance of the errors, $n^{-1}\sum_i(e_i-\bar e)^2$ with mean error $\bar e$. The candidate-comparison loss depends in addition on the gaps between the \ac{cfd} loads of the paired vehicles. On \dstar, X-MeshGraphNet has a higher wheel-force \ac{mae} than the adapted PointNet and than DoMINO in every body style but a lower candidate-comparison loss on the wheels, with differences of $-0.254$\,N [$-0.389$, $-0.118$] and $-0.183$\,N [$-0.318$, $-0.047$]. On \dml, the compact GNOT has a higher underbody-force \ac{mae} than X-MeshGraphNet, 44.171 against 15.183\,N, and a lower candidate-comparison loss, 3.049 against 6.144\,N, although the simultaneous interval of this difference is wide, [$-6.166$, $-0.023$]\,N. These differences between fixed predictors depend on the task and do not come from a learned bias correction.

\section{Guided Continuation Studies}\label{app:guidance}

\Cref{sec:improve} presents the main continuation experiments with adapted Transolver and PointNet on \dstar. The supplement extends these tests to six main-table architectures on \dstar (\cref{tab:app_architecture_wheels}) and transfers the \dstar pressure-loss weights to the two adapted predictors on \dml (\cref{app:force_targets}). The lift results in \cref{tab:app_lift_cancellation} measure cancellation in the fixed benchmark predictions. \Cref{app:guidance_setup,app:guidance_training} describe the starting models, target regions, training, and selection. \Cref{app:ten_epoch,app:extended} report the ten-epoch and longer studies. The remaining subsections cover force-target controls (\cref{app:force_targets}), field views and per-vehicle coverage (\cref{app:fields,app:coverage}), the reweighting study with its repetition from independently trained starting models (\cref{app:reweighting}), wheel guidance on held-out body styles (\cref{app:transfer}), stronger and alternative controls (\cref{app:larger_global_controls,app:adaptive_pressure}), and guidance on additional components (\cref{app:location_controls}).

\subsection{Starting Models, Region Diagnosis, and Matched Objectives}\label{app:guidance_setup}

Unless a subsection states otherwise, the continuation studies start from the fully trained adapted Transolver and adapted PointNet on \dstar, which share the split into 2000 training, 201 validation, and 1400 test vehicles and use a normalizer fitted on the training set. The starting checkpoint of each predictor is the one with the lowest global validation loss in its original training, namely epoch 39 (step 40,000) for Transolver and epoch 58 (step 59,000) for PointNet. This checkpoint, evaluated without continuation, is the original predictor. Every comparison is paired within one predictor and one starting checkpoint.

\begin{table}[t]
    \centering
    \small
    \caption{\textbf{Validation diagnosis of the candidate regions for Transolver.} Each column is a separate median over the \dstar validation vehicles. The first column is the regional-to-global ratio of pressure \acs{rmse}, and the shares refer to the surface area and to the area-weighted \acs{sse} of pressure.}
    \label{tab:app_guidance_candidates}
    \setlength{\tabcolsep}{2.4pt}
    \begin{tabular*}{\columnwidth}{@{\extracolsep{\fill}}lrrr@{}}
        \toprule
        Candidate & \makecell{Regional-to-global\\pressure \acs{rmse}} & \makecell{Area share\\(\%)} & \makecell{Pressure-\acs{sse}\\share (\%)} \\
        \midrule
        Rear base & 0.774 & 3.04 & 1.89 \\
        Wheels & 1.673 & 11.07 & 30.58 \\
        Underbody & 0.920 & 28.96 & 24.50 \\
        \bottomrule
    \end{tabular*}
\end{table}

The validation diagnosis selects the wheels as the guided region for both predictors. The rear base, the wheels, and the underbody are fixed as the three candidates before their diagnostics are computed. Their median absolute \ac{cfd} drag loads on the 201 validation vehicles are 114.42, 105.83, and 77.17\,N, respectively (\cref{app:wheel_partition}). Of the three, the wheels have the largest median regional-to-global pressure-\ac{rmse} ratio over all 201 validation vehicles. The validation ratios of the rear base, the wheels, and the underbody are 0.774, 1.673, and 0.920 for Transolver and 0.707, 1.679, and 0.861 for PointNet. \Cref{tab:app_guidance_candidates} adds the area share and the pressure-\ac{sse} share of each candidate for Transolver, where each column is a separate median over vehicles. A corroborating check on 64 training vehicles, selected by a fixed hash within each body style (22 estatebacks, 21 fastbacks, and 21 notchbacks), also ranks the wheels first among the three candidates for both predictors, with wheel ratios of 1.668 for Transolver and 1.656 for PointNet.

Wheel guidance adds the regional pressure term $\lambda\ell_R$ of \cref{eq:loss} with the wheels as the region $R$. The regional control is the first region other than the guided one in the fixed order rear base, wheels, underbody. This rule gives the rear base and does not consult the errors of the other regions. In the ten-epoch study, wheel guidance and rear-base guidance share the weight $\lambda$ and the form of the term, with $\epsilon=10^{-12}$ and $\ell_R$ computed for each vehicle and then averaged. The original loss of this study weights the relative errors of pressure and wall shear equally ($\beta=1$). The runs of each matched comparison use identical starting weights, normalizers, original \ac{cfd} targets, and region definitions.

\subsection{Training, Weight Selection, and Uncertainty}\label{app:guidance_training}

\Cref{tab:app_guidance_settings} lists the settings of the three continuation studies of \cref{sec:improve} that precede the reweighting study. This subsection describes the ten-epoch study and the test statistics that all studies share; \cref{app:extended} describes the two longer studies.

\begin{table}[t]
    \centering
    \small
    \caption{\textbf{Settings of the ten-epoch, forty-epoch, and follow-up continuation studies of \cref{sec:improve}.} In this section, TR and PN denote the adapted Transolver and PointNet, which are TR(ad.) and PN(ad.) in \cref{tab:scorecard}. Short, extended, and follow-up denote the ten-epoch study, the forty-epoch study, and the twenty further epochs that start from the guided forty-epoch model (TR guided 40). Epochs are counted in addition to the starting model, $\eta_0$ is the initial learning rate, $\beta$ the shear weight, and $\lambda$ the weight of the regional pressure term. The matched ordinary continuations use $\lambda=0$, and schedules and search grids are given in \cref{app:guidance_training,app:extended}. The test comparisons of \cref{fig:curves}(c) come from the separate reweighting study of \cref{app:reweighting}.}
    \label{tab:app_guidance_settings}
    \setlength{\tabcolsep}{2.4pt}
    \begin{tabular*}{\columnwidth}{@{\extracolsep{\fill}}lrrrrr@{}}
        \toprule
        Study & Starting model & Epochs & $\eta_0$ & $\beta$ & $\lambda$ \\
        \midrule
        TR short & Original & 10 & $10^{-4}$ & 1 & 0.5 \\
        PN short & Original & 10 & $5\!\times\!10^{-5}$ & 1 & 0.5 \\
        TR extended & Original & 40 & $10^{-4}$ & 2 & 0.5 \\
        \makecell[l]{TR\\follow-up} & TR guided 40 & 20 & $3\!\times\!10^{-5}$ & 2 & 1 \\
        \bottomrule
    \end{tabular*}
\end{table}

\paragraph{Ten-epoch training.}
The ten-epoch study restarts AdamW and its learning-rate schedule at the starting checkpoint, trains for ten further epochs, and keeps the final checkpoint. Each training vehicle appears once per epoch, so an effective batch size of two gives 1000 updates per epoch and 10,000 updates per run. The runs use a weight decay of $10^{-4}$, float32 precision, gradient clipping at 0.1, and a cosine decay of the learning rate to zero from an initial value of $10^{-4}$ for Transolver and $5\times10^{-5}$ for PointNet. Transolver runs A and B share a starting checkpoint. PointNet has a single continuation from its own checkpoint.

\paragraph{Batching.}
The two predictors form a batch in different ways. PointNet processes the two full-resolution vehicles of a batch in separate forward passes, averages the two per-vehicle losses, and performs one backward pass and one update. Separate passes avoid padding the smaller vehicle, whose padded positions would otherwise enter the spatial statistics of GroupNorm even with masked pooling. The global term of PointNet is therefore averaged over vehicles, whereas Transolver keeps the masked reduction over the batch that its original implementation uses. Ordinary continuation, rear-base guidance, and wheel guidance share the batching within each predictor.

\paragraph{Selection of the guidance weight.}
For the ten-epoch comparison of guidance locations in \cref{app:ten_epoch}, validation wheel-force error selects $\lambda$ under a bound on the global field error. The candidates are the ten-epoch runs of Transolver A with weights 0.25, 0.5, and 1.0, each scored at its final epoch. A weight is eligible if the sum of the mean validation relative errors of pressure and shear is no larger than that of the starting model and if the mean validation wheel-force error is lower than that of ordinary continuation. Among the eligible weights, the one with the lowest wheel-force error is selected, and the smaller weight wins a tie. The selected weight is $\lambda=0.5$. Rear-base guidance uses the same weight, and Transolver B and the regional PointNet runs reuse 0.5 without another search. The forty-epoch and follow-up studies (\cref{app:extended}) use validation wheel-pressure \ac{rmse} for selection. The main pressure-selected study in \cref{app:reweighting} also uses this pressure metric.

\paragraph{Test evaluation and uncertainty.}
The ten- and forty-epoch comparisons reuse the original 1400 \dstar test vehicles, which earlier evaluations had already inspected. The region and the settings of each study are fixed before its test evaluation, which scores the final checkpoint of every run on all 1400 vehicles. Percentage changes are ratios of means over the test set. The paired 95\% \acp{ci} are percentile intervals from 10,000 bootstrap draws of vehicles, stratified by body style so that every draw keeps 510 estateback, 480 fastback, and 410 notchback vehicles. The intervals condition on the trained weights of the compared runs, and the intervals of secondary outcomes have pointwise coverage unless stated otherwise.

\subsection{Ten-Epoch Test Results and Paired Changes}\label{app:ten_epoch}

\Cref{tab:app_ten_epoch_means} reports the rear-base and wheel-pressure \acp{rmse}, the wheel-force \ac{mae}, and the whole-car force \ac{mae} of every ten-epoch run. Each error is computed for each vehicle on the original \ac{cfd} cells and then averaged over vehicles. Pressure \ac{rmse} is dimensionless, in units of $C_p$. The wheel-force error integrates the signed traction of pressure and shear over the wheels, for the prediction and for the reference, and takes the absolute difference of the two streamwise forces in newtons; the whole-car force error uses the complete surface. \Cref{tab:app_ten_epoch_changes} reports the paired changes of the wheel errors under wheel guidance.

\begin{table}[t!]
    \centering
    \small
    \caption{\textbf{Mean field and force errors of every ten-epoch run on the 1400 \dstar test vehicles.} TR and PN denote the adapted Transolver and PointNet. A and B distinguish Transolver continuations from the same checkpoint. Rear-base and Wheel denote guidance on those regions. Pressure \acs{rmse} is in $C_p$ and force \acs{mae} in N.}
    \label{tab:app_ten_epoch_means}
    \setlength{\tabcolsep}{2.4pt}
    \begin{tabular*}{\columnwidth}{@{\extracolsep{\fill}}llrrrr@{}}
        \toprule
        & & \multicolumn{2}{c}{Pressure \acs{rmse}} & \multicolumn{2}{c}{Force \acs{mae} (N)} \\
        \cmidrule(lr){3-4}\cmidrule(lr){5-6}
        Predictor & Run & Rear-base & Wheels & Wheels & Whole car \\
        \midrule
        TR-A & Original & 0.041868 & 0.088294 & 7.019 & 16.701 \\
        TR-A & Ordinary & 0.041633 & 0.087732 & 6.932 & 16.679 \\
        TR-A & Rear-base & 0.038518 & 0.088084 & 6.889 & 15.856 \\
        TR-A & Wheel & 0.041850 & 0.085286 & 6.675 & 16.569 \\
        \midrule
        PN & Original & 0.043651 & 0.099668 & 8.078 & 21.243 \\
        PN & Ordinary & 0.043496 & 0.099295 & 8.072 & 20.981 \\
        PN & Rear-base & 0.040854 & 0.099554 & 8.155 & 20.600 \\
        PN & Wheel & 0.043649 & 0.097304 & 7.964 & 20.848 \\
        \midrule
        TR-B & Ordinary & 0.041617 & 0.087720 & 6.959 & 16.669 \\
        TR-B & Wheel & 0.041843 & 0.085267 & 6.684 & 16.590 \\
        \bottomrule
    \end{tabular*}
\end{table}

\begin{table}[t]
    \centering
    \small
    \caption{\textbf{Paired changes of the wheel errors under ten epochs of wheel guidance.} Entries are percentage changes of the mean error on the 1400 \dstar test vehicles relative to ordinary continuation and to rear-base guidance, with paired 95\% \acsp{ci} over vehicles in brackets. Negative values indicate a lower error under wheel guidance. TR and PN denote the adapted Transolver and PointNet. A and B distinguish Transolver continuations from the same checkpoint. Every ordinary and every available rear-base run is included; Transolver B has no rear-base run (--).}
    \label{tab:app_ten_epoch_changes}
    \setlength{\tabcolsep}{2.4pt}
    \begin{tabular*}{\columnwidth}{@{\extracolsep{\fill}}lrrr@{}}
        \toprule
        Predictor & Outcome & \makecell{Relative to\\ordinary (\%)} & \makecell{Relative to\\rear base (\%)} \\
        \midrule
        TR-A & \makecell[r]{Wheel\\pressure} & \makecell[r]{$-2.789$\\{[$-2.831$, $-2.746$]}} & \makecell[r]{$-3.177$\\{[$-3.225$, $-3.128$]}} \\
        TR-A & Wheel force & \makecell[r]{$-3.700$\\{[$-4.331$, $-3.064$]}} & \makecell[r]{$-3.110$\\{[$-3.907$, $-2.310$]}} \\
        PN & \makecell[r]{Wheel\\pressure} & \makecell[r]{$-2.005$\\{[$-2.036$, $-1.974$]}} & \makecell[r]{$-2.260$\\{[$-2.296$, $-2.223$]}} \\
        PN & Wheel force & \makecell[r]{$-1.338$\\{[$-1.739$, $-0.933$]}} & \makecell[r]{$-2.350$\\{[$-2.867$, $-1.833$]}} \\
        TR-B & \makecell[r]{Wheel\\pressure} & \makecell[r]{$-2.796$\\{[$-2.840$, $-2.751$]}} & -- \\
        TR-B & Wheel force & \makecell[r]{$-3.952$\\{[$-4.585$, $-3.316$]}} & -- \\
        \bottomrule
    \end{tabular*}
\end{table}

\paragraph{Effect of the guided region.}
Each form of regional pressure guidance improves the region that it targets. Relative to ordinary continuation, wheel guidance gives similar reductions for the two Transolver runs, 2.789\% and 2.796\% for the wheel-pressure \ac{rmse} and 3.700\% and 3.952\% for the wheel-force \ac{mae}, and it also improves both wheel errors of PointNet. Rear-base guidance gives the lowest rear-base pressure \ac{rmse}, whereas wheel guidance gives the lowest wheel-pressure and wheel-force errors. The matched regional control thus links each field and force improvement to the guided region.

\paragraph{Rear-base pressure on the full test set.}
\Cref{fig:fields}(a,b,d) combines field views on the original cells with a paired rear-base summary over all 1400 test vehicles. Over these vehicles, the mean rear-base pressure \ac{rmse} of Transolver A is 0.0416326 after ordinary continuation and 0.0385183 after rear-base guidance. The ratio of the two means gives a reduction of 7.4805\% with a paired 95\% \ac{ci} of [7.1989, 7.7615], and the error decreases on 1326 of the 1400 vehicles. The means of the estateback, fastback, and notchback vehicles decrease by 6.45\%, 8.44\%, and 7.77\%. Each vehicle contributes one area-weighted regional \ac{rmse} to the mean over vehicles, so the ratio of the two means and the distribution of per-vehicle percentage changes are different summaries.

\subsection{Extended Matched Continuation}\label{app:extended}

\paragraph{Forty-epoch study.}
A separate validation search tests wheel guidance with longer training, from the same Transolver starting model and on the same data split. The initial candidates combine the learning rates $\{10^{-4},3\times10^{-4}\}$ with the wheel weights $\lambda\in\{0.5,1,2,4\}$; they are screened at three epochs and promoted through ten, twenty, and forty epochs. For the two leading candidates at ten epochs, the search adds two separate variants: one doubles the wheel weight, capped at eight; the other changes only the shear weight to $\beta=2$. Every candidate has a matched ordinary continuation with the same learning rate, shear weight, vehicle order, and training length. A candidate is eligible if, relative to this matched ordinary continuation and not to the starting model, its mean validation wheel-pressure \ac{rmse} is lower, its wheel-force error is not higher, each global field error, $E_{C_p}$ and $E_{\mathbf C_f}$, is at most 1\% higher, and its whole-car force error is at most 2\% higher. Among the eligible checkpoints, the one with the lowest wheel-pressure \ac{rmse} in absolute terms on the 201 validation vehicles is selected.

The selected setting uses $\lambda=0.5$ and $\beta=2$ for forty epochs, or 40,000 updates. The selected run and its matched ordinary continuation both start at a learning rate of $10^{-4}$, which is reduced to 0.3 and then 0.1 times this value after epochs ten and twenty; promotion to a longer budget preserves this schedule. The ten-epoch study uses $\beta=1$, so the shear weight differs between the two studies but not within either matched comparison. The setting and the checkpoint are selected before the test evaluation.

On all 1400 test vehicles, the wheel-pressure \ac{rmse} decreases from 0.08844 after the matched ordinary continuation to 0.08478 after wheel guidance, a reduction of 4.14\%, and the streamwise wheel-force \ac{mae} decreases from 6.994\,N to 6.541\,N, a reduction of 6.48\%. The paired 95\% bootstrap \acp{ci} of the two reductions are [4.09, 4.20] and [5.61, 7.36]. The wheel-pressure error decreases on all 1400 vehicles and the wheel-force error on 905. Under the matched forty-epoch budget, wheel guidance thus improves both the field accuracy on the wheels and the force integrated over them.

\begin{figure*}[t!]
    \centering
    \small
    \includegraphics[width=\linewidth]{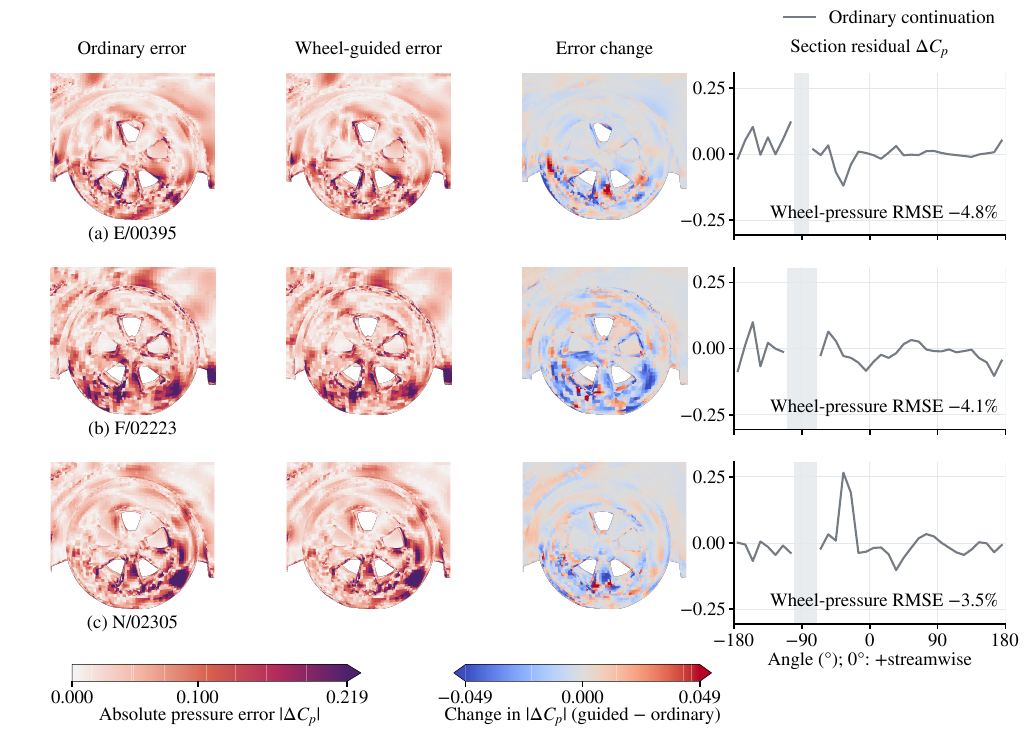}
    \caption{\textbf{Matched forty-epoch wheel fields on the first display vehicle of each body style.} Adapted Transolver, $\lambda=0.5$, $\beta=2$. The first three columns show the near-side front wheel: absolute pressure errors after ordinary continuation and after wheel guidance, and their change (guided minus ordinary; blue: lower error). The fourth column shows the signed residual of ordinary continuation (predicted minus reference $C_p$) in angular bins along the near-side front-tire section; angles are measured from the positive streamwise axis, and gray bands mark bins without intersected cells. Annotations give the change in wheel-region pressure \acs{rmse} relative to ordinary continuation, computed on all original wheel cells. The shared limits are 0.2190 for the absolute error and $\pm0.04898$ for the change, in $C_p$; saturation affects display colors only.}
    \label{fig:app_extended_fields_first}
\end{figure*}

\begin{figure*}[t!]
    \centering
    \small
    \includegraphics[width=\linewidth]{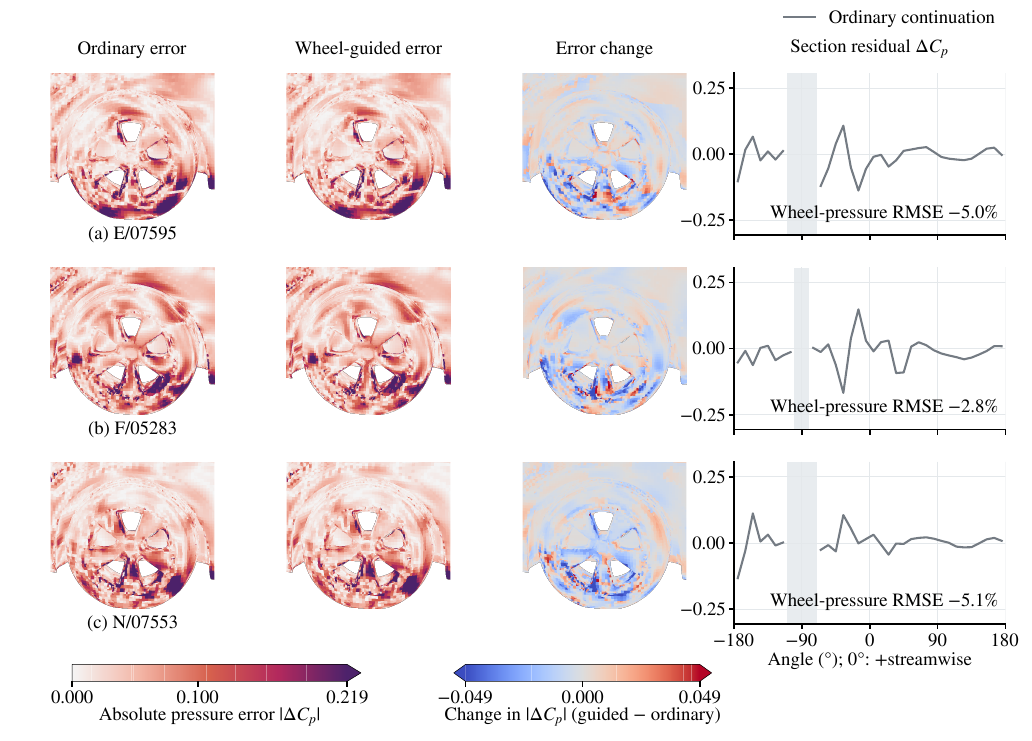}
    \caption{\textbf{The same forty-epoch comparison on the remaining display vehicles.} Columns, definitions, model, section geometry, and shared scales are those of \cref{fig:app_extended_fields_first}.}
    \label{fig:app_extended_fields_rest}
\end{figure*}

\Cref{fig:app_extended_fields_first,fig:app_extended_fields_rest} show this comparison on the near-side front wheel of the six display vehicles of \cref{app:fields}, two of each body style. Each row gives the absolute pressure errors of the ordinary and the guided model, their difference, and the signed pressure residual of ordinary continuation along a fixed tire section. The section residuals use only the front-tire cells that the section intersects, whereas the wheel metrics above use all wheel cells.

\paragraph{Twenty further epochs.}
A follow-up study, fixed in advance, starts all four of its runs from the selected guided forty-epoch checkpoint and adds twenty epochs. It compares ordinary continuation with wheel guidance at $\lambda=0.5$, 1, and 2, and all four runs keep $\beta=2$. AdamW starts at a learning rate of $3\times10^{-5}$, which is multiplied by 0.3 after the tenth additional epoch, and every run receives the same vehicle order and 20,000 updates. Checkpoints are scored after three, ten, and twenty additional epochs. A checkpoint is eligible if it meets the four conditions of the forty-epoch study relative to the matched ordinary continuation and, in addition, has a lower wheel-pressure error and no higher wheel-force error than the forty-epoch starting model. Among the eligible checkpoints, the lowest validation wheel-pressure \ac{rmse} in absolute terms selects wheel guidance with $\lambda=1$ after twenty additional epochs.

\begin{table}[t]
    \centering
    \small
    \caption{\textbf{Wheel errors of the extended Transolver continuations on the 1400 \dstar test vehicles.} Rows show the original predictor, the guided forty-epoch model, and the two models obtained from it by twenty epochs of ordinary continuation or of wheel guidance with $\lambda=1$. The wheel-pressure \acs{rmse} is in $C_p$ and the wheel-force \acs{mae} in N.}
    \label{tab:app_extended_wheel_errors}
    \setlength{\tabcolsep}{2.4pt}
    \begin{tabular*}{\columnwidth}{@{\extracolsep{\fill}}lrr@{}}
        \toprule
        Model & \makecell{Wheel\\\acs{rmse}} & \makecell{Wheel force\\(N)} \\
        \midrule
        \makecell[l]{Original\\Transolver} & 0.088294 & 7.018968 \\
        \makecell[l]{Forty-epoch\\guided model} & 0.084778 & 6.541459 \\
        \makecell[l]{Guided model + twenty\\ordinary epochs} & 0.086115 & 6.736903 \\
        \makecell[l]{Guided model + twenty\\guided epochs} & 0.083664 & 6.365576 \\
        \bottomrule
    \end{tabular*}
\end{table}

\Cref{tab:app_extended_wheel_errors} lists the test errors of the four models involved. Relative to the original predictor, the selected model after forty plus twenty epochs lowers the wheel-pressure \ac{rmse} by 5.24\% and the wheel-force \ac{mae} by 9.31\%, with paired 95\% \acp{ci} of [5.16, 5.33] and [7.96, 10.61]. Relative to the matched ordinary continuation over the same twenty additional epochs, the reductions are 2.85\% and 5.51\%, with paired 95\% \acp{ci} of [2.80, 2.89] and [4.60, 6.41]. The first comparison measures the total improvement on the wheels after continuation, and the second isolates the regional term within the additional training budget. Over these twenty epochs, ordinary continuation raises both wheel errors above those of the guided forty-epoch starting model, whereas wheel guidance lowers both, so the second reduction combines the two changes.

In absolute terms, the final guided model lowers the wheel-force \ac{mae} of the original predictor by 0.653\,N. Across all 1400 test vehicles, the \ac{cfd} wheel force has a median of 108.72\,N and an interquartile range from 98.21\,N to 132.75\,N.

\subsection{Force-Target Controls and Candidate Comparisons}\label{app:force_targets}

The continuations of \cref{sec:improve} add only a pressure term to the loss. This subsection adds force terms as well. It continues AB-UPT on \dstar with a joint objective on the wheel fields and on the regional and cellwise drag-error levels of \cref{eq:gbw}, and it then tests the added terms, the force level that serves as the target, the tuning budget, the cell sampling, and the partition in separate matched studies. A final analysis returns to the Transolver and PointNet continuations and measures whether wheel guidance improves the choice between candidate vehicles. Throughout this subsection, $G$, $B$, and $W$ are expressed as streamwise forces in newtons and not in drag counts, and, unless a caption states otherwise, bracketed values are paired 95\% bootstrap intervals over vehicles (\cref{sec:setup}).

\paragraph{Joint field and force objective.}
AB-UPT retains its native loss $\mathcal L_{\mathrm{native}}$ and the Lion optimizer, with the matched continuation schedule specified below. The native loss acts on normalized outputs and is the mean squared error of pressure plus the mean squared error of the three-channel wall shear, averaged over the channels. The joint objective adds wheel-field terms and force terms with a common weight $\gamma$,
\begin{equation}
    \mathcal L_{\mathrm{joint}}=\mathcal L_{\mathrm{native}}+\tfrac{\gamma}{2}\bigl[\ell_R(C_p)+\ell_R(\mathbf C_f)+\widetilde B+\widetilde W\bigr],
    \label{eq:app_force_targets_joint}
\end{equation}
where $R$ is the wheel region. The field terms $\ell_R(C_p)$ and $\ell_R(\mathbf C_f)$ are the regional losses of pressure and wall shear in the form of \cref{eq:loss}, each normalized by the \ac{rms} of its reference field over the whole surface. A tilde denotes division by the area-integrated absolute streamwise traction of the \ac{cfd} reference over the whole vehicle, so $\widetilde B$ and $\widetilde W$ are the normalized regional and cellwise force errors (\cref{app:cancellation_bounds}).

\paragraph{Selection of the joint configuration.}
A validation search over 20 configurations selects the objective and its weight. The base learning rate of the continuation is $4.80329769\times10^{-6}$, one tenth of the scheduled rate saved in the starting checkpoint. The base rate is multiplied by 2 or by 4, and each multiplier is combined with ordinary continuation and with three objectives at three weights each, namely wheel guidance (0.25, 0.5, and 1), wheel-field guidance on pressure and shear (0.25, 0.5, and 1), and the joint objective (0.125, 0.25, and 0.5). For wheel-field guidance, the grid weight multiplies the mean of the two regional field terms, so each field term receives half of it, whereas wheel guidance multiplies its pressure term directly. Every configuration is evaluated on the 201 validation vehicles after one and after three epochs. A configuration is eligible if its wheel-pressure \ac{rmse} is lower than that of ordinary continuation and at least 0.5\% lower than that of the original predictor, and if its wheel-force error is no higher than that of either. Relative to both of these references, its global pressure and shear errors may also rise by at most 1\% and its whole-car force error by at most 2\%. Among the eligible configurations, the lowest wheel-pressure \ac{rmse} selects the joint objective with weight $\gamma=0.5$ and learning-rate multiplier 2 after three epochs, so each added term of \cref{eq:app_force_targets_joint} has coefficient 0.25. This selection precedes the evaluation on the 1400 test vehicles.

\paragraph{Joint guidance against ordinary continuation.}
\Cref{tab:app_force_targets_joint} compares the selected joint run with ordinary continuation on the test set. The two runs share the starting weights, the learning rate, and the training budget, and they differ in the added terms. Joint guidance lowers the whole-car force error, which is the net drag error $G$, by 15.81\% [12.53, 18.94] relative to ordinary continuation and by 7.44\% relative to the original predictor. The wheel-pressure \ac{rmse}, the wheel-force error, and $B$ are also lower than under ordinary continuation, by 0.37\%, 3.94\%, and 6.08\%.

\begin{table}[t!]
    \centering
    \small
    \caption{\textbf{Joint field and force guidance of AB-UPT on the 1400 \dstar test vehicles.} Wheel \acs{rmse} is the pressure \acs{rmse} of the wheels in $C_p$. Wheel force, whole-car force (the net error $G$), and $B$ are absolute streamwise-force errors in N. The ordinary and joint runs share the starting weights, the learning rate, and the three-epoch budget. The last row gives the relative change from the ordinary to the joint run, and bold marks the lowest error in each column.}
    \label{tab:app_force_targets_joint}
    \setlength{\tabcolsep}{2.4pt}
    \begin{tabular*}{\columnwidth}{@{\extracolsep{\fill}}lrrrr@{}}
        \toprule
        Run & \makecell{Wheel\\\acs{rmse}} & \makecell{Wheel\\force} & \makecell{Whole-car\\force} & $B$ \\
        \midrule
        Original & 0.07324 & 5.856 & 15.032 & 32.136 \\
        Ordinary & 0.07165 & 5.752 & 16.526 & 30.404 \\
        Joint & \textbf{0.07138} & \textbf{5.525} & \textbf{13.913} & \textbf{28.557} \\
        Change (\%) & $-0.37$ & $-3.94$ & $-15.81$ & $-6.08$ \\
        \bottomrule
    \end{tabular*}
\end{table}

\paragraph{Contribution of each added term.}
Four runs with fixed objectives separate the contributions of the added terms. The objectives grow step by step from ordinary continuation to $\widetilde W$ alone, to the wheel-field terms plus $\widetilde W$, and to the full joint objective, and every added term has coefficient 0.25. All other settings are shared. The runs start from the checkpoint of epoch 85 of the original training with its optimizer and mixed-precision gradient-scaler state, and they use the Lion optimizer, float16 precision, weight decay 0.05, gradient clipping at 0.25, a learning rate of $9.60659538\times10^{-6}$, a warmup of 200 updates, and a continuation cosine horizon of 20,000 updates. Each run stops after 6000 successful updates, the end of the third epoch. The runs see the same order of batches and the same sampled cells, so their comparison is paired.

Training operates on sampled cells. Each training sample consists of 16,384 anchor cells and 32,768 query cells disjoint from them, a total of 49,152 valid cells sampled uniformly. The network outputs are first converted back to physical coefficients with the stored training normalizers, and the shared normalization offset cancels in the paired residuals. The force terms are computed on the sampled cells, and each signed regional sum is scaled by the ratio of the number of valid cells of the vehicle to the number of sampled cells before its absolute value is taken. Test metrics always use the complete valid surface.

\begin{table}[t!]
    \centering
    \small
    \caption{\textbf{Test means of the AB-UPT runs with incrementally added terms on the 1400 \dstar test vehicles.} Global pressure and global shear are relative $L_2$ errors, wheel pressure is the \acs{rmse} in $C_p$, and the wheel-force error, $G$, and $B$ are in N. All four runs are tested on the complete valid surface at their fixed final checkpoints after three epochs.}
    \label{tab:app_force_targets_ablation}
    \setlength{\tabcolsep}{2.4pt}
    \begin{tabular*}{\columnwidth}{@{\extracolsep{\fill}}lrrrr@{}}
        \toprule
        Metric & Ordinary & $W$ only & \makecell{Wheel fields\\+ $W$} & Full joint \\
        \midrule
        \makecell[l]{Global\\pressure} & 0.1358418 & 0.1355093 & 0.1356254 & 0.1356448 \\
        \makecell[l]{Global\\shear} & 0.1977048 & 0.1976083 & 0.1974857 & 0.1973814 \\
        \makecell[l]{Wheel\\pressure} & 0.07165241 & 0.07152609 & 0.07146714 & 0.07138412 \\
        Wheel force & 5.752065 & 5.861062 & 5.767174 & 5.525189 \\
        $G$ & 16.52553 & 16.08775 & 15.27491 & 13.91307 \\
        $B$ & 30.40444 & 29.76185 & 29.29280 & 28.55651 \\
        \bottomrule
    \end{tabular*}
\end{table}

\Cref{tab:app_force_targets_ablation} reports the test means of the four runs. Adding $\widetilde B$ to the wheel-field terms plus $\widetilde W$, which is the step from the column Wheel fields + $W$ to the column Full joint, lowers the mean $G$ by 1.361843\,N. Because $G$ equals $B$ minus the error that cancels between regions, this reduction has two parts. The mean $B$ falls by 0.736295\,N, and the cancellation between regions, $B-G$, grows by 0.625548\,N. The wheel-force error falls by 0.242\,N [0.131, 0.355]. We specified these controls after the first joint result and fixed their objectives and final checkpoints before training. Each step adds terms while the coefficients of the retained terms stay fixed.

\paragraph{Regional, net, and cellwise force targets.}
The next control compares the three force levels as training targets at the same coefficient. All of its runs share the base objective
\begin{equation}
    \mathcal L_0=\mathcal L_{\mathrm{native}}+0.25\bigl[\ell_R(C_p)+\ell_R(\mathbf C_f)+\widetilde W\bigr],
    \label{eq:app_force_targets_base}
\end{equation}
which consists of the wheel-field terms plus $\widetilde W$. Three further objectives each add a single term to this base, $0.25\widetilde B$, $0.25\widetilde G$, or $0.25\widetilde W$, and thereby provide regional, net, and stronger cellwise force guidance. The first addition recovers the joint objective of \cref{eq:app_force_targets_joint} with $\gamma=0.5$, and the last doubles the total coefficient of $\widetilde W$ to 0.50. The base, the coefficient, the starting checkpoint, and the budget of 6000 updates are the same for all objectives, so the runs differ only in the force level of the added term.

Two further continuations (A and B) start from the same pretrained weights. Within each run, the objectives share the batch order, sampled cells, and initial random state. The original continuation (Initial in \cref{tab:app_force_targets_fixed}) used separate random streams for batch order and cell sampling. At the fixed coefficient, the $B$ target yields a lower test $G$ than the $G$ target itself, by 9.79\% [7.71, 11.86] in run A and by 5.13\% [2.60, 7.67] in run B.

\begin{table}[t!]
    \centering
    \small
    \caption{\textbf{Force targets at a fixed coefficient on the 1400 \dstar test vehicles.} Base is the objective $\mathcal L_0$ of \cref{eq:app_force_targets_base}, and each further objective adds the named force level with coefficient 0.25. Initial, A, and B denote matched continuations of 6000 updates from the same starting checkpoint. Mean $G$ and $B$ are in N.}
    \label{tab:app_force_targets_fixed}
    \setlength{\tabcolsep}{2.4pt}
    \begin{tabular*}{\columnwidth}{@{\extracolsep{\fill}}lrrr@{}}
        \toprule
        Run & Objective & $G$ & $B$ \\
        \midrule
        Initial & Base & 15.275 & 29.293 \\
        Initial & Base + $B$ & 13.913 & 28.557 \\
        Initial & Base + $G$ & 14.455 & 29.874 \\
        Initial & Base + $W$ & 15.659 & 29.379 \\
        A & Base & 17.939 & 30.701 \\
        A & Base + $B$ & 13.944 & 28.536 \\
        A & Base + $G$ & 15.457 & 32.277 \\
        A & Base + $W$ & 16.634 & 30.035 \\
        B & Base & 15.796 & 29.442 \\
        B & Base + $B$ & 14.131 & 29.324 \\
        B & Base + $G$ & 14.896 & 29.711 \\
        B & Base + $W$ & 16.191 & 29.164 \\
        \bottomrule
    \end{tabular*}
\end{table}

\paragraph{Equal tuning budgets.}
To give every target the same tuning budget, we then search the coefficient $\alpha$ of each added term over $\{0,0.125,0.25,0.5\}$. The value $\alpha=0$ is the base objective $\mathcal L_0$ without an addition, which all searches share. Every run has the same budget of 6000 updates, and the lowest $G$ on the 201 validation vehicles selects the coefficient of each target, with ties resolved in favor of the smaller $\alpha$. Test results take no part in the selection. \Cref{tab:app_force_targets_selected} reports the run that the validation selects for each target and run. Relative to the selected $G$ target, the selected $B$ target lowers the test $G$ by 2.86\% in run A and by 2.99\% in run B (0.412 and 0.423\,N), and it lowers the test $B$ by 5.71\% and 6.74\%. Relative to the original predictor, the selected $B$ target lowers $G$ by 6.93\% and 8.77\%.

\begin{table}[t!]
    \centering
    \small
    \caption{\textbf{Force targets with validation-selected coefficients.} Every target is searched over the same four coefficients $\alpha$, including the shared base with $\alpha=0$, and the lowest validation $G$ selects the row. All selected runs and base controls use 6000 updates and are tested on the 1400 \dstar test vehicles. A target whose search selects $\alpha=0$ repeats the base row. Val.\ and Test denote the validation and test means, in N.}
    \label{tab:app_force_targets_selected}
    \setlength{\tabcolsep}{2.4pt}
    \begin{tabular*}{\columnwidth}{@{\extracolsep{\fill}}lrrrr@{}}
        \toprule
        Added target & $\alpha$ & \makecell{Val.\\$G$} & \makecell{Test\\$G$} & \makecell{Test\\$B$} \\
        \midrule
        \multicolumn{5}{@{}l}{\textit{Run A}} \\
        Base & 0 & 18.219 & 17.939 & 30.701 \\
        $B$ & 0.125 & 15.210 & 13.990 & 29.196 \\
        $G$ & 0.125 & 15.640 & 14.403 & 30.962 \\
        $W$ & 0.5 & 16.638 & 15.970 & 29.813 \\
        \midrule
        \multicolumn{5}{@{}l}{\textit{Run B}} \\
        Base & 0 & 16.713 & 15.796 & 29.442 \\
        $B$ & 0.5 & 15.519 & 13.714 & 28.175 \\
        $G$ & 0.5 & 15.796 & 14.137 & 30.212 \\
        $W$ & 0 & 16.713 & 15.796 & 29.442 \\
        \bottomrule
    \end{tabular*}
\end{table}

\paragraph{Force terms on the full surface.}
Ten runs compute the added force term on every valid cell, using $G$, $B$ on \ac{cad} regions (physical $B$), or $B$ on seven longitudinal slabs (spatial $B$). To construct the geometry-only control, we stably sort cells by streamwise position and cut only between cells to match the sorted areas of the physical regions. Each slab area agrees with its target within twice the largest cell area plus numerical tolerance.

All runs, including the base, share starting weights, optimizer state, geometry and anchor samples, and 6000 updates. The base loss $\mathcal L_0$ uses the same 49,152 sampled cells at the start of the expanded query set. The lowest validation $G$ selects among the same four coefficients for each target.

For each vehicle, we divide absolute load errors on the rear base, wheels, and underbody by their training-set \ac{rms} \ac{cfd} loads (130.0073, 119.9668, and 81.4034\,N). The largest of these three relative errors is the component metric. We report its mean and 95th percentile over vehicles as percentages.

\begin{table}[t!]
    \centering
    \small
    \caption{\textbf{Full-surface force targets with validation-selected coefficients and their common base.} Physical $B$ sums over the \acs{cad} regions and spatial $B$ over seven longitudinal slabs. Each target is searched over the same four coefficients $\alpha$. All selected runs use 6000 updates, the same 201 validation vehicles, and the same 1400 \dstar test vehicles. Val.\ and Test denote the validation and test means, in N.}
    \label{tab:app_force_targets_full_surface}
    \setlength{\tabcolsep}{2.4pt}
    \begin{tabular*}{\columnwidth}{@{\extracolsep{\fill}}lrrrr@{}}
        \toprule
        Target & $\alpha$ & Val.\ $G$ & Test $G$ & Test $B$ \\
        \midrule
        Base & 0 & 17.919 & 17.523 & 30.617 \\
        $G$ & 0.125 & 16.611 & 14.853 & 32.153 \\
        Physical $B$ & 0.125 & 15.107 & 13.789 & 29.621 \\
        Spatial $B$ & 0.25 & 14.739 & 13.946 & 30.196 \\
        \bottomrule
    \end{tabular*}
\end{table}

\Cref{tab:app_force_targets_full_surface} compares the validation-selected targets. Physical $B$ and $G$ both select $\alpha=0.125$. Physical $B$ lowers $G$ by 7.16\% ($-1.064$\,N [$-1.490$, $-0.638$]) and the 95th percentile of the component metric by 5.77\%. Against spatial $B$ ($\alpha=0.25$), the 95th percentile falls by 2.96\% and $G$ differs by $-0.156$\,N [$-0.316$, 0.007]. Against the original predictor, physical $B$ lowers $G$, global pressure error, and global shear error by 8.266\%, 2.867\%, and 1.759\%. \Cref{tab:app_force_targets_component} reports paired component-metric differences in percentage points, using 4096 vehicle bootstrap draws conditional on the fitted weights and training-set \ac{rms} values.

\begin{table}[t!]
    \centering
    \small
    \caption{\textbf{Differences in the full-surface component metric between physical $B$ and its matched controls.} Values are the selected physical $B$ run minus the control, for the 95th percentile and for the mean of the metric, in percentage points, with paired 95\% \acsp{ci} in brackets.}
    \label{tab:app_force_targets_component}
    \setlength{\tabcolsep}{2.4pt}
    \begin{tabular*}{\columnwidth}{@{\extracolsep{\fill}}lrr@{}}
        \toprule
        Control & 95th percentile & Mean \\
        \midrule
        $G$ & \makecell[r]{$-1.428$\\{}[$-1.869$, $-0.405$]} & \makecell[r]{$-0.402$\\{}[$-0.531$, $-0.270$]} \\
        Spatial $B$ & \makecell[r]{$-0.711$\\{}[$-1.488$, $-0.128$]} & \makecell[r]{$-0.280$\\{}[$-0.374$, $-0.186$]} \\
        Base & \makecell[r]{$-1.227$\\{}[$-2.173$, $-0.539$]} & \makecell[r]{$-0.573$\\{}[$-0.689$, $-0.458$]} \\
        \bottomrule
    \end{tabular*}
\end{table}

\paragraph{Choice between candidate vehicles by wheel load.}
The excess load is zero for a correct choice and equals the \ac{cfd} wheel-load gap for a wrong choice (\cref{app:vehicles}). Across 328,600 same-style pairs of 1400 \dstar test vehicles, the median gap is 21.1842\,N and a random choice incurs a mean excess load of 14.3228\,N. Wheel guidance lowers the mean excess load relative to ordinary continuation in all four runs (\cref{tab:app_force_targets_wheel_choice}), from 0.790111 to 0.715340\,N for the forty-epoch Transolver.

Validation wheel-pressure \ac{rmse} selects wheel weight 4 and global weight 64 (\cref{app:larger_global_controls}). Against this control, the mean excess load falls by 6.48--8.17\%. For PointNet it falls from 1.163 to 1.068\,N and accuracy rises from 85.15\% to 85.86\%. On 1,111 same-style nearest pairs (\ac{rms} distance over 20 range-normalized design parameters), the mean excess load falls by 2.26--6.67\%. All three simultaneous intervals include zero. Each pair receives the product of its two vehicle bootstrap counts. Under the common pressure cap (\cref{tab:app_held_style_cap}), Transolver lowers mean loss by 4.98\% across held-out estateback pairs and 2.99\% across fastback pairs. The estateback gain survives correction over eight comparisons.

\begin{table}[t!]
    \centering
    \small
    \caption{\textbf{Choosing the candidate with lower wheel load.} Top, change in excess load (mN) on the original cohort, with simultaneous 95\% intervals from 4096 vehicle resamples within body style. Bottom, correct choices (out of 1,013) and mean excess load in newtons for the global control and the wheel candidate on the additional cohort. A correct choice incurs zero excess load. TR10-A and TR10-B share one starting checkpoint. In the lower panel, A and B denote independent starting fits within each architecture.}
    \label{tab:app_force_targets_wheel_choice}
    \setlength{\tabcolsep}{2.4pt}
    \begin{tabular*}{\columnwidth}{@{\extracolsep{\fill}}lrrr@{}}
        \toprule
        & Ordinary & \multicolumn{2}{c}{Global control} \\
        \cmidrule(l){3-4}
        Run & All pairs & All pairs & Nearest pairs \\
        \midrule
        TR10-A & \makecell[r]{$-38.3$\\{$[-54.3,-22.2]$}} & \makecell[r]{$-49.6$\\{$[-68.7,-31.8]$}} & \makecell[r]{$-78.6$\\{$[-277.6,41.5]$}} \\
        TR10-B & \makecell[r]{$-39.3$\\{$[-55.0,-23.6]$}} & \makecell[r]{$-49.4$\\{$[-67.9,-31.2]$}} & \makecell[r]{$-72.5$\\{$[-271.7,45.6]$}} \\
        PN10 & \makecell[r]{$-40.9$\\{$[-58.0,-23.7]$}} & \makecell[r]{$-95.0$\\{$[-132.6,-61.0]$}} & \makecell[r]{$-28.8$\\{$[-229.5,137.6]$}} \\
        TR40 & \makecell[r]{$-74.8$\\{$[-97.6,-51.9]$}} & \multicolumn{2}{c}{---} \\
        \bottomrule
    \end{tabular*}
\begin{tabular*}{\columnwidth}{@{\extracolsep{\fill}}lrrrr@{}}
    \toprule
    & \multicolumn{2}{c}{Global control} & \multicolumn{2}{c}{Wheel candidate}\\
    \cmidrule(lr){2-3}\cmidrule(l){4-5}
    Initial fit & Correct & Excess (N) & Correct & Excess (N)\\
    \midrule
    TR-A & 868 & 0.867 & 882 & 0.716 \\
    TR-B & 862 & 0.884 & 878 & 0.746 \\
    PN-A & 839 & 1.066 & 861 & 0.851 \\
    PN-B & 847 & 0.972 & 869 & 0.814 \\
    \bottomrule
\end{tabular*}
\end{table}

The additional cohort comprises 1,266 \dstar vehicles outside the original training, validation and test sets. Geometry alone defines the 1,013 same-style nearest pairs. The median \ac{cfd} wheel-load difference within a pair is 12.66\,N. The additional cohort uses two independent starting fits per architecture. The two cohorts in \cref{tab:app_force_targets_wheel_choice} thus differ in both vehicles and starting fits. Each additional-cohort fit uses the fixed wheel weight of 4 and the whole-surface weight of 64 selected by validation wheel-pressure \ac{rmse}.

Over the 1,266 additional vehicles, the wheel-force \ac{mae} is 11.65--13.44\% lower for the wheel candidate than for its global control. Across the 1,013 pairs, the \ac{mae} of the predicted wheel-load difference is 10.92--12.05\% lower. The two Transolver fits select the lower-load car in 14 and 16 more pairs, respectively. Each PointNet fit selects it in 22 more pairs (\cref{tab:app_force_targets_wheel_choice}). Mean excess load across all pairs falls by 0.14--0.22\,N. With 10,000 vehicle resamples within body style and simultaneous intervals over the four fits per outcome, both PointNet accuracy intervals lie above zero and both Transolver intervals include zero. The electronic tables accompanying \cref{tab:app_force_targets_wheel_choice} give the two loads for each vehicle alongside its \ac{cfd} reference, each pair's choice, and intervals using either vehicles or connected groups of pairs as the resampling unit.

\begin{figure*}[t!]
    \centering
    \small
    \includegraphics[width=\linewidth]{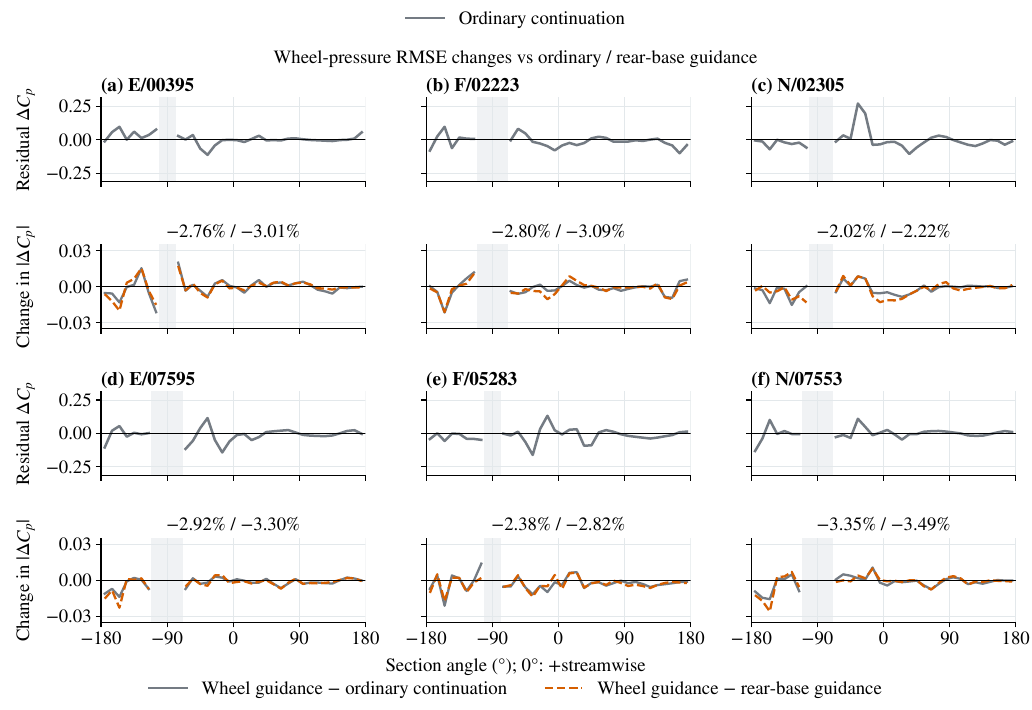}
    \caption{\textbf{Front-wheel residuals of the six Transolver display vehicles.} Ten-epoch continuations use $\lambda=0.5$. Upper panels show ordinary-continuation pressure minus \acs{cfd} pressure in 36 length-weighted angular bins of the near-side front-tire section. Lower panels show the change in mean absolute pressure error under wheel guidance relative to ordinary continuation and to rear-base guidance; negative values denote lower error. Angles run from the positive streamwise axis toward the positive vertical axis, and gray bands mark bins without intersected cells. Annotations give the changes in wheel-region pressure \acs{rmse}, computed on all wheel cells, relative to ordinary continuation and to rear-base guidance. Each row type shares its vertical scale across all six vehicles and with \cref{fig:app_fields_sections_pointnet}.}
    \label{fig:app_fields_sections_transolver}
\end{figure*}

\begin{figure*}[t!]
    \centering
    \small
    \includegraphics[width=\linewidth]{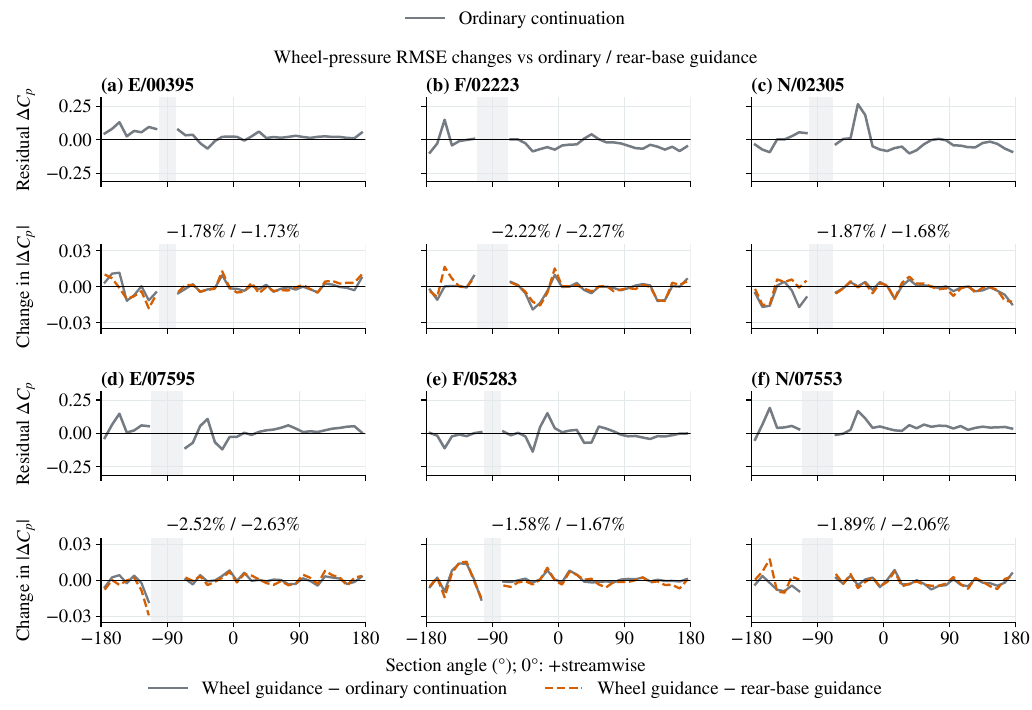}
    \caption{\textbf{Front-wheel residuals of the six PointNet display vehicles.} Panels, definitions, ten-epoch settings, and vertical scales are those of \cref{fig:app_fields_sections_transolver}: upper panels show the binned signed residual of ordinary continuation, and lower panels the change in absolute error under wheel guidance relative to the two controls. Curves cover only the front-tire section, whereas the annotated \acs{rmse} changes use all wheel cells.}
    \label{fig:app_fields_sections_pointnet}
\end{figure*}

\paragraph{Wheel guidance on \dml.}
Each adapted \dml predictor continued for ten epochs on 435 training vehicles with the pressure weights selected on \dstar (wheel 4, global 64). On the 48 test vehicles, wheel guidance lowered wheel-pressure \ac{rmse} by 6.63\% for Transolver and 4.19\% for PointNet versus the global control. Wheel force entered only the evaluation. Wheel-force \ac{mae} fell from 5.071 to 4.235\,N (16.48\%) and from 6.748 to 5.895\,N (12.64\%), respectively. Ordinary continuation gave 5.328 and 7.337\,N. All four simultaneous 95\% intervals favored guidance over the global control (10,000 paired vehicle resamples).

Among 40 nearest-neighbor pairs (16 design parameters scaled by their training ranges), wheel guidance identified the lower \ac{cfd} wheel load in 38 pairs for Transolver and 35 for PointNet. The global control selected correctly in 35 and 34 pairs, and ordinary continuation in 34 for both models. Intervals for the accuracy differences included zero. Relative to the global control, the mean absolute error in the predicted wheel-load difference fell from 5.65 to 4.99\,N for Transolver (11.64\%) and from 5.84 to 5.10\,N for PointNet (12.70\%).

\begin{figure*}[t!]
    \centering
    \small
    \includegraphics[width=\linewidth]{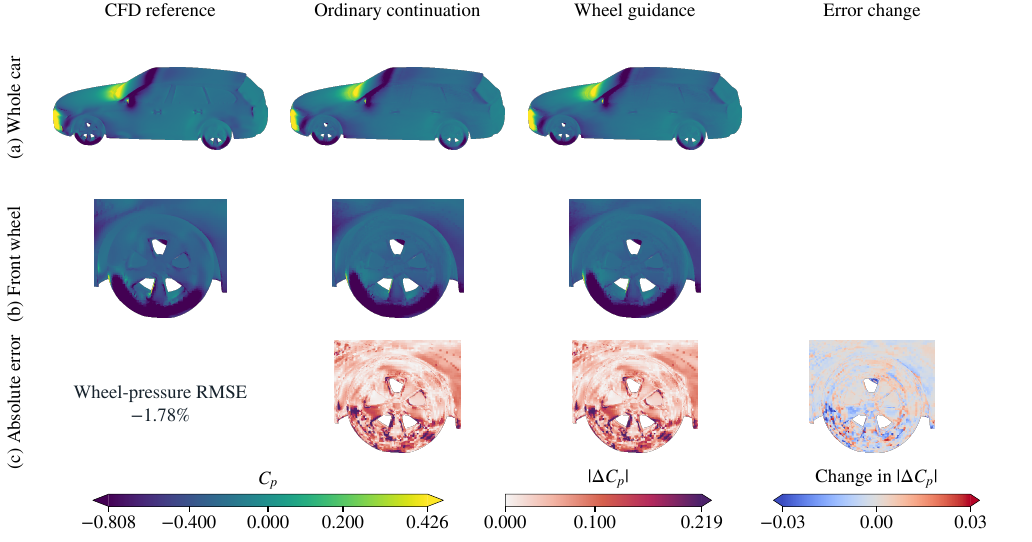}
    \caption{\textbf{PointNet fields and error changes on E/00395.} Ten epochs, $\lambda=0.5$. Columns show the \acs{cfd} reference, ordinary continuation, wheel guidance, and, in row (c) only, the guided-minus-ordinary change in absolute pressure error. Rows show (a) whole-car pressure, (b) front-wheel pressure, and (c) front-wheel absolute error; n/a marks the reference column of row (c). Shared pressure limits are $[-0.8076, 0.4257]$ with zero at the center of the color bar; absolute-error limits are $[0, 0.2190]$ and change limits $\pm0.03$, in $C_p$. The wheel-region pressure \acs{rmse}, computed on all wheel cells, falls by 1.78\% relative to ordinary continuation. Each rendered triangle retains its source-cell value; color saturation leaves reported statistics unchanged.}
    \label{fig:app_fields_pointnet}
\end{figure*}

\subsection{Pressure Fields and Wheel Sections on the Original Cells}\label{app:fields}

Every plotted field uses the original cells and the unchanged \ac{cfd} reference, and the triangulation for rendering copies the cell values without smoothing or decimation. The pressure fields of \cref{fig:fields} come from two separate matched studies, each measured against its own ordinary continuation from the same starting weights. \Cref{fig:fields}(a,b) shows ten epochs of rear-base guidance, which lower the rear-base pressure \ac{rmse} by 7.48\% [7.20, 7.76]. \Cref{fig:fields}(c) shows twenty further epochs of wheel guidance from the guided forty-epoch model, which lower the wheel-pressure \ac{rmse} by 2.85\% [2.80, 2.89] and the wheel-force \ac{mae} by 5.51\% [4.60, 6.41].

\paragraph{Individual wheels.}
Wheel guidance lowers the pressure error of each of the four wheels, and its force gain persists when error cancellation between wheels is removed. Wheel-force error takes the absolute value of the combined streamwise force error on all four wheels (\cref{sec:forces}). To measure the summed absolute wheel-force error, we split the wheel region into four disjoint wheels using the front and rear \ac{cad} labels and the midplane normal to the lateral axis. We take each wheel's absolute force error before adding the four values. The first check uses the nine final models of the pressure-selected study (\cref{app:reweighting}) on all 1400 test vehicles: ordinary continuation, wheel guidance with $\lambda=4$, and the global control with $\lambda=16$, for each of two Transolver continuations and one PointNet continuation. Under wheel guidance, the mean pressure \ac{rmse} of every wheel is lower than under either control (\cref{tab:app_four_wheels}). The sum of absolute wheel-force errors is lower by 3.02\% to 3.04\% for Transolver and by 1.82\% for PointNet relative to the global control, and by 4.45\% to 4.58\% and 1.23\% relative to ordinary continuation. All thirty differences, over three blocks, two controls, and five outcomes (the four wheel-pressure errors and the summed force error), have simultaneous 95\% paired intervals that favor wheel guidance. The intervals use 10,000 bootstrap draws of vehicles within body style.

The result holds against the five stronger controls of \cref{app:larger_global_controls}: the global control with $\lambda=64$ in each of the three blocks and the pressure-only objective for Transolver A and PointNet. Relative to the global control with $\lambda=64$, the sum of absolute wheel-force errors is lower by 2.63\% to 2.67\% for Transolver and by 2.05\% for PointNet; relative to the pressure-only objective, it is lower by 4.09\% for Transolver and 19.22\% for PointNet. The mean pressure \ac{rmse} of every wheel is also lower, by 2.27\% to 2.72\% across these five controls. All 25 differences have simultaneous 95\% paired intervals that favor wheel guidance, corrected over this separate family of 25 and computed from 10,000 bootstrap draws of vehicles within body style.

The result also holds for the two independently trained Transolver starting models of \cref{app:reweighting}, with the weights that validation selects for them in \cref{app:transfer}: $\lambda=4$ for wheel guidance and $\lambda=16$ for the global control, which is full-surface pressure guidance. For both models, every wheel has a lower mean pressure \ac{rmse} under wheel guidance than under either control. Relative to the global control, the pressure errors of the individual wheels fall by 2.47\% to 3.02\% and the sum of absolute wheel-force errors by 2.54\% to 3.18\%; relative to ordinary continuation, the summed force error falls by 2.90\% to 4.73\%. All 20 differences, over two starting models, two controls, and five outcomes, have simultaneous 95\% paired intervals that favor wheel guidance, with 10,000 bootstrap draws of vehicles within body style.

\begin{table*}[t]
    \centering
    \small
    \caption{\textbf{Individual-wheel reductions under wheel guidance on all 1400 test vehicles.} Entries are percentage reductions of the mean error under wheel guidance with $\lambda=4$ relative to each control. Ordinary is ordinary continuation; Global16 and Global64 are the global control with $\lambda=16$ or 64, which keeps the pressure-and-shear loss; Pressure only is the pressure-only objective, which has no shear term. $\mathrm F$ and $\mathrm R$ denote the front and rear wheels, and the subscript gives their side of the midplane normal to the lateral axis $y$. The four wheel columns compare the pressure \acs{rmse}, and the last column compares the sum of the absolute streamwise force errors of the four wheels. TR-A and TR-B share a Transolver starting model. PN denotes the adapted PointNet. Refits A and B use independently trained Transolver starting models.}
    \label{tab:app_four_wheels}
    \setlength{\tabcolsep}{1.5pt}
    \begin{tabular*}{\textwidth}{@{\extracolsep{\fill}}llrrrrr@{}}
        \toprule
        Model & Control & $\mathrm F_{-y}$ & $\mathrm F_{+y}$ & $\mathrm R_{-y}$ & $\mathrm R_{+y}$ & $\sum_j|\Delta F_{x,j}|$ \\
        \midrule
        TR-A & Ordinary & 5.20 & 5.12 & 4.76 & 4.77 & 4.45 \\
        TR-A & Global16 & 2.98 & 2.92 & 2.77 & 2.92 & 3.04 \\
        TR-A & Global64 & 2.70 & 2.65 & 2.55 & 2.69 & 2.67 \\
        TR-A & Pressure only & 2.52 & 2.46 & 2.37 & 2.45 & 4.09 \\
        \midrule
        TR-B & Ordinary & 5.22 & 5.11 & 4.78 & 4.80 & 4.58 \\
        TR-B & Global16 & 3.00 & 2.91 & 2.79 & 2.94 & 3.02 \\
        TR-B & Global64 & 2.72 & 2.63 & 2.56 & 2.70 & 2.63 \\
        \midrule
        PN & Ordinary & 3.72 & 3.77 & 3.56 & 3.85 & 1.23 \\
        PN & Global16 & 2.62 & 2.71 & 2.44 & 2.67 & 1.82 \\
        PN & Global64 & 2.49 & 2.57 & 2.32 & 2.53 & 2.05 \\
        PN & Pressure only & 2.40 & 2.45 & 2.27 & 2.45 & 19.22 \\
        \midrule
        \multicolumn{7}{@{}l}{\textit{Independent initializations}} \\
        Refit A & Ordinary & 5.08 & 4.99 & 4.37 & 4.47 & 2.90 \\
        Refit A & Global16 & 3.02 & 2.98 & 2.55 & 2.61 & 2.54 \\
        Refit B & Ordinary & 5.00 & 4.73 & 4.45 & 4.65 & 4.73 \\
        Refit B & Global16 & 2.94 & 2.77 & 2.47 & 2.58 & 3.18 \\
        \bottomrule
    \end{tabular*}
\end{table*}

\paragraph{Wheel sections.}
\Cref{fig:app_fields_sections_transolver,fig:app_fields_sections_pointnet} plot the residual of ordinary continuation and the error changes of wheel guidance in the ten-epoch study with $\lambda=0.5$ (\cref{app:ten_epoch}) on a section through the near-side front wheel. They show all six display vehicles, E/00395, E/07595, F/02223, F/05283, N/02305, and N/07553, where the prefix gives the body style, estateback (E), fastback (F), or notchback (N). The display vehicles are fixed in advance: within each body style, they are the two vehicles whose identifiers come first in the order of SHA256(\texttt{pilot-visual-v1:case\_id}). The four wheels are separated by front/rear part labels and the midpoint of the vehicle's lateral cell-centroid bounds. Each section cuts the near-side front wheel at the midpoint of the axial bounds of its cell centroids, and the outer tire consists of the cut segments whose radius is at least 80\% of the maximum radius of the section. The original cell values are averaged in 36 fixed angular bins with the segment lengths as weights, and bins without a segment stay empty. The angle is measured from the positive streamwise axis toward the positive vertical axis. The upper curves average the signed residual in each bin, and the lower curves average the cellwise absolute error in the same way and show wheel guidance minus each control.

\begin{table}[t]
    \centering
    \small
    \caption{\textbf{Wheel-region pressure \acs{rmse} on the six display vehicles.} Values cover all original wheel cells, in $10^{-2}C_p$, after ten epochs of ordinary continuation, rear-base guidance, and wheel guidance ($\lambda=0.5$). The last two columns give the change under wheel guidance relative to each control, in percent.}
    \label{tab:app_fields_wheel_rmse}
    \setlength{\tabcolsep}{2.4pt}
    \begin{tabular*}{\columnwidth}{@{\extracolsep{\fill}}lrrrrr@{}}
    \toprule
    & \multicolumn{3}{c}{Wheel-pressure \acs{rmse}} & \multicolumn{2}{c}{Change (\%) against} \\
    \cmidrule(lr){2-4}\cmidrule(l){5-6}
    Vehicle & Ordinary & Rear base & Wheel & Ordinary & Rear base \\
    \midrule
    \multicolumn{6}{@{}l}{\textit{Transolver}} \\
    E/00395 & 7.670 & 7.690 & 7.459 & $-2.76$ & $-3.01$ \\
    E/07595 & 7.616 & 7.646 & 7.394 & $-2.92$ & $-3.30$ \\
    F/02223 & 10.226 & 10.257 & 9.940 & $-2.80$ & $-3.09$ \\
    F/05283 & 9.797 & 9.843 & 9.565 & $-2.38$ & $-2.82$ \\
    N/02305 & 8.697 & 8.715 & 8.522 & $-2.02$ & $-2.22$ \\
    N/07553 & 7.583 & 7.593 & 7.329 & $-3.35$ & $-3.49$ \\
    \midrule
    \multicolumn{6}{@{}l}{\textit{PointNet}} \\
    E/00395 & 9.234 & 9.229 & 9.069 & $-1.78$ & $-1.73$ \\
    E/07595 & 9.158 & 9.168 & 8.928 & $-2.52$ & $-2.63$ \\
    F/02223 & 10.696 & 10.702 & 10.459 & $-2.22$ & $-2.27$ \\
    F/05283 & 10.707 & 10.717 & 10.538 & $-1.58$ & $-1.67$ \\
    N/02305 & 9.720 & 9.700 & 9.538 & $-1.87$ & $-1.68$ \\
    N/07553 & 9.241 & 9.257 & 9.066 & $-1.89$ & $-2.06$ \\
    \bottomrule
    \end{tabular*}
\end{table}

The residual curves locate the pressure errors along the tire, and the error-change curves show where wheel guidance changes them relative to each control. The curves cover only the cut tire segments, so \cref{tab:app_fields_wheel_rmse} adds the pressure \ac{rmse} over the complete wheel region of each display vehicle. Wheel guidance lowers this error on all six vehicles, for both predictors and relative to both controls. Statistics on the complete test set are in \cref{app:coverage}.

\paragraph{Field views and color scales.}
\Cref{fig:app_fields_pointnet} shows the pressure field of PointNet on the display vehicle E/00395 after ordinary continuation and after wheel guidance. Its pressure, absolute-error, and error-change views use shared limits. The pressure limits, $[-0.8076, 0.4257]$, are the second and 98th area-weighted percentiles of the \ac{cfd} pressure pooled over the six display vehicles. The absolute-error limits, $[0, 0.2190]$, end at the pooled 99th percentile of the absolute error of the original Transolver, and PointNet keeps the same range. The error-change limits are $[-0.03, 0.03]$. Shared cameras and wheel windows leave the prediction as the only difference between the views of a comparison. The pointed ends of the color bars mark values that the display clips to these limits, whereas all reported statistics use the unclipped values. The regional errors and forces on the complete test set that accompany these single-vehicle views are in \cref{app:ten_epoch,app:coverage}. The forty-epoch fields of \cref{app:extended} and the fields of \cref{fig:fields} come from their own matched runs, and their color scales are given with those figures.

\subsection{Per-Vehicle Gains and Body-Style Coverage}\label{app:coverage}

This subsection counts how many vehicles share the mean gains of wheel guidance in the ten-epoch study with $\lambda=0.5$ (\cref{app:ten_epoch}). For each predictor and continuation seed, we compare the final models of wheel guidance and ordinary continuation from the same starting model on all 1400 test vehicles. \Cref{tab:app_coverage_changes} reports the change of the mean error and the percentage of vehicles with a lower error, and \cref{tab:app_ten_epoch_changes} gives the paired intervals. The two Transolver continuation seeds share one starting checkpoint, so they replicate the continuation but not the training of the starting model.

\begin{table}[t]
    \centering
    \small
    \caption{\textbf{Changes in wheel errors and share of improved vehicles under wheel guidance.} Each pair compares ten epochs of wheel guidance ($\lambda=0.5$) with ordinary continuation of the same predictor and continuation seed on the 1400 \dstar test vehicles. TR and PN denote the adapted Transolver and PointNet. A and B distinguish the two Transolver runs. Change is the relative change of the mean error in percent, and Lower is the percentage of vehicles with a lower error. Paired \acsp{ci} are reported in \cref{tab:app_ten_epoch_changes}.}
    \label{tab:app_coverage_changes}
    \setlength{\tabcolsep}{2.4pt}
    \begin{tabular*}{\columnwidth}{@{\extracolsep{\fill}}lrrr@{}}
        \toprule
        Pair & Metric & Change (\%) & Lower (\%) \\
        \midrule
        TR-A & \makecell[r]{Wheel-pressure\\\acs{rmse}} & $-2.79$ & 100.0 \\
        TR-A & \makecell[r]{Wheel-force\\\acs{mae}} & $-3.70$ & 60.1 \\
        TR-B & \makecell[r]{Wheel-pressure\\\acs{rmse}} & $-2.80$ & 100.0 \\
        TR-B & \makecell[r]{Wheel-force\\\acs{mae}} & $-3.95$ & 61.6 \\
        PN & \makecell[r]{Wheel-pressure\\\acs{rmse}} & $-2.01$ & 99.9 \\
        PN & \makecell[r]{Wheel-force\\\acs{mae}} & $-1.34$ & 58.4 \\
        \bottomrule
    \end{tabular*}
\end{table}

Wheel guidance lowers the wheel-pressure error on almost every vehicle and the wheel-force error on a smaller majority. The wheel-pressure \ac{rmse} is lower on all 1400 vehicles for both Transolver runs and on 1398 for PointNet. The wheel-force error is lower on 60.1\% of the vehicles for Transolver A, on 61.6\% for Transolver B, and on 58.4\% for PointNet. The mean wheel-pressure \ac{rmse} also falls within each of the estateback, fastback, and notchback body styles. \Cref{app:ten_epoch} reports the paired comparisons with rear-base guidance.

\subsection{Global Pressure Reweighting Controls}\label{app:reweighting}

The pressure-selected study of \cref{sec:improve} chooses weights by validation wheel-pressure \ac{rmse}. It tests the effect of putting extra pressure weight on the wheels instead of across the whole surface. Every run keeps the global loss of pressure and wall shear, $\mathcal L_{\mathrm{global}}$ in \cref{eq:loss}, with the shear weight $\beta=1$, and the runs differ only in the term added to it. Wheel guidance adds $\lambda\ell_R$ with the wheels as the region $R$. Global pressure reweighting adds $\lambda\mathcal L_{C_p}$. Full-surface pressure guidance adds $\lambda\ell_{\mathcal V}$, the term $\ell_R$ with the whole surface $\mathcal V$ in place of the wheels, so it keeps the average over vehicles and the reference scale of the regional term. This second global objective removes a difference in reduction: the global loss of Transolver pools the cells of a batch, whereas the regional term is computed for each vehicle and then averaged. For PointNet, whose global loss is already averaged over vehicles (\cref{app:guidance_training}), $\lambda\mathcal L_{C_p}$ and $\lambda\ell_{\mathcal V}$ agree up to the constant $\epsilon$, so the PointNet grid runs only global pressure reweighting. We call the two global objectives the global family; the objective and weight that validation selects from it is the global control.

\paragraph{Matched runs.}
The two adapted Transolver runs and the PointNet run retain their original checkpoints, normalizers, and 2000/201/1400 split. Each arm runs ten epochs (10,000 updates) in float32 on the same full-resolution vehicles in the same order, with an effective batch of two. AdamW restarts with weight decay $10^{-4}$, gradient clipping at 0.1, and cosine decay to zero from $10^{-4}$ for Transolver and $5\times10^{-5}$ for PointNet. All arms are evaluated at epoch ten.

Wheel guidance has the lowest validation wheel loss from epoch two for Transolver and epoch one for PointNet (\cref{tab:app_guidance_curve_values}). This validation loss divides each vehicle's wheel-pressure \ac{rmse} by its whole-surface reference-pressure \ac{rms}. The selection rule below ranks candidates by the unnormalized validation wheel-pressure \ac{rmse}.

\begin{table}[t]
    \centering
    \small
    \caption{\textbf{Validation wheel-pressure loss over ten additional epochs.} Entries are means of the wheel loss $\ell_R$ of \cref{eq:loss} over all 201 validation vehicles. Ordinary means ordinary continuation. Global control uses $\lambda=16$, and wheel guidance uses $\lambda=4$. Epoch zero is the common starting model.}
    \label{tab:app_guidance_curve_values}
    \setlength{\tabcolsep}{2pt}
    \begin{tabular*}{\columnwidth}{@{\extracolsep{\fill}}lrrrrrr@{}}
        \toprule
        & \multicolumn{3}{c}{Transolver A} & \multicolumn{3}{c}{PointNet} \\
        \cmidrule(lr){2-4}\cmidrule(l){5-7}
        Epoch & Ordinary & \makecell{Global\\control} & \makecell{Wheel\\guidance} & Ordinary & \makecell{Global\\control} & \makecell{Wheel\\guidance} \\
        \midrule
        0 & 0.3045 & 0.3045 & 0.3045 & 0.3429 & 0.3429 & 0.3429 \\
        1 & 0.3065 & 0.3034 & 0.3041 & 0.3477 & 0.3474 & 0.3456 \\
        2 & 0.3099 & 0.3048 & 0.3045 & 0.3463 & 0.3445 & 0.3444 \\
        3 & 0.3081 & 0.3026 & 0.2980 & 0.3466 & 0.3439 & 0.3402 \\
        4 & 0.3060 & 0.3008 & 0.2961 & 0.3459 & 0.3444 & 0.3392 \\
        5 & 0.3046 & 0.2997 & 0.2948 & 0.3477 & 0.3442 & 0.3359 \\
        6 & 0.3066 & 0.3013 & 0.2960 & 0.3462 & 0.3436 & 0.3399 \\
        7 & 0.3036 & 0.2972 & 0.2893 & 0.3426 & 0.3394 & 0.3305 \\
        8 & 0.3032 & 0.2967 & 0.2889 & 0.3426 & 0.3388 & 0.3301 \\
        9 & 0.3027 & 0.2963 & 0.2880 & 0.3423 & 0.3384 & 0.3296 \\
        10 & 0.3025 & 0.2959 & 0.2875 & 0.3417 & 0.3378 & 0.3293 \\
        \bottomrule
    \end{tabular*}
\end{table}

\paragraph{Weight grid.}
Wheel weights are $\{0,0.25,0.5,1,2,4\}$. The global family also includes 8 and 16. Weight zero is ordinary continuation. The two additional global weights expand the grid from 45 to 55 models at the same training budget (\cref{tab:app_reweighting_grid}).

\paragraph{Weight selection.}
The Wheel only rule in \cref{tab:app_global64} minimizes validation wheel-pressure \ac{rmse} separately in each family, with ties favoring the smaller weight. Each Transolver block has fifteen global candidates and each PointNet block eight, with six regional candidates in both cases. Each selects wheel weight 4 and global weight 16, with full-surface guidance for Transolver and global pressure reweighting for PointNet. Selection precedes test scoring on the previously studied cohort. Force enters neither training nor selection.

\begin{table*}[t]
    \centering
    \small
    \caption{\textbf{Wheel errors for the complete weight grid of the reweighting study.} Each panel is one block of matched ten-epoch runs on \dstar, labeled by predictor and run, where TR and PN denote the adapted Transolver and PointNet. O is ordinary continuation, P global pressure reweighting, S full-surface pressure guidance, and R wheel guidance; PointNet has no S runs because its two global objectives are equivalent. Original is the starting model, which has no weight (--) and is shared by the two TR blocks. Val.\ \acs{rmse} and Test \acs{rmse} are the wheel-pressure \acs{rmse} in $10^{-2}C_p$ on the 201 validation and 1400 test vehicles, and Force \acs{mae} is the wheel-force \acs{mae} in N on the test vehicles. The 55 rows include the original predictors and every run that is not selected.}
    \label{tab:app_reweighting_grid}
    \setlength{\tabcolsep}{1.5pt}
    \begin{minipage}[t]{0.31\textwidth}
        \centering
        \textbf{TR-A}\par\smallskip
        \begin{tabular*}{\linewidth}{@{\extracolsep{\fill}}lrrrr@{}}
            \toprule
            Run & $\lambda$ & \makecell{Val.\\\acs{rmse}} & \makecell{Test\\\acs{rmse}} & \makecell{Force\\\acs{mae}} \\
            \midrule
            O & 0 & 8.8591 & 8.7732 & 6.9316 \\
            P & 0.25 & 8.8304 & 8.7453 & 6.9095 \\
            P & 0.5 & 8.8093 & 8.7247 & 6.8925 \\
            P & 1 & 8.7799 & 8.6963 & 6.8686 \\
            P & 2 & 8.7459 & 8.6635 & 6.8388 \\
            P & 4 & 8.7135 & 8.6325 & 6.8058 \\
            P & 8 & 8.6871 & 8.6072 & 6.7732 \\
            P & 16 & 8.6675 & 8.5884 & 6.7482 \\
            S & 0.25 & 8.8304 & 8.7450 & 6.9096 \\
            S & 0.5 & 8.8093 & 8.7242 & 6.8927 \\
            S & 1 & 8.7798 & 8.6955 & 6.8690 \\
            S & 2 & 8.7458 & 8.6625 & 6.8397 \\
            S & 4 & 8.7134 & 8.6312 & 6.8070 \\
            S & 8 & 8.6868 & 8.6057 & 6.7748 \\
            S & 16 & 8.6672 & 8.5868 & 6.7497 \\
            R & 0.25 & 8.6903 & 8.6050 & 6.7622 \\
            R & 0.5 & 8.6128 & 8.5286 & 6.6752 \\
            R & 1 & 8.5359 & 8.4530 & 6.5788 \\
            R & 2 & 8.4712 & 8.3897 & 6.4872 \\
            R & 4 & 8.4217 & 8.3413 & 6.4143 \\
            Original & -- & 8.9197 & 8.8294 & 7.0190 \\
            \bottomrule
        \end{tabular*}
    \end{minipage}\hfill
    \begin{minipage}[t]{0.31\textwidth}
        \centering
        \textbf{TR-B}\par\smallskip
        \begin{tabular*}{\linewidth}{@{\extracolsep{\fill}}lrrrr@{}}
            \toprule
            Run & $\lambda$ & \makecell{Val.\\\acs{rmse}} & \makecell{Test\\\acs{rmse}} & \makecell{Force\\\acs{mae}} \\
            \midrule
            O & 0 & 8.8611 & 8.7720 & 6.9588 \\
            P & 0.25 & 8.8327 & 8.7441 & 6.9337 \\
            P & 0.5 & 8.8116 & 8.7235 & 6.9147 \\
            P & 1 & 8.7822 & 8.6948 & 6.8866 \\
            P & 2 & 8.7483 & 8.6619 & 6.8509 \\
            P & 4 & 8.7160 & 8.6308 & 6.8129 \\
            P & 8 & 8.6896 & 8.6054 & 6.7778 \\
            P & 16 & 8.6700 & 8.5865 & 6.7509 \\
            S & 0.25 & 8.8327 & 8.7439 & 6.9335 \\
            S & 0.5 & 8.8116 & 8.7231 & 6.9144 \\
            S & 1 & 8.7822 & 8.6943 & 6.8861 \\
            S & 2 & 8.7483 & 8.6611 & 6.8504 \\
            S & 4 & 8.7160 & 8.6298 & 6.8123 \\
            S & 8 & 8.6896 & 8.6042 & 6.7768 \\
            S & 16 & 8.6699 & 8.5852 & 6.7498 \\
            R & 0.25 & 8.6935 & 8.6037 & 6.7785 \\
            R & 0.5 & 8.6161 & 8.5267 & 6.6838 \\
            R & 1 & 8.5398 & 8.4513 & 6.5819 \\
            R & 2 & 8.4754 & 8.3879 & 6.4888 \\
            R & 4 & 8.4260 & 8.3393 & 6.4178 \\
            \bottomrule
        \end{tabular*}
    \end{minipage}\hfill
    \begin{minipage}[t]{0.31\textwidth}
        \centering
        \textbf{PN}\par\smallskip
        \begin{tabular*}{\linewidth}{@{\extracolsep{\fill}}lrrrr@{}}
            \toprule
            Run & $\lambda$ & \makecell{Val.\\\acs{rmse}} & \makecell{Test\\\acs{rmse}} & \makecell{Force\\\acs{mae}} \\
            \midrule
            O & 0 & 10.0107 & 9.9295 & 8.0716 \\
            P & 0.25 & 9.9938 & 9.9130 & 8.0660 \\
            P & 0.5 & 9.9813 & 9.9007 & 8.0721 \\
            P & 1 & 9.9640 & 9.8837 & 8.0809 \\
            P & 2 & 9.9431 & 9.8638 & 8.0934 \\
            P & 4 & 9.9238 & 9.8452 & 8.1127 \\
            P & 8 & 9.9083 & 9.8299 & 8.1343 \\
            P & 16 & 9.8977 & 9.8185 & 8.1484 \\
            R & 0.25 & 9.8735 & 9.7937 & 7.9976 \\
            R & 0.5 & 9.8107 & 9.7304 & 7.9636 \\
            R & 1 & 9.7455 & 9.6661 & 7.9243 \\
            R & 2 & 9.6901 & 9.6096 & 7.8831 \\
            R & 4 & 9.6469 & 9.5651 & 7.8488 \\
            Original & -- & 10.0470 & 9.9668 & 8.0782 \\
            \bottomrule
        \end{tabular*}
    \end{minipage}
\end{table*}

Extending the global grid from 4 to 16 strengthens the global control. Its validation wheel-pressure \ac{rmse} falls by 0.53\%, 0.53\%, and 0.26\% for Transolver A, Transolver B, and PointNet, and the last step, from 8 to 16, contributes 0.23\%, 0.23\%, and 0.11\%. All comparisons below use the global control that validation selects on this wider grid.

\paragraph{Selected comparisons.}
In all three blocks, wheel guidance with $\lambda=4$ has lower mean wheel errors on the test set than the global control with $\lambda=16$. Relative to the global control, it lowers the wheel-pressure \ac{rmse} by 2.58\% to 2.86\% and the wheel-force \ac{mae} by 3.68\% to 4.97\%. \Cref{tab:app_reweighting_unconstrained} reports the six differences in original units, and \cref{fig:curves}(c) shows the differences for Transolver A and PointNet as percentage reductions relative to the control means. Wheel guidance also lowers the wheel-pressure error on 99.5\% to 100\% of the test vehicles and the wheel-force error on 60\% to 61\%. The improvement thus extends from the pressure metric used for selection to the wheel force. Replacing only the global control's pressure with wheel-guided pressure lowers wheel-force \ac{mae} by 0.297--0.336\,N, nearly matching the full gain in each run.

\begin{table}[t]
    \centering
    \small
    \caption{\textbf{Wheel-error differences between wheel guidance and the validation-selected global control.} Entries are the mean error on the 1400 \dstar test vehicles under wheel guidance with $\lambda=4$ minus that under the global control with $\lambda=16$, both selected by validation wheel-pressure \acs{rmse} alone, with paired intervals in brackets. Units are $10^{-3}C_p$ for the wheel-pressure \acs{rmse} and N for the wheel-force \acs{mae}. These six intervals and the six of \cref{tab:app_reweighting_capped} have simultaneous 95\% coverage. TR and PN denote the adapted Transolver and PointNet. A and B distinguish the two Transolver runs.}
    \label{tab:app_reweighting_unconstrained}
    \setlength{\tabcolsep}{2.4pt}
    \begin{tabular*}{\columnwidth}{@{\extracolsep{\fill}}lrr@{}}
        \toprule
        Predictor & \makecell{Wheel-pressure\\\acs{rmse}} & \makecell{Wheel-force\\\acs{mae}} \\
        \midrule
        TR-A & \makecell[r]{$-2.455$\\{[$-2.519$, $-2.391$]}} & \makecell[r]{$-0.335$\\{[$-0.429$, $-0.244$]}} \\
        TR-B & \makecell[r]{$-2.458$\\{[$-2.524$, $-2.395$]}} & \makecell[r]{$-0.332$\\{[$-0.424$, $-0.243$]}} \\
        PN & \makecell[r]{$-2.534$\\{[$-2.602$, $-2.465$]}} & \makecell[r]{$-0.300$\\{[$-0.390$, $-0.215$]}} \\
        \bottomrule
    \end{tabular*}
\end{table}

\paragraph{Common cap on the global pressure error.}
Wheel guidance keeps lower wheel errors when both families must stay within the same bound on the global pressure error. The second selection rule, labeled Pressure cap in \cref{tab:app_global64}, admits a candidate only if its mean validation global pressure error $E_{C_p}$ is no higher than that of the matched ordinary continuation, and it again selects among the admitted candidates by the validation wheel-pressure \ac{rmse} alone. We call this constraint the common cap; it bounds the global error of both families from above but does not require the selected models to reach identical global errors. The rule selects $\lambda=1$ for wheel guidance on Transolver and $\lambda=0.5$ on PointNet, and it keeps $\lambda=16$ for the global control in every block. Relative to this global control, wheel guidance lowers the wheel-pressure \ac{rmse} by 0.90\% to 1.56\% and the wheel-force \ac{mae} by 2.27\% to 2.53\% (\cref{tab:app_reweighting_capped}).

\begin{table}[t]
    \centering
    \small
    \caption{\textbf{Wheel-error differences under the common cap on the global pressure error.} Entries are the mean error under wheel guidance selected under the cap ($\lambda=1$ for TR and 0.5 for PN) minus that under the global control with $\lambda=16$, which the cap also selects. Units, labels, and simultaneous coverage are those of \cref{tab:app_reweighting_unconstrained}.}
    \label{tab:app_reweighting_capped}
    \setlength{\tabcolsep}{2.4pt}
    \begin{tabular*}{\columnwidth}{@{\extracolsep{\fill}}lrr@{}}
        \toprule
        Predictor & \makecell{Wheel-pressure\\\acs{rmse}} & \makecell{Wheel-force\\\acs{mae}} \\
        \midrule
        TR-A & \makecell[r]{$-1.337$\\{[$-1.375$, $-1.300$]}} & \makecell[r]{$-0.171$\\{[$-0.229$, $-0.113$]}} \\
        TR-B & \makecell[r]{$-1.339$\\{[$-1.378$, $-1.300$]}} & \makecell[r]{$-0.168$\\{[$-0.224$, $-0.112$]}} \\
        PN & \makecell[r]{$-0.881$\\{[$-0.919$, $-0.842$]}} & \makecell[r]{$-0.185$\\{[$-0.247$, $-0.125$]}} \\
        \bottomrule
    \end{tabular*}
\end{table}

\paragraph{Simultaneous intervals.}
The primary comparisons of the study are the twelve differences of \cref{tab:app_reweighting_unconstrained,tab:app_reweighting_capped}, six under each selection rule, and all twelve intervals lie below zero, in favor of wheel guidance. The intervals are Bonferroni-corrected to simultaneous 95\% coverage over these twelve comparisons, which combine three blocks, two wheel metrics, and two selection rules. They use 10,000 paired bootstrap draws of vehicles, stratified by the estateback, fastback, and notchback body styles, and they condition on the trained weights of the compared runs.

\paragraph{Comparisons at equal weight.}
Wheel guidance also has lower wheel errors than every global objective at the same weight. These are 25 comparisons: five shared weights from 0.25 to 4, each against both global objectives in the two Transolver blocks and against global pressure reweighting for PointNet. Across them, the wheel-pressure \ac{rmse} is lower by 1.20\% to 3.38\% and the wheel-force \ac{mae} by 0.85\% to 5.80\%, and the 95\% intervals of all these changes lie below zero. These intervals are descriptive: they are not adjusted for multiplicity, and the comparisons share runs and vehicles.

\paragraph{Independent starting models.}
A further study repeats the comparison from independently trained starting models. Two additional Transolver models are trained from independent random initializations and training orders, using the original global loss and the same split into 2000 training, 201 validation, and 1400 test vehicles. Their training uses a learning rate of $10^{-3}$, at most forty epochs, and early stopping with a patience of ten epochs, and the global validation loss selects the starting checkpoint. The original Transolver supplies the third starting model. Each starting model is continued in three matched ten-epoch runs: ordinary continuation, full-surface pressure guidance, and wheel guidance. All runs use an initial learning rate of $10^{-4}$, and the optimizer, cosine schedule, and batch settings of the matched runs of the weight grid. The weight of the added pressure term is fixed in advance at $\lambda=1$ for both guided objectives and all three starting models. Force enters neither the added pressure term nor the choice of the starting checkpoint. These fixed-weight continuations are evaluated at epoch ten.

\begin{table}[t]
    \centering
    \small
    \caption{\textbf{Wheel-error changes under wheel guidance for independently trained Transolver starting models.} Entries are percentage changes of the mean error on the 1400 \dstar test vehicles relative to ordinary continuation (Ordinary) or full-surface pressure guidance (Full surface), with $\lambda=1$ for both guided objectives. Brackets give paired intervals with simultaneous 95\% coverage over the twelve wheel comparisons. Original, A, and B identify the three independently trained starting models.}
    \label{tab:app_reweighting_independent}
    \setlength{\tabcolsep}{2.4pt}
    \begin{tabular*}{\columnwidth}{@{\extracolsep{\fill}}lrrr@{}}
        \toprule
        Start & Control & \makecell{Pressure \acs{rmse}\\(\%)} & \makecell{Force \acs{mae}\\(\%)} \\
        \midrule
        Original & Ordinary & \makecell[r]{$-3.65$\\{[$-3.73$, $-3.57$]}} & \makecell[r]{$-5.09$\\{[$-6.46$, $-3.74$]}} \\
        Original & Full surface & \makecell[r]{$-2.79$\\{[$-2.85$, $-2.72$]}} & \makecell[r]{$-4.22$\\{[$-5.32$, $-3.16$]}} \\
        A & Ordinary & \makecell[r]{$-3.46$\\{[$-3.54$, $-3.37$]}} & \makecell[r]{$-1.85$\\{[$-2.96$, $-0.73$]}} \\
        A & Full surface & \makecell[r]{$-2.64$\\{[$-2.71$, $-2.58$]}} & \makecell[r]{$-1.77$\\{[$-2.79$, $-0.76$]}} \\
        B & Ordinary & \makecell[r]{$-3.45$\\{[$-3.54$, $-3.36$]}} & \makecell[r]{$-4.02$\\{[$-5.28$, $-2.78$]}} \\
        B & Full surface & \makecell[r]{$-2.63$\\{[$-2.70$, $-2.56$]}} & \makecell[r]{$-3.48$\\{[$-4.57$, $-2.31$]}} \\
        \bottomrule
    \end{tabular*}
\end{table}

Wheel guidance lowers both wheel errors for all three starting models (\cref{tab:app_reweighting_independent}). Relative to ordinary continuation, the wheel-pressure \ac{rmse} falls by 3.45\% to 3.65\% and the wheel-force \ac{mae} by 1.85\% to 5.09\%; relative to full-surface pressure guidance, they fall by 2.63\% to 2.79\% and 1.77\% to 4.22\%. All twelve simultaneous intervals favor wheel guidance. They use 10,000 paired bootstrap draws of vehicles, stratified by body style within each starting model, and a Bonferroni correction over the two wheel metrics, the two controls, and the three starting models. With these fixed settings, wheel guidance thus improves both the pressure field and the force of the diagnosed region across independently trained starting models. \Cref{app:transfer} tests transfer to held-out styles.

\begin{table*}[t]
    \centering
\small
    \caption{\textbf{Wheel-error changes by architecture.} Entries are percentage changes in wheel-pressure \acs{rmse} and wheel-force \acs{mae} relative to the indicated control. Bold entries have a simultaneous 95\% interval excluding zero. GeoTransolver averages both runs per vehicle before changes and intervals are computed.}
    \label{tab:app_architecture_wheels}
\setlength{\tabcolsep}{1pt}
\begin{tabular*}{\textwidth}{@{\extracolsep{\fill}}lcrrrr@{}}
\toprule
& Weights & \multicolumn{2}{c}{Ordinary} & \multicolumn{2}{c@{}}{Global control}\\
Predictor & Wheel/global & Press. & Force & Press. & Force\\
\midrule
Transolver & 8/32 & $\mathbf{-5.78}$ & $\mathbf{-6.81}$ & $\mathbf{-5.05}$ & $\mathbf{-5.48}$ \\
GeoTransolver & 4/64 & $\mathbf{-5.79}$ & $\mathbf{-7.70}$ & $\mathbf{-5.15}$ & $\mathbf{-4.81}$ \\
X-MeshGraphNet & 4/0 & $\mathbf{-4.96}$ & $\mathbf{-5.69}$ & $\mathbf{-4.96}$ & $\mathbf{-5.69}$ \\
FIGConvNet & 4/64 & $\mathbf{-9.86}$ & $\mathbf{-7.03}$ & $\mathbf{-6.85}$ & $\mathbf{-6.42}$ \\
DoMINO & 4/64 & $\mathbf{-5.29}$ & $\mathbf{-4.94}$ & $\mathbf{-5.14}$ & $\mathbf{-4.46}$ \\
AB-UPT & 1/16 & $\mathbf{-5.04}$ & $\mathbf{-5.79}$ & $\mathbf{-4.71}$ & $\mathbf{-5.23}$ \\
\bottomrule
\end{tabular*}
\end{table*}

\paragraph{Main-table architectures.}
\Cref{tab:app_architecture_wheels} covers the six released architectures at their \dstar configurations in \cref{tab:scorecard}, including the surface model of DoMINO and the tutorial model of AB-UPT. This extends the adapted-predictor experiments in \cref{sec:improve}. The matched protocol uses 6,000 updates and the same 1,400 evaluation vehicles. The wheel candidate has lower pressure error than ordinary continuation in all six comparisons, with intervals below zero. Against the selected global control, both errors fall on all six. Wheel-pressure and wheel-force errors fall by 6.85\% and 6.42\% on FIGConvNet, and by 5.14\% and 4.46\% on DoMINO. Page~\pageref{app:main_table_architectures} gives simultaneous intervals for the differences in $C_p$ and newtons.

\paragraph{Absolute intervals for the main-table architectures in \cref{app:reweighting}.}\phantomsection\label{app:main_table_architectures}
Each interval gives wheel guidance minus its matched control on the same 1,400 test vehicles. A control weight of zero denotes ordinary continuation. Pressure is in $10^{-3}C_p$ and force in N. The intervals use 10,000 vehicle-paired bootstrap draws stratified by body style, with simultaneous 95\% coverage over two outcomes and two controls per study. X-MeshGraphNet selected ordinary continuation (global weight zero), so one line covers both comparisons.
For GeoTransolver, X-MeshGraphNet, FIGConvNet and DoMINO, the wheel weight was fixed at 4. The global control minimized wheel-pressure \ac{rmse} on 201 validation vehicles among weights 0, 16 and 64. Transolver and AB-UPT used their respective validation grids for both weights. Force entered neither training nor weight selection.

\begin{center}
\small
\setlength{\tabcolsep}{1pt}
\begin{tabular*}{\columnwidth}{@{\extracolsep{\fill}}llrr@{}}
\toprule
Model & Control $\lambda$ & Pressure interval & Force interval\\
\midrule
Transolver & 0 & $[-4.209, -4.096]$ & $[-0.435, -0.295]$ \\
 & 32 & $[-3.647, -3.553]$ & $[-0.339, -0.242]$ \\
GeoTransolver & 0 & $[-4.202, -4.122]$ & $[-0.517, -0.306]$ \\
 & 64 & $[-3.712, -3.639]$ & $[-0.279, -0.221]$ \\
X-MeshGraphNet & 0 & $[-7.285, -7.198]$ & $[-0.482, -0.333]$ \\
FIGConvNet & 0 & $[-8.802, -8.376]$ & $[-0.606, -0.265]$ \\
 & 64 & $[-5.838, -5.703]$ & $[-0.484, -0.311]$ \\
DoMINO & 0 & $[-4.740, -4.623]$ & $[-0.436, -0.361]$ \\
 & 64 & $[-4.591, -4.478]$ & $[-0.400, -0.313]$ \\
AB-UPT & 0 & $[-3.689, -3.524]$ & $[-0.430, -0.210]$ \\
 & 16 & $[-3.429, -3.288]$ & $[-0.361, -0.218]$ \\
\bottomrule
\end{tabular*}
\end{center}

\subsection{Wheel Guidance on Held-Out Body Styles}\label{app:transfer}

\begin{figure}[t!]
    \centering
    \small
    \includegraphics[width=\linewidth]{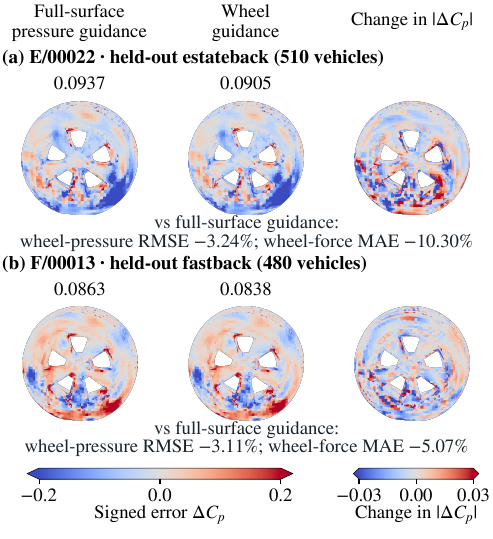}
    \caption{\textbf{Front-wheel pressure errors on held-out body styles.} Adapted Transolver after ten epochs of full-surface pressure guidance or wheel guidance, both with $\lambda=4$. Rows show E/00022 from the 510 held-out estatebacks and F/00013 from the 480 held-out fastbacks, both fixed in advance (\cref{app:figure_inputs}). The first two columns show the signed front-wheel pressure error (blue: prediction below \acs{cfd}), and the third shows the change in absolute error from full-surface pressure guidance to wheel guidance (blue: lower under wheel guidance). Printed \acs{rmse} values refer to the front wheel shown; the percentages below each row are the reductions of the mean wheel-pressure \acs{rmse} and wheel-force \acs{mae} over the full held-out test set. Color scales span $\pm0.2$ for the signed error and $\pm0.03$ for the change, with saturated tails.}
    \label{fig:app_transfer}
\end{figure}

This subsection asks whether the wheel gain also holds on a body style that neither the starting model nor its continuation has seen (\cref{sec:improve,fig:app_transfer}). The study uses the leave-E-out and leave-F-out splits of \dstar (\cref{app:splits}), where E, F, and N denote the estateback, fastback, and notchback body styles. Each split has 2000 training and 200 validation vehicles of the two other styles and tests on the held-out style, 510 estatebacks or 480 fastbacks. The starting model of each split is the adapted Transolver trained on that split for forty epochs, and the global validation loss selects its checkpoint. The held-out style of a split thus enters neither the training of its starting model, nor the continuation, nor the validation. The normalizers fitted on the training set and the original \ac{cfd} cells used for scoring stay fixed.

The guided region (the wheels), the weight $\lambda=4$, and the optimizer settings are taken without change from the reweighting study on the random split, which contains all three body styles (\cref{app:reweighting}). Each starting model is continued for ten epochs in three runs. Ordinary continuation keeps the global loss on pressure and wall shear with $\beta=1$. Full-surface pressure guidance adds $4\ell_{\mathcal V}$, and wheel guidance adds $4\ell_R$ for the wheel region $R$, both with the per-vehicle normalization of \cref{sec:guidance}. Within each split, the runs share the starting weights, the order of the training vehicles, and the number of updates. AdamW is reset with a weight decay of $10^{-4}$, gradient clipping at 0.1, and a cosine decay of the learning rate from $10^{-4}$ to zero. All runs use float32 precision and a batch size of two, which gives 10,000 updates. Every run is evaluated at its final epoch, without a new search over the weight or the checkpoint, and force enters neither the loss nor the selection of the setting. \Cref{tab:app_transfer_models} lists the wheel errors of both starting models and of all their continuations.

\begin{table}[t]
    \centering
    \small
    \caption{\textbf{Wheel errors of the starting models and their ten-epoch runs on held-out body styles.} The test-set label gives the held-out body style, estateback (E) or fastback (F), with the number of test vehicles in parentheses; each validation set has 200 vehicles of the two training styles. Original is the starting model, Ordinary is ordinary continuation, and the two guided runs add full-surface pressure guidance or wheel guidance with $\lambda=4$. Validation and test \acs{rmse} are the wheel-pressure \acs{rmse} in $10^{-2}C_p$, and Force \acs{mae} is the wheel-force \acs{mae} of the test set in N.}
    \label{tab:app_transfer_models}
    \setlength{\tabcolsep}{2.4pt}
    \begin{tabular*}{\columnwidth}{@{\extracolsep{\fill}}lrrrr@{}}
        \toprule
        Test set & Run & \makecell{Validation\\\acs{rmse}} & \makecell{Test\\\acs{rmse}} & \makecell{Force\\\acs{mae} (N)} \\
        \midrule
        E (510) & Original & 8.7508 & 8.9173 & 7.4340 \\
        E (510) & Ordinary & 8.6990 & 8.8773 & 7.2878 \\
        E (510) & Full-surface guided & 8.5606 & 8.7370 & 7.0996 \\
        E (510) & Wheel guided & 8.2809 & 8.4541 & 6.3681 \\
        F (480) & Original & 8.8503 & 8.8328 & 7.2732 \\
        F (480) & Ordinary & 8.7996 & 8.7841 & 7.2395 \\
        F (480) & Full-surface guided & 8.6653 & 8.6529 & 7.1466 \\
        F (480) & Wheel guided & 8.3938 & 8.3837 & 6.7845 \\
        \bottomrule
    \end{tabular*}
\end{table}

\paragraph{The wheel gains transfer to both held-out styles.}
Wheel guidance lowers both wheel errors on the body style that its starting model has not seen. Relative to ordinary continuation, the wheel-pressure \ac{rmse} falls by 4.77\% and the wheel-force \ac{mae} by 12.62\% on the held-out estatebacks, and by 4.56\% and 6.28\% on the held-out fastbacks. Relative to full-surface pressure guidance, the two errors fall by 3.24\% and 10.30\% on the estatebacks and by 3.11\% and 5.07\% on the fastbacks. Against this control, the wheel-pressure \ac{rmse} is lower on all 510 estatebacks and all 480 fastbacks, and the wheel-force error is lower on 323 of the 510 and 285 of the 480 vehicles.

The four primary comparisons set wheel guidance against full-surface pressure guidance for the two wheel errors on each held-out style (\cref{tab:app_transfer_differences}). Their intervals use 10,000 paired bootstrap draws over vehicles, condition on the trained final models, and have simultaneous 95\% coverage at the Bonferroni level $0.05/4$. All four intervals favor wheel guidance; all other metrics of the transfer comparison are descriptive. The wheel gain thus holds on both body styles that the predictor never saw in training or validation.

\begin{table}[t!]
    \centering
    \small
    \caption{\textbf{Wheel-error differences between wheel guidance and full-surface pressure guidance on held-out body styles.} E and F denote the held-out estateback and fastback test sets. Change is the relative change of the mean error, and Difference is the mean under wheel guidance minus that under full-surface pressure guidance, in $10^{-3}C_p$ for the pressure \acs{rmse} and in N for the force \acs{mae}. The intervals have simultaneous 95\% coverage over the four comparisons.}
    \label{tab:app_transfer_differences}
    \setlength{\tabcolsep}{2.4pt}
    \begin{tabular*}{\columnwidth}{@{\extracolsep{\fill}}lrrr@{}}
        \toprule
        Test set & Metric & Change (\%) & \makecell{Difference\\{[95\% \acs{ci}]}} \\
        \midrule
        E & Pressure \acs{rmse} & $-3.24$ & \makecell[r]{$-2.829$\\{[$-2.944$, $-2.721$]}} \\
        E & Force \acs{mae} & $-10.30$ & \makecell[r]{$-0.732$\\{[$-0.981$, $-0.499$]}} \\
        F & Pressure \acs{rmse} & $-3.11$ & \makecell[r]{$-2.692$\\{[$-2.807$, $-2.578$]}} \\
        F & Force \acs{mae} & $-5.07$ & \makecell[r]{$-0.362$\\{[$-0.514$, $-0.221$]}} \\
        \bottomrule
    \end{tabular*}
\end{table}

\paragraph{Stronger global controls across starting models and body styles.}
The full-surface controls above and in the repetition from independently trained starting models (\cref{app:reweighting}) use the same weight as wheel guidance, $\lambda=4$ for the held-out styles and $\lambda=1$ for the independent models. This comparison asks whether the wheel advantage remains when validation instead selects the full-surface weight from a wider grid, as in the reweighting study. It covers four starting models: the two independently trained Transolver models (A and B) and the two models with a held-out body style. For the independently trained models, we add wheel guidance with weight 4 and full-surface pressure guidance with weights 4, 8, and 16. For the models with a held-out style, we add full-surface pressure guidance with weights 8 and 16. With ordinary continuation and the earlier runs, the candidate weights are $\{0,1,4\}$ for wheel guidance and $\{0,1,4,8,16\}$ for full-surface pressure guidance on the independently trained models, and $\{0,4\}$ and $\{0,4,8,16\}$ on the models with a held-out style. All twelve new runs follow the matched ten-epoch setting of the transfer runs with 10,000 updates. Sixteen models are reused, which gives 28 models in total, each evaluated on its complete validation and test sets.

The validation wheel-pressure \ac{rmse} alone, applied separately to the regional and the full-surface weight, selects weight 4 for wheel guidance and weight 16 for full-surface pressure guidance for all four starting models. The held-out-style comparison uses this wheel-pressure selection. For the two independently trained models on the random split, we also report selection under the common cap of \cref{app:reweighting}, which selects regional weight 1 and full-surface weight 16. \Cref{tab:app_transfer_strong_controls} reports the eight wheel-pressure-selected comparisons and these four random-split cap comparisons. The fixed regional weight 4 and full-surface weight 16 give the same pairs as wheel-pressure selection, so those comparisons are shown once. Intervals retain the original Bonferroni factor of 24 planned comparisons and use 10,000 paired bootstrap draws over vehicles, stratified by body style, conditional on the trained final models. Force is used neither in the loss nor in weight selection.

\begin{table}[t!]
    \centering
    \small
    \caption{\textbf{Wheel guidance against the validation-selected full-surface control across starting models and held-out styles.} Entries are changes of the mean test wheel error under wheel guidance, in percent of the control mean, with simultaneous 95\% paired \acsp{ci} in brackets; negative values favor wheel guidance. The control is full-surface pressure guidance with $\lambda=16$ throughout. The first group selects both weights by validation wheel-pressure \acs{rmse}; the second reports the common cap for the independently trained models on the random split. Refits A and B identify the independently trained starting models. E and F denote the held-out estateback and fastback test sets, with vehicle counts in parentheses.}
    \label{tab:app_transfer_strong_controls}
    \setlength{\tabcolsep}{2.4pt}
    \begin{tabular*}{\columnwidth}{@{\extracolsep{\fill}}lrr@{}}
        \toprule
        \makecell[l]{Model or\\test set} & \makecell{Wheel-pressure\\\acs{rmse} (\%)} & \makecell{Wheel-force\\\acs{mae} (\%)} \\
        \midrule
        \multicolumn{3}{@{}l}{\textit{Wheel-pressure selection ($\lambda=4$)}} \\
        Refit A & \makecell[r]{$-2.79$\\{[$-2.87$, $-2.71$]}} & \makecell[r]{$-3.21$\\{[$-4.79$, $-1.55$]}} \\
        Refit B & \makecell[r]{$-2.68$\\{[$-2.76$, $-2.59$]}} & \makecell[r]{$-4.97$\\{[$-6.76$, $-3.15$]}} \\
        E (510) & \makecell[r]{$-2.77$\\{[$-2.91$, $-2.63$]}} & \makecell[r]{$-9.27$\\{[$-13.41$, $-5.23$]}} \\
        F (480) & \makecell[r]{$-2.64$\\{[$-2.78$, $-2.50$]}} & \makecell[r]{$-4.64$\\{[$-6.98$, $-2.45$]}} \\
        \midrule
        \multicolumn{3}{@{}l}{\textit{Independent models, pressure cap ($\lambda=1$)}} \\
        Refit A & \makecell[r]{$-1.50$\\{[$-1.54$, $-1.46$]}} & \makecell[r]{$-1.98$\\{[$-3.14$, $-0.80$]}} \\
        Refit B & \makecell[r]{$-1.44$\\{[$-1.50$, $-1.40$]}} & \makecell[r]{$-2.02$\\{[$-3.22$, $-0.83$]}} \\
        \bottomrule
    \end{tabular*}
\end{table}

Selection by the validation wheel-pressure \ac{rmse} alone keeps both wheel errors below those of the stronger full-surface control for the two independently trained starting models and the two held-out body styles (\cref{tab:app_transfer_strong_controls}). The wheel-pressure \ac{rmse} falls by 2.64\% to 2.79\% and the wheel-force \ac{mae} by 3.21\% to 9.27\%. On the random split, the common cap retains reductions of 1.44\% to 1.50\% and 1.98\% to 2.02\% for the two independently trained models. All twelve intervals in the table favor wheel guidance. The wheel advantage thus does not rest on a full-surface control whose weight is tied to the regional weight.

\paragraph{A common pressure cap on the held-out styles.}
We extend both weight grids for the same estateback and fastback splits to test whether wheel gains survive the validation global-pressure cap. Including ordinary continuation at zero, the regional grid is $\{0,0.0625,0.125,0.25,0.5,1,2,4,8,16\}$ and the full-surface grid is $\{0,0.25,0.5,1,2,4,8,16,32,64\}$. Twenty-eight new continuations follow the same ten-epoch recipe and each perform 10,000 updates; twelve existing weights are reused. All forty models are evaluated on the complete validation and held-style test sets: 200 validation vehicles per split, 510 estatebacks, and 480 fastbacks. The starting weights, training data, optimizer, and learning-rate schedule are unchanged.

For each split, both candidate families must satisfy the same cap: their validation global relative pressure error may not exceed that of ordinary continuation. The thresholds are 0.175802 for the estateback split and 0.178351 for the fastback split. Among eligible candidates, validation wheel-pressure \ac{rmse} selects regional weight 1 and global weight 64 on both splits. Without the cap, it selects regional weight 16 and global weight 64. The cap bounds validation error; it does not match the two models' global errors. Force is absent from the training objective and weight selection.

\begin{table}[t!]
    \centering
    \small
    \caption{\textbf{Wheel gains on held-out styles after extending both weight grids.} E and F denote the 510 estatebacks and 480 fastbacks. Entries are changes relative to Global control, in percent of its mean, with simultaneous 95\% paired \acsp{ci}; negative favors wheel guidance. Weights are regional/global. The cap uses ordinary continuation's validation global pressure error.}
    \label{tab:app_held_style_cap}
    \begin{tabular*}{\columnwidth}{@{\extracolsep{\fill}}lrr@{}}
        \toprule
        Test set & \makecell{Wheel-pressure\\\acs{rmse} (\%)} & \makecell{Wheel-force\\\acs{mae} (\%)} \\
        \midrule
        \multicolumn{3}{@{}l}{\textit{Fixed weights (4/16)}} \\
        E (510) & \makecell[r]{$-2.77$\\{[$-2.90$, $-2.63$]}} & \makecell[r]{$-9.27$\\{[$-13.17$, $-5.70$]}} \\
        F (480) & \makecell[r]{$-2.64$\\{[$-2.78$, $-2.51$]}} & \makecell[r]{$-4.64$\\{[$-6.75$, $-2.54$]}} \\
        \midrule
        \multicolumn{3}{@{}l}{\textit{Wheel-pressure selection (16/64)}} \\
        E (510) & \makecell[r]{$-3.21$\\{[$-3.36$, $-3.05$]}} & \makecell[r]{$-10.18$\\{[$-15.00$, $-5.56$]}} \\
        F (480) & \makecell[r]{$-3.15$\\{[$-3.32$, $-3.00$]}} & \makecell[r]{$-6.60$\\{[$-9.26$, $-4.00$]}} \\
        \midrule
        \multicolumn{3}{@{}l}{\textit{Common pressure cap (1/64)}} \\
        E (510) & \makecell[r]{$-1.24$\\{[$-1.32$, $-1.17$]}} & \makecell[r]{$-5.04$\\{[$-7.45$, $-2.67$]}} \\
        F (480) & \makecell[r]{$-1.13$\\{[$-1.20$, $-1.06$]}} & \makecell[r]{$-1.63$\\{[$-3.19$, $-0.15$]}} \\
        \bottomrule
    \end{tabular*}
\end{table}

\Cref{tab:app_held_style_cap} reports all twelve primary contrasts: three selection rules, two test styles, and two wheel outcomes. Paired bootstrap intervals use 10,000 vehicle resamples and the Bonferroni level $0.05/12$, conditional on the trained models. All twelve intervals favor wheel guidance. Under the common cap, wheel-pressure \ac{rmse} falls by 1.24\% on estatebacks and 1.13\% on fastbacks, and wheel-force \ac{mae} by 5.04\% and 1.63\%. The corresponding sum of absolute force errors over the four individual wheels falls by 1.19\% and 0.99\%, respectively. Thus the wheel gain remains on both held-out styles when weight selection also limits validation global pressure error.

\subsection{Larger Global Weights and a Pressure-Only Objective}\label{app:larger_global_controls}

The reweighting study selects the largest global weight on its grid, $\lambda=16$, in every block (\cref{app:reweighting}). We test wheel guidance against stronger whole-surface pressure objectives. It extends the global family in two steps. First, ten global runs add the weights 32 and 64 to the global objectives of the three blocks. Second, two pressure-only runs, one each for Transolver A and PointNet, train on the full-surface pressure term alone. The number of evaluated models grows from 55 to 67. Every other setting is unchanged: the starting weights; the split into 2000 training, 201 validation, and 1400 test vehicles; the learning-rate schedules; float32 precision; and the budget of ten epochs and 10,000 updates. No regional model is trained again, so the wheel-guided models and their means are those of \cref{app:reweighting}. The two Transolver continuations share one starting model.

\paragraph{Mixed pressure and shear objectives.}
On the enlarged grid, validation selects $\lambda=4$ for wheel guidance and again the largest global weight, $\lambda=64$, for the global control. Relative to this global control, wheel guidance lowers the test wheel-pressure \ac{rmse} by 2.45\% to 2.61\% and the wheel-force \ac{mae} by 4.09\% to 4.57\% (\cref{tab:app_global64}). Under the common cap of \cref{app:reweighting}, validation selects regional weight 1 for Transolver and 0.5 for PointNet, and the reductions are 0.76\% to 1.30\% and 2.04\% to 2.69\%. The twelve paired differences use 10,000 bootstrap draws stratified by body style and have simultaneous 95\% coverage over the same family as in \cref{app:reweighting}: three blocks, two wheel errors, and two selection rules. All twelve intervals favor wheel guidance. \Cref{tab:app_global64} expresses each difference and its interval as a percentage of the fixed control mean, so the intervals are not bootstrap intervals of a ratio. When validation whole-car force \ac{mae} must also stay at or below its ordinary-continuation value, the same three pairs are selected and wheel guidance retains its 0.14--0.22\,N reduction in test wheel-force \ac{mae} relative to the global control.

\begin{table}[t!]
    \centering
    \small
    \caption{\textbf{Wheel guidance against the global control selected from weights up to 64.} Entries are changes of the mean test wheel error under wheel guidance relative to the selected global control ($\lambda=64$), in percent of the control mean, with simultaneous 95\% paired \acsp{ci} in brackets; negative values favor wheel guidance. Wheel only selects both weights by the validation wheel-pressure \acs{rmse}; Pressure cap also requires a validation global pressure error no higher than that of ordinary continuation. TR and PN denote the adapted Transolver and PointNet. A and B distinguish the two Transolver runs.}
    \label{tab:app_global64}
    \begin{tabular*}{\columnwidth}{@{\extracolsep{\fill}}llrr@{}}
    \toprule
    Predictor & Selection & \makecell{Wheel-pressure\\\acs{rmse}} & \makecell{Wheel-force\\\acs{mae}} \\
    \midrule
TR-A & Wheel only & \makecell[r]{$ -2.60 $\\{$[-2.67, -2.54]$}} & \makecell[r]{$ -4.57 $\\{$[-5.87, -3.29]$}} \\
TR-A & Pressure cap & \makecell[r]{$ -1.30 $\\{$[-1.34, -1.26]$}} & \makecell[r]{$ -2.12 $\\{$[-3.04, -1.20]$}} \\
TR-B & Wheel only & \makecell[r]{$ -2.61 $\\{$[-2.68, -2.54]$}} & \makecell[r]{$ -4.48 $\\{$[-5.79, -3.21]$}} \\
TR-B & Pressure cap & \makecell[r]{$ -1.30 $\\{$[-1.34, -1.26]$}} & \makecell[r]{$ -2.04 $\\{$[-2.94, -1.14]$}} \\
PN & Wheel only & \makecell[r]{$ -2.45 $\\{$[-2.51, -2.37]$}} & \makecell[r]{$ -4.09 $\\{$[-5.29, -2.95]$}} \\
PN & Pressure cap & \makecell[r]{$ -0.76 $\\{$[-0.80, -0.72]$}} & \makecell[r]{$ -2.69 $\\{$[-3.59, -1.75]$}} \\
    \bottomrule
    \end{tabular*}
\end{table}

\paragraph{Pressure-only control.}
The pressure-only objective is $\ell_{\mathcal V}$, the full-surface pressure term of \cref{eq:loss}, with no shear or force term. When it joins the global family, the validation wheel-pressure \ac{rmse} selects it for both predictors. Against this control, the wheel-pressure \ac{rmse} of the unchanged regional models is still 2.41\% lower for Transolver and 2.36\% lower for PointNet, and 1.10\% and 0.67\% lower under the common cap (\cref{tab:app_pure_pressure}). The paired intervals use 10,000 bootstrap draws stratified by body style, and keep the Bonferroni level $0.05/8$ planned for four wheel-pressure and four wheel-force comparisons. All eight intervals favor wheel guidance. The wheel-force \ac{mae} is 9.13\% lower for Transolver and 37.71\% lower for PointNet, and 6.80\% and 36.80\% lower under the common cap. The mixed pressure-and-shear controls remain in \cref{tab:app_global64}; the pressure-only control tests a distinct objective that devotes its entire loss to pressure.

\begin{table}[t!]
    \centering
    \small
    \caption{\textbf{Wheel guidance against the pressure-only control.} Entries are changes of the mean test wheel-pressure \acs{rmse} and wheel-force \acs{mae} under wheel guidance, in percent of the control mean, with simultaneous 95\% paired \acsp{ci} in brackets; negative values favor wheel guidance. Labels and selection rules follow \cref{tab:app_global64}.}
    \label{tab:app_pure_pressure}
    \begin{tabular*}{\columnwidth}{@{\extracolsep{\fill}}llrr@{}}
    \toprule
    Model & Selection & \makecell{Wheel-pressure\\\acs{rmse}} & \makecell{Wheel-force\\\acs{mae}} \\
    \midrule
TR & Wheel only & \makecell[r]{$ -2.41 $\\{$[-2.48, -2.34]$}} & \makecell[r]{$ -9.13 $\\{$[-11.87, -6.44]$}} \\
TR & Pressure cap & \makecell[r]{$ -1.10 $\\{$[-1.14, -1.06]$}} & \makecell[r]{$ -6.80 $\\{$[-9.48, -4.10]$}} \\
PN & Wheel only & \makecell[r]{$ -2.36 $\\{$[-2.42, -2.29]$}} & \makecell[r]{$ -37.71 $\\{$[-42.19, -33.41]$}} \\
PN & Pressure cap & \makecell[r]{$ -0.67 $\\{$[-0.71, -0.63]$}} & \makecell[r]{$ -36.80 $\\{$[-41.31, -32.46]$}} \\
    \bottomrule
    \end{tabular*}
\end{table}

\subsection{Error-Adaptive Pressure Weighting}\label{app:adaptive_pressure}

The diagnosis selects the wheels because they have the largest median regional-to-global pressure-\ac{rmse} ratio among the three candidate regions (\cref{app:guidance_setup}). A loss that up-weights cells with large current errors needs no component labels and could emphasize the same cells, so this subsection asks whether such a label-free objective reproduces the wheel gain. For each vehicle, this \emph{error-adaptive pressure weighting} gives cell $i$ the weight $w_i=(\widehat C_{p,i}-C_{p,i})^2+\epsilon$, with $\epsilon=10^{-12}$, and holds $w_i$ constant in the gradient. The adaptive term is the pressure \ac{rmse} weighted by cell area and $w_i$, divided by the same whole-surface reference-pressure \ac{rms} as $\ell_R$ in \cref{eq:loss}. It is added with weight $\lambda$ to the unchanged original loss.

Adapted Transolver and PointNet keep their starting models, data order, optimizer, and ten-epoch budget of 10,000 updates. Both schemes, wheel guidance and error-adaptive weighting, select $\lambda$ from $\{0,0.25,0.5,1,2,4\}$ by the validation wheel-pressure \ac{rmse} on all 201 validation vehicles, and $\lambda=0$ is the shared ordinary continuation. Every run is evaluated at its final checkpoint. The ten nonzero adaptive runs are new, and the wheel-guided and ordinary final models are reused from \cref{app:reweighting}. Force enters neither the loss nor the selection.

\begin{table}[t!]
    \centering
    \small
\caption{\textbf{Wheel errors under wheel guidance and error-adaptive pressure weighting.} Means over all 1400 test vehicles. Pressure \acs{rmse} is the wheel-pressure \acs{rmse} in $C_p$, and Force \acs{mae} is the wheel-force \acs{mae} in N. Ordinary is ordinary continuation ($\lambda=0$), shared by both schemes. Validation selects $\lambda=4$ for wheel guidance and $\lambda=0$ for the adaptive scheme. Bold marks the lowest error per predictor.}
\label{tab:app_adaptive_pressure}
\setlength{\tabcolsep}{3pt}
\begin{tabular*}{\columnwidth}{@{\extracolsep{\fill}}lrrr@{}}
\toprule
Objective & $\lambda$ & \makecell{Pressure\\\acs{rmse}} & \makecell{Force\\\acs{mae}}\\
\midrule
\multicolumn{4}{@{}l}{\textit{Adapted Transolver}}\\
Ordinary & 0 & 0.08773 & 6.932\\
Adaptive & 0.25 & 0.08827 & 7.113\\
Adaptive & 0.5 & 0.08878 & 7.249\\
Adaptive & 1 & 0.08935 & 7.450\\
Adaptive & 2 & 0.08990 & 7.720\\
Adaptive & 4 & 0.09034 & 8.001\\
Wheel guidance & 4 & \textbf{0.08341} & \textbf{6.414}\\
\midrule
\multicolumn{4}{@{}l}{\textit{Adapted PointNet}}\\
Ordinary & 0 & 0.09930 & 8.072\\
Adaptive & 0.25 & 0.09979 & 8.362\\
Adaptive & 0.5 & 0.10027 & 8.595\\
Adaptive & 1 & 0.10085 & 8.906\\
Adaptive & 2 & 0.10143 & 9.280\\
Adaptive & 4 & 0.10192 & 9.632\\
Wheel guidance & 4 & \textbf{0.09565} & \textbf{7.849}\\
\bottomrule
\end{tabular*}
\end{table}

For both predictors, validation selects $\lambda=4$ for wheel guidance and $\lambda=0$ for the adaptive scheme, so the selected adaptive control is ordinary continuation itself. Wheel guidance lowers the test wheel-pressure \ac{rmse} by 4.92\% for Transolver and 3.67\% for PointNet, and the wheel-force \ac{mae} by 7.46\% and 2.76\% (\cref{tab:app_adaptive_pressure}). All four differences favor guidance under simultaneous 95\% paired intervals from 10,000 bootstrap draws of vehicles stratified by body style. On the test set, every nonzero adaptive weight raises both wheel errors above those of ordinary continuation, and the increase grows with $\lambda$. At every matched nonzero weight, wheel guidance also has lower wheel-pressure and wheel-force errors than the adaptive objective (\cref{tab:app_reweighting_grid,tab:app_adaptive_pressure}). The comparison covers this one residual-weighting formula and its finite grid of weights. For this formula, up-weighting cells by their current error does not reproduce the gain of the fixed wheel region.
\subsection{Pressure Guidance on Additional Components}\label{app:location_controls}

The wheel study tests whether correcting a diagnosed pressure error improves the corresponding force. We extend this test to the front intake and mirrors on the same adapted Transolver and PointNet. Four additional continuations use the starting models and optimization settings of \cref{app:reweighting}, changing only the region of the added pressure term in \cref{eq:loss}. The coefficient is fixed at $\lambda=4$ for ten epochs (10,000 updates). All objectives retain the original global pressure and shear loss with $\beta=1$. Within each predictor, they share starting weights, optimizer, learning-rate schedule, and vehicle order. Ordinary continuation and wheel guidance reuse their fixed final models from \cref{app:reweighting}.

The split remains 2000 training, 201 validation, and 1400 test vehicles. Each new run is evaluated at epoch ten; the coefficient and endpoint are fixed rather than selected by a new search. Force enters neither the added objective nor endpoint selection. The sixteen planned comparisons comprise two predictors, two alternative locations, two error measures, and two contrasts: each new target against ordinary continuation on that target, and wheel guidance against each new objective on the wheels. Intervals use 10,000 paired bootstrap draws of vehicles within body style, with simultaneous 95\% coverage by Bonferroni correction over all sixteen comparisons. Tables report differences and intervals scaled by the fixed control mean.

\begin{table}[t!]
    \centering
    \small
    \caption{\textbf{Pressure guidance on the front intake and mirrors.} Changes of the mean target-region error relative to ordinary continuation, in percent of its fixed mean, with simultaneous 95\% paired \acsp{ci} in brackets. Negative values favor guidance. All four continuations use $\lambda=4$ for ten epochs. TR and PN denote adapted Transolver and PointNet.}
    \label{tab:app_location_targets}
    \begin{tabular*}{\columnwidth}{@{\extracolsep{\fill}}llrr@{}}
        \toprule
        Model & Target & \makecell{Pressure\\\acs{rmse}} & \makecell{Force\\\acs{mae}} \\
        \midrule
        TR & \makecell[l]{Front\\intake} & \makecell[r]{$-15.05$\\{$[-15.21, -14.89]$}} & \makecell[r]{$-54.26$\\{$[-60.47, -48.33]$}} \\
        TR & Mirrors & \makecell[r]{$-12.45$\\{$[-12.82, -12.05]$}} & \makecell[r]{$-25.90$\\{$[-30.68, -21.41]$}} \\
        PN & \makecell[l]{Front\\intake} & \makecell[r]{$-11.19$\\{$[-11.33, -11.04]$}} & \makecell[r]{$-35.30$\\{$[-40.72, -30.38]$}} \\
        PN & Mirrors & \makecell[r]{$-14.50$\\{$[-14.92, -14.10]$}} & \makecell[r]{$-32.40$\\{$[-36.51, -28.12]$}} \\
        \bottomrule
    \end{tabular*}
\end{table}

Guidance lowers both the pressure \ac{rmse} and force \ac{mae} of its target component in all four runs (\cref{tab:app_location_targets}). For Transolver, front-intake force \ac{mae} falls from 1.2480 to 0.5709\,N, and mirror-force \ac{mae} from 1.4182 to 1.0509\,N. For PointNet, the corresponding changes are 1.2716 to 0.8227\,N and 2.2170 to 1.4987\,N. Force was held out of the objective. For the same starting models and update budget, target-force \ac{mae} was also 19.8--45.5\% lower across the four comparisons with the global controls from \cref{app:larger_global_controls}. The control weight of 64 comes from selection by validation wheel-pressure \ac{rmse}.

\begin{table}[t!]
    \centering
    \small
    \caption{\textbf{Wheel guidance against guidance at other locations.} Mean wheel errors under wheel guidance minus those under intake or mirror guidance, as percentages of the latter. All objectives use $\lambda=4$. Intervals and predictor labels follow \cref{tab:app_location_targets}; both tables belong to one sixteen-comparison family.}
    \label{tab:app_location_wheel}
    \begin{tabular*}{\columnwidth}{@{\extracolsep{\fill}}llrr@{}}
        \toprule
        Model & Control & \makecell{Wheel-pressure\\\acs{rmse}} & \makecell{Wheel-force\\\acs{mae}} \\
        \midrule
        TR & \makecell[l]{Front\\intake} & \makecell[r]{$-3.01$\\{$[-3.12, -2.91]$}} & \makecell[r]{$-4.62$\\{$[-6.10, -3.18]$}} \\
        TR & Mirrors & \makecell[r]{$-2.52$\\{$[-2.62, -2.42]$}} & \makecell[r]{$-3.88$\\{$[-5.26, -2.57]$}} \\
        PN & \makecell[l]{Front\\intake} & \makecell[r]{$-2.24$\\{$[-2.30, -2.17]$}} & \makecell[r]{$-1.67$\\{$[-2.49, -0.88]$}} \\
        PN & Mirrors & \makecell[r]{$-1.87$\\{$[-1.99, -1.75]$}} & \makecell[r]{$-1.40$\\{$[-2.61, -0.23]$}} \\
        \bottomrule
    \end{tabular*}
\end{table}

Wheel guidance also retains lower wheel-pressure and wheel-force errors than either alternative location, with all eight intervals below zero (\cref{tab:app_location_wheel}). Across both tables, all sixteen intervals favor the objective applied to the evaluated component. Together, the comparisons show that the same regional pressure objective improves field and force prediction when applied separately to the wheels, front intake, or mirrors.

\section{Robustness and Sensitivity Checks}\label{app:robustness}

This section reports two checks. The first perturbs the pressure field in a controlled way and measures how much the drag error varies at a fixed field error (\cref{app:perturbations}). The second extends the wheel sections to 24 vehicles and varies the extent of the wheel mask (\cref{app:wheel_sensitivity}).

\subsection{Controlled Pressure Perturbations at Fixed Field Error}\label{app:perturbations}

A global field error fixes the norm of a pressure error but not its direction, the spatial pattern that the error follows on the surface. We isolate the effect of this direction on a fixed cohort of 200 \dstar vehicles, of which 73 are estateback, 69 fastback, and 58 notchback (\cref{app:splits}). On every vehicle, each of eight perturbation directions is scaled to the same area-weighted relative $C_p$ error. This target error takes the five amplitudes 0.05, 0.10, 0.15, 0.20, and 0.30, which gives 8000 combinations of vehicle, direction, and amplitude.

The IID direction draws independent, identically distributed normal noise on every valid cell, and its rear-base variant restricts this noise to the rear-base cells. The mirror-symmetry residual is the residual of averaging paired cells across the symmetry plane. Each $k$-nearest-neighbor (kNN) residual is the average of the reference pressure over the 11 or 41 nearest neighbors of a cell minus the reference pressure of that cell. The two rear blobs are Gaussian fields centered at the mean position of the rear-base cells, with standard deviations $0.025L$ and $0.05L$, where $L$ is the streamwise length between the bounds of the valid cell centers. The streamwise step is positive in the first tenth of the vehicle length, negative in the last tenth, and zero elsewhere.

\begin{figure}[t!]
    \centering
    \small
    \includegraphics[width=\linewidth]{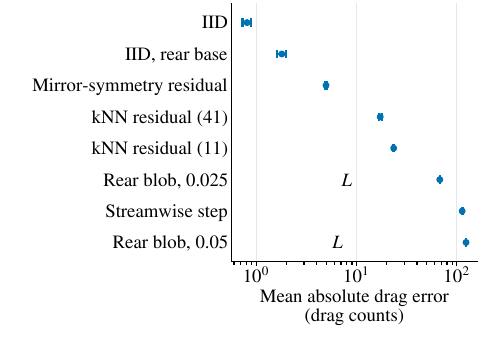}
    \caption{\textbf{Drag error depends on the spatial pressure perturbation.} All eight directions are scaled to a relative $C_p$ error of 0.20 on each of the 200 fixed \dstar vehicles. Markers show the mean absolute drag error in drag counts on a logarithmic axis, with directions sorted by this mean. The paired 95\% intervals resample vehicles jointly across directions, and most are narrower than the markers. $L$ is the streamwise length between the bounds of the valid cell centers; \cref{app:perturbations} defines the directions.}
    \label{fig:app_perturbations_directions}
\end{figure}

\paragraph{Equal field norms can conceal two orders of magnitude in drag error.}
At the amplitude 0.20, the mean absolute drag error ranges from 0.812 drag counts for IID noise to 123.625 counts for the rear blob with standard deviation $0.05L$ (\cref{tab:app_perturbations_drag}), and \cref{fig:app_perturbations_directions} plots all eight means on a logarithmic axis. The ratio of these two means is 152.232, with a paired 95\% interval over vehicles of [137.907, 169.126] (\cref{app:statistics}). The calibration equalizes the field norm on every vehicle up to floating-point tolerance, so the equality does not rest on rounded cohort means. Because all eight directions share this norm, the spread in drag error measures what the norm leaves unresolved. \Cref{fig:app_construction} shows on one vehicle how the projection of a pressure error onto the drag direction and the cancellation of signed contributions produce such differences.

\begin{table}[t!]
    \centering
    \small
    \caption{\textbf{Mean absolute drag error of eight pressure perturbations with equal field error.} Every direction is calibrated on each of the 200 vehicles of the fixed \dstar cohort to a relative $C_p$ error of 0.20. Means are in drag counts, with 95\% \acsp{ci} over vehicles. IID denotes independent normal noise, kNN the smoothing residual of the reference pressure over the stated number of neighbors, and $L$ the streamwise length between the bounds of the valid cell centers.}
    \label{tab:app_perturbations_drag}
    \setlength{\tabcolsep}{2.4pt}
    \begin{tabular*}{\columnwidth}{@{\extracolsep{\fill}}lrr@{}}
        \toprule
        Direction & Mean (counts) & 95\% \acs{ci} \\
        \midrule
        IID & 0.812 & [0.731, 0.896] \\
        IID, rear base & 1.801 & [1.616, 1.993] \\
        Mirror-symmetry residual & 4.972 & [4.877, 5.067] \\
        kNN residual (41) & 17.231 & [16.655, 17.809] \\
        kNN residual (11) & 23.474 & [23.129, 23.826] \\
        Rear blob, $0.025L$ & 67.685 & [67.341, 68.031] \\
        Streamwise step & 113.024 & [112.098, 113.970] \\
        Rear blob, $0.05L$ & 123.625 & [123.115, 124.137] \\
        \bottomrule
    \end{tabular*}
\end{table}

\paragraph{Amplitude, spatial scale, and numerical agreement.}
Because the pressure force is a linear integral of the pressure, the drag error that a perturbation induces scales linearly with its amplitude, and the five amplitudes check this scaling. The two neighborhood sizes of the kNN residual and the two widths of the rear blob test the sensitivity to spatial scale within these constructions. The drag errors of this study agree with those of the common scorer of the benchmark (\cref{app:software}) to within $1.52\times10^{-11}$ counts.

\subsection{Wheel-Region Sensitivity}\label{app:wheel_sensitivity}

\paragraph{Wheel sections on 24 vehicles.}
We extend the wheel sections of \cref{app:fields} from the six display vehicles, which were chosen in advance, to 24 vehicles. A fixed hash selects six additional vehicles per body style, which gives eight estateback, eight fastback, and eight notchback vehicles. For the ten-epoch models of ordinary continuation, rear-base guidance, and wheel guidance ($\lambda=0.5$; \cref{app:ten_epoch}), all sections use the same vehicles, the same original cell values, the same geometric cut, and the same length-weighted average over 36 bins, and bins without a segment remain empty. \Cref{app:fields} shows the sections of the six display vehicles for both predictors; the curves and values of all 24 vehicles are stored with the per-vehicle results (\cref{app:reproducibility}). Checkpoint selection and the scoring of the complete wheel region follow \cref{app:guidance_training}.

\paragraph{Erosion and dilation of the wheel mask.}
A second check on the same 24 vehicles tests whether the lower wheel-pressure error under wheel guidance depends on the exact extent of the wheel mask. It changes only the evaluated mask, by a fixed rule that depends on the geometry and the region labels but not on the prediction errors; the trained weights and the predicted fields stay fixed. For erosion, the wheel cells are ordered by their distance to the nearest non-wheel cell; for dilation, the non-wheel cells are ordered by their distance to a wheel cell. Ties are broken by the original cell index, and whole cells are taken from the start of each order until 10\% of the default wheel area has been removed or added. Because the masks change by whole cells, the eroded area is between 0.89996 and 0.90000 times the default area, and the dilated area between 1.10000 and 1.10009 times. The distance at which the cut falls ranges from 0.060 to 0.093\,m for erosion and from 0.057 to 0.090\,m for dilation.

\begin{table}[t!]
    \centering
    \small
    \caption{\textbf{Change in wheel-pressure \acs{rmse} under wheel guidance on three wheel masks.} Entries are percentage changes of the mean error on the fixed 24 vehicles relative to ordinary continuation and to rear-base guidance, the regional control, with paired 95\% \acsp{ci} over vehicles in brackets. Negative values indicate a lower error under wheel guidance. The eroded and dilated masks remove and add 10\% of the default wheel area.}
    \label{tab:app_wheel_sensitivity_masks}
    \setlength{\tabcolsep}{2.4pt}
    \begin{tabular*}{\columnwidth}{@{\extracolsep{\fill}}lrr@{}}
        \toprule
        Wheel mask & \makecell{Relative to\\ordinary (\%)} & \makecell{Relative to\\rear base (\%)} \\
        \midrule
        \multicolumn{3}{@{}l}{\textit{Transolver}} \\
        Eroded & \makecell[r]{$-2.64$\\{[$-2.93$, $-2.36$]}} & \makecell[r]{$-3.00$\\{[$-3.33$, $-2.70$]}} \\
        Default & \makecell[r]{$-2.70$\\{[$-2.99$, $-2.42$]}} & \makecell[r]{$-3.07$\\{[$-3.40$, $-2.78$]}} \\
        Dilated & \makecell[r]{$-2.52$\\{[$-2.80$, $-2.25$]}} & \makecell[r]{$-2.90$\\{[$-3.22$, $-2.61$]}} \\
        \midrule
        \multicolumn{3}{@{}l}{\textit{PointNet}} \\
        Eroded & \makecell[r]{$-2.12$\\{[$-2.39$, $-1.87$]}} & \makecell[r]{$-2.36$\\{[$-2.72$, $-2.04$]}} \\
        Default & \makecell[r]{$-2.15$\\{[$-2.41$, $-1.91$]}} & \makecell[r]{$-2.40$\\{[$-2.76$, $-2.08$]}} \\
        Dilated & \makecell[r]{$-2.01$\\{[$-2.26$, $-1.76$]}} & \makecell[r]{$-2.25$\\{[$-2.60$, $-1.95$]}} \\
        \bottomrule
    \end{tabular*}
\end{table}

On all three masks and for both predictors, wheel guidance keeps a lower wheel-pressure \ac{rmse} than ordinary continuation and rear-base guidance, and every paired interval lies below zero (\cref{tab:app_wheel_sensitivity_masks}). Relative to ordinary continuation, the reduction is 2.70\% on the default mask, 2.64\% on the eroded mask, and 2.52\% on the dilated mask for Transolver, and 2.15\%, 2.12\%, and 2.01\% for PointNet. The actual areas, the cut distances, and the values of every vehicle are stored with the results.

\section{Implementation and Reproducibility}\label{app:impl}

This section documents how the predictors are trained (\cref{app:recipes,app:star_configs}), how the evaluations of released weights relate to published values (\cref{app:artifacts}), and how intervals are computed (\cref{app:statistics}). It then gives the numerical precision and the cost of scoring (\cref{app:software,app:cost}) and checks whether the same input fields yield the same scores (\cref{app:reproducibility}). \Cref{app:figure_inputs} identifies the displayed vehicles, defines the figure and table values, and gives the bootstrap settings.

\subsection{Predictor Recipes and Checkpoint Selection}\label{app:recipes}

We evaluate six released architectures and three adapted predictors. The released architectures are Transolver~\cite{wu2024transolver}, GeoTransolver~\cite{adams2025geotransolver}, X-MeshGraphNet~\cite{nabian2024xmeshgraphnet}, FIGConvNet~\cite{choy2025figconvnet}, the surface model of DoMINO~\cite{ranade2025domino}, and AB-UPT in its tutorial configuration~\cite{alkin2025abupt}. The adapted predictors are compact configurations of Transolver, PointNet~\cite{qi2017pointnet}, and GNOT~\cite{hao2023gnot} that we adapt to both datasets.

\paragraph{Adapted predictors.}
The names adapted Transolver, adapted PointNet, and compact GNOT each denote one fixed configuration. The adapted Transolver has four attention layers with four heads, a width of 64, and 16 slices. The adapted PointNet uses masked global pooling, pointwise layers of widths 64, 128, and 256, and four field outputs. The compact GNOT uses three layers, one head, a width of 8, and one expert. \Cref{tab:app_recipes_adapted} lists their fixed training recipes in the main experiments. All three recipes use AdamW with a cosine learning-rate schedule, a weight decay of $10^{-4}$, and gradient clipping at 0.1. The training loss sums the relative errors of pressure and wall shear, each weighted by cell area and by the validity mask, and the evaluation computes the error of each vehicle before averaging over the cohort.

\begin{table}[t!]
    \centering
    \small
    \caption{\textbf{Fixed training recipes of the three adapted predictors in the main experiments.} The number of epochs is an upper limit, and the batch size counts vehicles.}
    \label{tab:app_recipes_adapted}
    \setlength{\tabcolsep}{2.4pt}
    \begin{tabular*}{\columnwidth}{@{\extracolsep{\fill}}lrrr@{}}
        \toprule
        Predictor & \makecell{Maximum\\epochs} & \makecell{Training\\batch size} & \makecell{Initial\\learning rate} \\
        \midrule
        Adapted Transolver & 40 & 2 & 0.001 \\
        Adapted PointNet & 60 & 2 & 0.0005 \\
        Compact GNOT & 500 & 4 & 0.001 \\
        \bottomrule
    \end{tabular*}
\end{table}

\paragraph{Checkpoints and data.}
The two datasets differ in how the evaluated checkpoint is chosen. On \dstar, we select the checkpoint with the lowest validation loss. Early stopping uses a patience of ten epochs for the adapted Transolver and twelve for the adapted PointNet (\cref{app:seeds}); compact GNOT uses a patience of fifty epochs and reaches its 500-epoch limit. The retrainings on the NVIDIA training split of \dml instead keep the final checkpoint after a fixed number of epochs, namely 40 for the adapted Transolver, 60 for the adapted PointNet, 500 for the compact GNOT, and 136 for AB-UPT in its tutorial configuration. Each recipe fits its normalizer on the training set alone and uses fixed lists of vehicle identifiers, so the 48 \dml evaluation vehicles enter neither the normalizer nor the choice of checkpoint. Models retained from earlier runs with different initializations or training lengths carry a superscript $r$ in \cref{app:results}. A resumed run restores the states of the optimizer, the learning-rate scheduler, and the random number generators.

\paragraph{Released architectures on \dstar.}
The six released architectures are retrained on \dstar from a fresh initialization with the parameter shapes of the released models, on 2000 training, 201 validation, and 1400 test vehicles. Their adaptations include fixed-query sampling, mixed precision, and activation checkpointing, each where specified by the recipe. Activation checkpointing recomputes intermediate activations during backpropagation to reduce memory use. X-MeshGraphNet uses three groups of 4096, 8192, and 16,384 nodes, and the coordinate bounds of FIGConvNet are fitted to the training geometries. The surface model of DoMINO uses a $128\times 64\times 64$ signed-distance grid derived from the geometry, together with surface neighbors. AB-UPT is supervised on the surface only, and its auxiliary volume positions depend on the geometry alone. \Cref{app:star_configs} gives the optimizers and schedules of these six retrainings.

\subsection{Training Configurations of the Released Architectures on \dstar}\label{app:star_configs}

\Cref{tab:app_star_configs_recipes} lists the recipes with which the six released architectures are retrained on \dstar. All six share the \dstar split. Early stopping monitors the validation loss with a patience of 50 epochs and can stop a run only after the minimum number of epochs in the table. The selected checkpoint is the one with the lowest validation loss. The maximum numbers of epochs are those of the configured schedules; they do not give the architectures equal compute.

The learning-rate schedules differ between the architectures. Transolver and GeoTransolver halve the learning rate every 100 epochs, and FIGConvNet halves it every 50. X-MeshGraphNet uses a cosine decay to $10^{-6}$ over its maximum number of epochs. The surface model of DoMINO halves the learning rate at epochs 50, 200, 400, 500, 600, 700, 800, and 900. AB-UPT warms up over 5\% of its updates and then follows a cosine decay to $10^{-6}$. The geometry inputs specific to each architecture are those described in \cref{app:recipes}.

\subsection{Correspondence with Released Weights and Published Values}\label{app:artifacts}

For the evaluations with released weights on \dml, we verify that the weight files match fixed revisions of the public releases byte for byte. FIGConvNet samples 500,000 points on the STL geometry, and X-MeshGraphNet runs its pipeline with 3.5 million points, 21 partitions, and 15 layers. Both transfer their predictions to the \ac{cfd} surface with inverse-distance interpolation over five neighbors (\cref{sec:setup}). DoMINO uses the released configuration of its surface model. Our control evaluations of the released AB-UPT weights use the official operators and the complete query positions of the AB-UPT authors. The \dml row of AB-UPT in \cref{tab:scorecard} instead reports the tutorial architecture retrained on the NVIDIA training split (\cref{app:recipes}), which is distinct from these control evaluations.

Published values serve only as context where the evaluated weights or settings differ from the published ones. Table~1 of the NVIDIA automotive benchmark~\cite{tangsali2025benchmarking} reports an unweighted cell-center pressure $L_2$ error for three of the released predictors, and these values fill the Paper column of \cref{tab:app_scorecard_full}. Our unweighted relative error of the physical pressure is 0.2022 for FIGConvNet against the published 0.21, 0.2704 for X-MeshGraphNet against 0.14 for a later setting with 4.5 million points, and 0.1859 for the surface model of DoMINO against 0.10 for the coupled model. The published values reflect the settings reported there, whereas the common-protocol columns of \cref{tab:app_scorecard_full} are computed from the evaluated predictions. Our unweighted errors also differ from the area-weighted errors $E_{C_p}$ of \cref{tab:scorecard}, and the comparison does not establish a matched reproduction of the published results. For the other released weights, no matching published value was verified. All predictors are compared on the same 48 \dml evaluation vehicles.

\begin{table}[t]
    \centering
    \small
    \caption{\textbf{Training recipes of the six released architectures on \dstar.} TR, GeoTR, XMGN, and FIG denote Transolver, GeoTransolver, X-MeshGraphNet, and FIGConvNet, the label DoMINO stands for its surface model, and AB(tut.) is AB-UPT in its tutorial configuration. $\eta_0$ is the initial learning rate, and Max.\ and Min.\ epochs are the maximum and the minimum number of epochs, where early stopping may apply only after the minimum. These recipes are separate from those of the three adapted predictors in \cref{tab:app_recipes_adapted}.}
    \label{tab:app_star_configs_recipes}
    \setlength{\tabcolsep}{2.4pt}
    \begin{tabular*}{\columnwidth}{@{\extracolsep{\fill}}lrrrrr@{}}
        \toprule
        Predictor & Optimizer & $\eta_0$ & \makecell{Weight\\decay} & \makecell{Max.\\epochs} & \makecell{Min.\\epochs} \\
        \midrule
        TR & AdamW & 0.001 & 0.0001 & 501 & 100 \\
        GeoTR & AdamW & 0.001 & 0.0001 & 501 & 100 \\
        XMGN & Adam & 0.001 & 0 & 2000 & 100 \\
        FIG & Adam & 0.001 & 0.0001 & 200 & 50 \\
        DoMINO & Adam & 0.001 & 0 & 1000 & 100 \\
        AB(tut.) & Lion & $5\times10^{-5}$ & 0.05 & 500 & 100 \\
        \bottomrule
    \end{tabular*}
\end{table}

\subsection{Statistical Analysis}\label{app:statistics}

Intervals are 95\% percentile bootstrap intervals over vehicles. A paired comparison matches the compared predictions by vehicle identifier and resamples vehicles jointly, so every draw preserves the pairing. \Cref{tab:app_statistical_settings} lists draw counts and comparison families of the continuation studies. Every other study uses the resampling configuration recorded with its results.

The intervals describe the uncertainty that comes from the sample of vehicles, with the trained weights held fixed; they do not cover the variation across training runs. The run-specific tables pair vehicles within each continuation. The architecture table averages repeated runs within each vehicle. An interval described as simultaneous has 95\% coverage over its stated family of comparisons, and every other interval has pointwise coverage.

\subsection{Hardware and Numerical Precision}\label{app:software}

The adapted predictors run on RTX 3090 GPUs with 24\,GiB of memory. We evaluate fields and integrate forces in double precision on the original surface cells. The released architectures use their native training and inference environments.

\subsection{CPU Scoring Cost}\label{app:cost}

\Cref{tab:app_cost_timings} reports the time that the scorer needs on a CPU for three meshes of different size. The meshes are those with the smallest, the lower-median, and the largest number of cells in the fixed set of 24 vehicles (\cref{app:wheel_sensitivity}), and the host has an Intel Xeon Gold 5320 processor. Each operation runs on one CPU thread, with one warm-up run followed by five measured repetitions, and the table reports the median. The timing does not assume that the CPU is reserved exclusively for it.

\begin{table}[t!]
    \centering
    \small
    \caption{\textbf{CPU scoring cost on three fixed meshes.} Columns are \dstar vehicles, whose identifiers begin with E for an estateback and F for a fastback, and the first row gives their numbers of cells. All other entries are times in milliseconds, each the median of five repetitions in a warm process on one thread. Full scoring covers the complete scorer with its geometry setup, and file reading is timed separately from it.}
    \label{tab:app_cost_timings}
    \setlength{\tabcolsep}{2.4pt}
    \begin{tabular*}{\columnwidth}{@{\extracolsep{\fill}}lrrr@{}}
        \toprule
        Component & F/02223 & E/04038 & F/02314 \\
        \midrule
        Number of cells & 255,203 & 345,840 & 451,104 \\
        File reading & 98.2 & 125.3 & 163.6 \\
        Mask setup & 48.1 & 69.7 & 89.4 \\
        Global norms & 22.7 & 32.7 & 46.2 \\
        Regional norms & 56.8 & 80.7 & 103.6 \\
        $G$, $B$, and $W$ & 8.2 & 13.5 & 17.2 \\
        Full scoring & 955.3 & 1343.4 & 1753.1 \\
        \bottomrule
    \end{tabular*}
\end{table}

The rows of \cref{tab:app_cost_timings} cover different scopes. File reading comprises reading and decompressing the NPZ files from a warm file cache. The components are timed independently of each other, on arrays held in memory and with cached region masks. The full scoring additionally includes the geometry setup, extended diagnostics, and reflection checks, so the component times do not add up to it. Bootstrap resampling, model inference, and plotting are excluded. On these three meshes, full scoring takes 955.3 to 1753.1\,ms per vehicle, that is, 0.96 to 1.75\,s on one thread.

\subsection{Reproducibility from Data to Scores}\label{app:reproducibility}

The benchmark records the predictor, checkpoint, evaluation split, and scoring conventions for each vehicle (\cref{app:scoring_records}). The surface plots use the original meshes and values.

We repeated the evaluation of FIGConvNet and X-MeshGraphNet on all $7{,}284{,}102$ original cells of \dml vehicle \texttt{run\_419}. For both predictors, the reconstructed pressure and shear fields and the resulting scores matched the original evaluation exactly.

\subsection{Numerical Inputs and Statistical Settings}\label{app:figure_inputs}

This subsection identifies the vehicles that the figures display, defines the values in the figures and tables, and lists the bootstrap settings of the continuation studies.

\paragraph{Displayed vehicles.}
The vehicles in single-vehicle figures serve only for display; every model summary is computed on the complete cohort of its study. \Cref{fig:teaser} and \cref{fig:overview}(b,c) show the adapted Transolver on E/02637 as an illustrative prediction. The wheel views of \cref{app:fields} show the six display vehicles E/00395, E/07595, F/02223, F/05283, N/02305, and N/07553, the first two vehicles of each body style in the order induced by SHA256(\texttt{pilot-visual-v1:case\_id}); from this set, \cref{fig:overview}(d) shows E/00395 using the pressure-selected $\lambda=4$ continuation of \cref{app:reweighting}, whereas \cref{fig:app_fields_pointnet} uses $\lambda=0.5$ from \cref{app:ten_epoch} on the same vehicle. \Cref{fig:fields} shows F/02223. The maps of \cref{fig:app_transfer} show E/00022 and F/00013, the first vehicles, in identifier order, of the held-out estateback and fastback test sets.

\begin{table}[t]
    \centering
    \small
    \caption{\textbf{Inputs to the regional summaries.} The \dstar columns give the median per-vehicle wheel-to-global pressure-\acs{rmse} ratio and the mean $B$ in drag counts over the 1400 test vehicles. The \dml columns give the median ratio of the regional to the global relative pressure error over the 48 evaluation vehicles, with each region normalized by its own reference norm. Labels follow \cref{tab:scorecard}.}
    \label{tab:app_input_summary}
    \setlength{\tabcolsep}{2.2pt}
    \begin{tabular*}{\columnwidth}{@{\extracolsep{\fill}}lrrrr@{}}
        \toprule
        &\multicolumn{2}{c}{\dstar}&\multicolumn{2}{c}{\dml relative error}\\
        Predictor & Wheel/global & $B$ (counts) & Wheels & Mirrors\\
        \midrule
        TR & 1.746 & 15.268 & 1.132 & 0.439 \\
        GeoTR & 1.726 & 17.385 & 1.208 & 0.412 \\
        XMGN & 1.523 & 45.579 & 1.070 & 0.509 \\
        FIG & 1.630 & 29.832 & 1.081 & 1.032 \\
        DoMINO & 1.702 & 25.668 & 1.340 & 0.516 \\
        AB(tut.) & 1.791 & 15.905 & 1.025 & 0.388 \\
        TR(ad.) & 1.670 & 18.010 & 1.178 & 0.649 \\
        PN(ad.) & 1.671 & 23.348 & 1.186 & 0.591 \\
        CGPT(ad.) & 1.599 & 61.358 & 1.086 & 0.603 \\
        \bottomrule
    \end{tabular*}
\end{table}

\begin{table}[t]
    \centering
    \small
    \caption{\textbf{Single-vehicle inputs to \cref{fig:teaser,fig:overview}(c).} The illustrative Transolver prediction on E/02637 has global relative pressure error 0.174109 and whole-surface pressure \acs{rmse} 0.049361 in $C_p$. Shares use all valid cells of each complete region. The final row gives drag errors in counts.}
    \label{tab:app_hook_inputs}
    \setlength{\tabcolsep}{2.4pt}
    \begin{tabular*}{\columnwidth}{@{\extracolsep{\fill}}lrrr@{}}
        \toprule
        Region & \makecell{Area\\share (\%)} & \makecell{Pressure \acs{sse}\\share (\%)} & \makecell{Regional/global\\pressure \acs{rmse}} \\
        \midrule
        Rear base & 3.63 & 1.70 & 0.685 \\
        Wheels & 10.79 & 26.22 & 1.559 \\
        Underbody & 29.14 & 22.35 & 0.876 \\
        Mirrors & 0.53 & 6.29 & 3.449 \\
        Front intake & 0.73 & 6.58 & 3.011 \\
        Engine bay & 21.20 & 7.02 & 0.576 \\
        Remaining body & 33.98 & 29.83 & 0.937 \\
        \midrule
        \multicolumn{4}{c}{$W=168.7395$, \quad $B=14.6163$, \quad $G=4.5869$} \\
        \bottomrule
    \end{tabular*}
\end{table}

\begin{table}[t]
    \centering
    \small
    \caption{\textbf{Single-vehicle scores and full-test summaries of \cref{fig:fields}.} The first two numeric columns give pressure \acs{rmse} in $C_p$ over the complete named region of F/02223. The last two compare all 1400 test vehicles: reductions use cohort means, and counts record strictly lower error under guidance than under matched ordinary continuation.}
    \label{tab:app_multiscale_inputs}
    \setlength{\tabcolsep}{2.4pt}
    \begin{tabular*}{\columnwidth}{@{\extracolsep{\fill}}lrrrr@{}}
        \toprule
        & \multicolumn{2}{c}{F/02223} & \multicolumn{2}{c}{1400 vehicles} \\
        \cmidrule(lr){2-3}\cmidrule(lr){4-5}
        \makecell[l]{Region /\\training length} & Ordinary & Guided & \makecell{Mean\\reduction (\%)} & \makecell{Lower error\\(count)} \\
        \midrule
        \makecell[l]{Rear base /\\ten epochs} & 0.036786 & 0.032802 & 7.4805 & 1326/1400 \\
        \makecell[l]{Wheels /\\twenty further} & 0.100375 & 0.097789 & 2.8466 & 1399/1400 \\
        \bottomrule
    \end{tabular*}
\end{table}

\paragraph{Definitions of figure and table values.}
The items follow the order of the figures and tables in the paper and then in the supplement.
\begin{itemize}[nosep,leftmargin=*]
    \item \Cref{fig:teaser} and \cref{fig:overview}(c): every regional value and drag error is a single-vehicle measurement on E/02637, not a cohort mean (\cref{tab:app_hook_inputs}).
    \item \Cref{tab:scorecard} and the abstract: \cref{tab:app_input_summary} lists the \dstar wheel ratios and mean $B$ values that they report, together with the \dml ratios of the wheels and mirrors under their own reference norms (\cref{sec:diagnosis}). A regional force \ac{mae} is the cohort mean of the absolute value of the signed regional force error, not a sum of cellwise absolute errors.
    \item \Cref{fig:fields}: the \ac{rmse} values printed beside the cropped views are measured on F/02223 over the complete rear base or wheel region, not over the visible crop. The panels come from studies with different training lengths, so each value refers to the runs of its own panel. \Cref{tab:app_multiscale_inputs} separates these single-vehicle scores from the full-test reductions and improvement counts.
    \item \Cref{tab:app_ten_epoch_means}: percentages are computed from unrounded measurements, not from the rounded entries.
    \item \Cref{fig:curves}: panels (a,b) show all 5600 paired per-vehicle reductions $100(1-e_{\mathrm{guided}}/e_{\mathrm{control}})$, where $e$ is the wheel-pressure \ac{rmse} of a vehicle, and their violins use a Gaussian kernel with bandwidth factor 0.20. The eight bars of panel (c) instead show reductions of the cohort-mean wheel-pressure \ac{rmse} and wheel-force \ac{mae}, so their values need not equal the mean or median of a per-vehicle distribution. Only the markers of panel (d) carry whiskers, which show the twelve simultaneous intervals of the random-split reweighting study (\cref{app:reweighting}).
    \item \Cref{fig:app_construction}: the signed regional drag-error contributions of the equal-norm constructions are computed on the seven-region partition; the absolute value of their sum is $G$, and the sum of their absolute values is $B$.
    \item \Cref{tab:app_scorecard_full}: the Paper column lists published values; \cref{app:artifacts} gives their source and compares them with our unweighted pressure errors.
\begin{table}[t!]
    \centering
    \small
    \caption{\textbf{Bootstrap settings of the continuation studies.} All intervals pair the same vehicles between runs and resample within body style. Draws resample vehicles with the trained models fixed. Coverage is pointwise or simultaneous at 95\% over the stated number of contrasts.}
    \label{tab:app_statistical_settings}
    \setlength{\tabcolsep}{2pt}
    \begin{tabular*}{\columnwidth}{@{\extracolsep{\fill}}lrl@{}}
        \toprule
        Study & Draws & Coverage\\
        \midrule
        Ten epochs & 10,000 & Pointwise\\
        Forty epochs & 10,000 & Pointwise\\
        Twenty further & 10,000 & Pointwise\\
        AB-UPT joint & 10,000 & Pointwise\\
        Global weights to 16 & 10,000 & 12 contrasts\\
        Independent starts & 10,000 & 12 contrasts\\
        Held-out styles, fixed weight & 10,000 & 4 contrasts\\
        Strong controls & 10,000 & 24 contrasts\\
        Held-out styles, extended grid & 10,000 & 12 contrasts\\
        Global weights to 64 & 10,000 & 12 contrasts\\
        Pressure-only control & 10,000 & 8 contrasts\\
        Adaptive pressure & 10,000 & 4 contrasts\\
        Intake/mirror guidance & 10,000 & 16 contrasts\\
        Individual wheels & 10,000 & 30 contrasts\\
        Wheels, strong controls & 10,000 & 25 contrasts\\
        Wheels, independent & 10,000 & 20 contrasts\\
        \bottomrule
    \end{tabular*}
\end{table}

    \item \Cref{app:guidance_setup} and \cref{tab:app_guidance_candidates}: the candidate-region diagnosis of the adapted Transolver and adapted PointNet uses all 201 validation vehicles, and its corroborating check uses 64 training vehicles.
    \item \Cref{tab:app_four_wheels}: the individual-wheel analysis covers all 1400 test vehicles. A CPU replay rebuilds the four wheel-pressure errors and the sum of absolute wheel-force errors from the per-wheel records, checks that these records recombine to the original scores of the combined wheel region, and reproduces all thirty paired intervals. A separate replay of the stronger-control extension reproduces all 25 additional simultaneous intervals and checks every per-wheel record against the original pressure and force scores of the combined wheel region.
    \item \Cref{tab:app_fields_wheel_rmse,fig:app_fields_sections_transolver,fig:app_fields_sections_pointnet}: the table and the figure annotations give the wheel-pressure \ac{rmse} over the complete wheel region and its changes. The section curves show binned residuals along the tire section, and their length-weighted scores are distinct from these complete-region values. The section plane is normal to the lateral axis at the midpoint of the near-side front wheel's cell-centroid bounds along that axis. Only cut segments with radius at least 80\% of the maximum section radius enter the profile. Angles are $\operatorname{atan2}(z-z_c,x-x_c)$ about the wheel center $(x_c,z_c)$ in 36 ten-degree bins, and empty bins remain missing. The upper curves average the signed error in each bin; the lower curves average the absolute error in each bin and then take the difference between runs.
    \item \Cref{tab:app_guidance_curve_values}: the values come from unsmoothed validation traces. Each value is the mean over the validation vehicles of $\ell_R$ in \cref{eq:loss}, the wheel-pressure \ac{rmse} of a vehicle divided by the whole-surface \ac{rms} of its reference pressure.
    This denominator is computed from the reference field, so all compared models share it on each vehicle.
    \item \Cref{fig:app_transfer} prints the front-wheel \ac{rmse} of the displayed vehicle.
    \newpage
    \noindent The percentage reductions use all wheels and the complete held-out test set.
\end{itemize}

\begin{table}[t!]
    \centering
    \small
    \caption{\textbf{Cancellation in lift for all 18 evaluations.} Net is the fraction of cellwise absolute lift error retained in whole-car lift, $\bar G_z/\bar W_z$. Within is the fraction canceled within components, $(\bar W_z-\bar B_z)/\bar W_z$. Both are percentages. Bars denote means over vehicles, and predictor labels follow \cref{tab:scorecard}.}
    \label{tab:app_lift_cancellation}
    \setlength{\tabcolsep}{2.5pt}
    \begin{tabular*}{\columnwidth}{@{\extracolsep{\fill}}lrrrr@{}}
        \toprule
        & \multicolumn{2}{c}{\dstar} & \multicolumn{2}{c}{\dml} \\
        \cmidrule(lr){2-3}\cmidrule(l){4-5}
        Predictor & Net & Within & Net & Within \\
        \midrule
        TR & 8.7 & 83.2 & 9.0 & 86.3 \\
        GeoTR & 8.6 & 85.3 & 10.2 & 84.8 \\
        XMGN & 12.5 & 78.4 & 17.1 & 71.2 \\
        FIG & 9.3 & 83.7 & 6.5 & 82.6 \\
        DoMINO & 13.6 & 76.3 & 19.9 & 75.2 \\
        AB(tut.) & 9.2 & 83.8 & 9.6 & 86.8 \\
        \midrule
        TR(ad.) & 7.9 & 86.5 & 14.2 & 83.1 \\
        PN(ad.) & 10.0 & 84.2 & 10.5 & 75.1 \\
        CGPT(ad.) & 8.8 & 83.1 & 10.4 & 81.2 \\
        \bottomrule
    \end{tabular*}
\end{table}

\paragraph{Bootstrap settings.}
\Cref{tab:app_statistical_settings} lists the number of draws and the coverage of each continuation study. The studies are reported in \cref{app:ten_epoch,app:extended} (ten epochs, forty epochs, and twenty further epochs), \cref{app:force_targets} (AB-UPT joint), \cref{app:reweighting} (global weights to 16 and independent starts), \cref{app:transfer} (held-out styles, strong controls, and extended weight grids), \cref{app:larger_global_controls} (global weights to 64 and pressure-only control), \cref{app:adaptive_pressure} (adaptive pressure), \cref{app:location_controls} (intake and mirror guidance), and \cref{app:fields} (the three individual-wheel families). The strong-control summary reports wheel-pressure selection for the held-out styles and the common cap for random-split models. Its intervals retain the original correction over 24 planned comparisons, including repeated comparisons when fixed and selected weights coincide. The intervals of the component-error gaps between pairs matched in $G$ and $W$ (\cref{app:component_gaps}) resample vehicles as clusters and keep all qualifying predictor pairs of each drawn vehicle.

\end{document}